%% file: main.tex
\documentclass[11pt]{article}
\usepackage[letterpaper,margin=1in]{geometry}
\usepackage{amsmath}
\usepackage{graphicx}
\usepackage{booktabs}
\usepackage{tabularx}
\usepackage{xcolor}
\usepackage{adjustbox}

\usepackage[T1]{fontenc}
\usepackage[utf8]{inputenc}
\usepackage{listings}
\usepackage[most]{tcolorbox}
\usepackage[hidelinks]{hyperref}

\lstdefinestyle{promptinner}{%
  basicstyle=\footnotesize\ttfamily, breaklines=true, breakindent=0pt,
  columns=fullflexible, keepspaces=true, upquote=true, showstringspaces=false,
}
\newtcblisting{promptbox}{%
  breakable, enhanced jigsaw, listing only, listing style=promptinner,
  colback=gray!8, colframe=gray!55, boxrule=0.5pt,
  left=4pt, right=4pt, top=3pt, bottom=3pt,
  before skip=6pt, after skip=10pt,
}

\newcolumntype{Y}[1]{%
  >{\hsize=#1\hsize\linewidth=\hsize\raggedright\arraybackslash}X%
}

\newcommand{\aibench}{AI-written benchmark}

\input{main_study_numbers.tex}

\providecommand{\msRecordsTotal}{\the\numexpr\msRecordsMatched+\msRecordsRandom\relax}
\providecommand{\msQuestionsTotal}{\the\numexpr\msQuestionsMatched+\msQuestionsRandom\relax}
\providecommand{\msCriteriaTotal}{7,428}
\providecommand{\msLoopRZeroPooled}{64\%}
\providecommand{\msLoopRTwoPooled}{98\%}
\providecommand{\msExamplePassPctPooled}{86\%}

\title{Scalable Benchmarking of Large Language Model \\ Errors of Omission in Longitudinal Electronic Health Records}

\author{
  \parbox{0.95\textwidth}{\centering
    Scott Fleming\textsuperscript{1,*},
    Arjun Beniwal\textsuperscript{2,*},
    Shreyas Bhave\textsuperscript{2,*},\\
    Minh Phan\textsuperscript{2},
    Nam Le\textsuperscript{2},
    Carson Lam\textsuperscript{2},
    Jason Alan Fries\textsuperscript{3,4,\(\dagger\)}\\[0.5em]
    {\small
      \textsuperscript{1} Sprinter Health\\
      \textsuperscript{2} SmarterDx\\
      \textsuperscript{3} Department of Biomedical Data Science, Stanford University\\
      \textsuperscript{4} Division of Computational Medicine, Stanford University\\
      \textsuperscript{*} These authors contributed equally. \\
      \textsuperscript{\(\dagger\)} Corresponding author: \texttt{jfries@stanford.edu}
    }
  }
}

\date{}

\begin{document}
\maketitle

\begin{abstract}
\noindent\textbf{Background:} When answering questions over longitudinal electronic health records (EHRs), large language models (LLMs) routinely commit \textit{errors of omission}, leaving important patient history out of the response. Unlike hallucinations, errors of omission remain poorly measured because identifying them requires evaluating each question and response against the comprehensive patient record---a process that scales poorly and is expensive when performed by clinicians.

\smallskip
\noindent\textbf{Methods:} We developed BlindSpot, an automated, open-weight framework that generates synthetic EHR instructions and omission-focused rubrics from de-identified patient timelines (\msRecordsTotal{} EHRs, \msSynAllInstructions{} instructions; \msCostBuildPerQuestion{} per instruction). To evaluate alignment with clinician judgment, we compared how the resulting \aibench{} ranked \msModels{} closed- and open-weight LLMs against a mirrored benchmark whose rubrics three board-certified physicians independently curated through a clinician-in-the-loop AI workflow, across \msAllQuestions{} longitudinal EHR instructions. We characterized patterns of omission in LLM responses on the \aibench{}.

\smallskip
\noindent\textbf{Results:} Rankings on the \aibench{} closely matched clinician rankings across all \msRecordsTotal{} records ($\rho = \msRhoPooled{}$; 95\% percentile interval, \msRhoPooledCI{}), including the \msRecordsMatched{} shared charts ($\rho = \msRhoSame{}$; 95\% percentile interval, \msRhoSameCI{}). Omissions were more frequent on instructions requiring synthesis across time points or facts (odds ratio [OR], 1.43; 95\% CI, 1.24 to 1.65), with longer prompts (OR, 1.59 per doubling; 95\% CI, 1.43 to 1.76), and when required evidence started in the middle third of the prompt (OR, 1.26; 95\% CI, 1.10 to 1.44); 74.0\% of omissions (95\% CI, 72.5\% to 75.5\%) lacked the required fact in both prose and citations. Even the best-performing model (\msSynAllBestModel{}) committed \msSynAllBestOmissions{} omissions per instruction (95\% CI, \msSynAllRankACI{}). Cutting omissions per instruction from \msSynAllFrontCOmissions{} 
to \msSynAllBestOmissions{} required nearly 40-fold higher inference spend (\$\msSynAllFrontCCost{} to \$\msSynAllCostMax{} per 1,000 instructions).

\smallskip
\noindent\textbf{Conclusions:} BlindSpot scales EHR omission evaluation and exposes persistent failure modes in LLM instruction following over longitudinal EHRs.
\end{abstract}

\section{Introduction}

Large language models (LLMs) are increasingly integrated into electronic health records (EHRs) to help clinicians query and synthesize longitudinal patient histories~\cite{shah2026chatehr,griot2025implementation}. While clinical AI safety tooling has focused heavily on \textit{hallucinations}---claims contradicted or unsupported by the chart~\cite{farquhar2024detecting,DBLP:conf/mlhc/MunnangiSFJNLTCOKS25,chung2026verifying,wu2025automated,DBLP:conf/acl/WangT0XHZLZ25}---longitudinal EHRs expose a distinct, leading failure mode: \textit{errors of omission}, in which a response leaves out patient history that materially alters clinical interpretation or decision making (Supplementary Figure~\ref{fig:omission-venn}). In a recent EHR-integrated chart review deployment, physicians reported missing information far more often than hallucinations~\cite{kahl2026evaluation}; in clinical consultation safety testing (NOHARM), omissions accounted for more than 80\% of severe errors~\cite{wu2025noharm}; and in longitudinal EHR question answering, omission is the dominant failure mode, particularly when the answer is spread across multiple parts of the record~\cite{brie}. Omissions are uniquely insidious because they are hard to detect and verify: a cited claim can be checked against its linked evidence~\cite{chung2026verifying}, whereas noticing an omission requires knowing or re-reading the entire chart to spot what is missing.

Measuring errors of omission over longitudinal EHRs remains difficult for three reasons. First, open-ended clinical queries have no single canonical text answer. For this reason, prior omission detectors---MED-OMIT~\cite{DBLP:conf/ml4h/SchumacherRNNPTK24}, EmbedKDECheck~\cite{oukelmoun-etal-2025-detecting}, CARE~\cite{DBLP:journals/corr/abs-2606-08969}, and OmitEHR~\cite{omitehr2026}---narrowed their scope of evaluation to fixed clinical summarization tasks~\cite{vanveen2024adapted}, such as writing discharge summaries, where the same kinds of information are expected for every patient. Second, multi-year charts are lengthy and redundant: the same fact often appears across multiple notes and coded entries, so requiring responses to reference a fixed set of events penalizes valid alternatives while listing every acceptable alternative manually is intractable. Third, manual clinician authoring is slow and expensive, keeping EHR benchmarks small, quickly outdated~\cite{brie}, and tied to a single institution's EHR schema~\cite{DBLP:conf/aaai/FlemingLHJRTBGS24,cui2025timer,jiang2025medagentbench}.

\textit{Citation-grounded rubrics} directly address the first two obstacles. First, \textit{rubrics}---verifiable sets of plain-English criteria~\cite{kim2024prometheus2,lee2024checkeval,arora2025healthbench,hicks2026healthbench,mallinar2025scalable} stating what a complete answer must cover---handle both open-ended queries and chart redundancy: because criteria describe what clinical content must be established rather than which exact IDs must appear, any response with sufficient supporting evidence earns credit, and salience weights separate essential omissions from minor details~\cite{arora2025healthbench,gunjal2025rubrics}. Second, applying these rubrics to the response's \textit{citation set} rather than prose alone enforces auditability~\cite{DBLP:journals/corr/abs-2606-15735,soni-etal-2025-overview} and reduces grading ambiguity by checking concrete cited items instead of hedged prose.

To overcome the third obstacle, we built BlindSpot, an automated, open-weight framework that generates instructions and citation-grounded rubrics from de-identified longitudinal EHRs. We used BlindSpot to generate an \aibench{} of \msSynAllInstructions{} instructions from \msRecordsTotal{} patient records, and evaluated \msModels{} closed- and open-weight LLMs on it. To test whether this benchmark reflects clinician judgment, we compared its ranking of the models with their ranking on a separate benchmark of \msAllQuestions{} instructions with physician-curated rubrics. We also tested our omissions scoring method by removing supporting evidence from citation sets that we constructed, and confirmed that errors of omission rose. We release BlindSpot so that health systems can build private, uncontaminated omission benchmarks from their own patient records, behind their own firewalls.

\begin{figure*}[!ht]
\centering
\includegraphics[width=\textwidth]{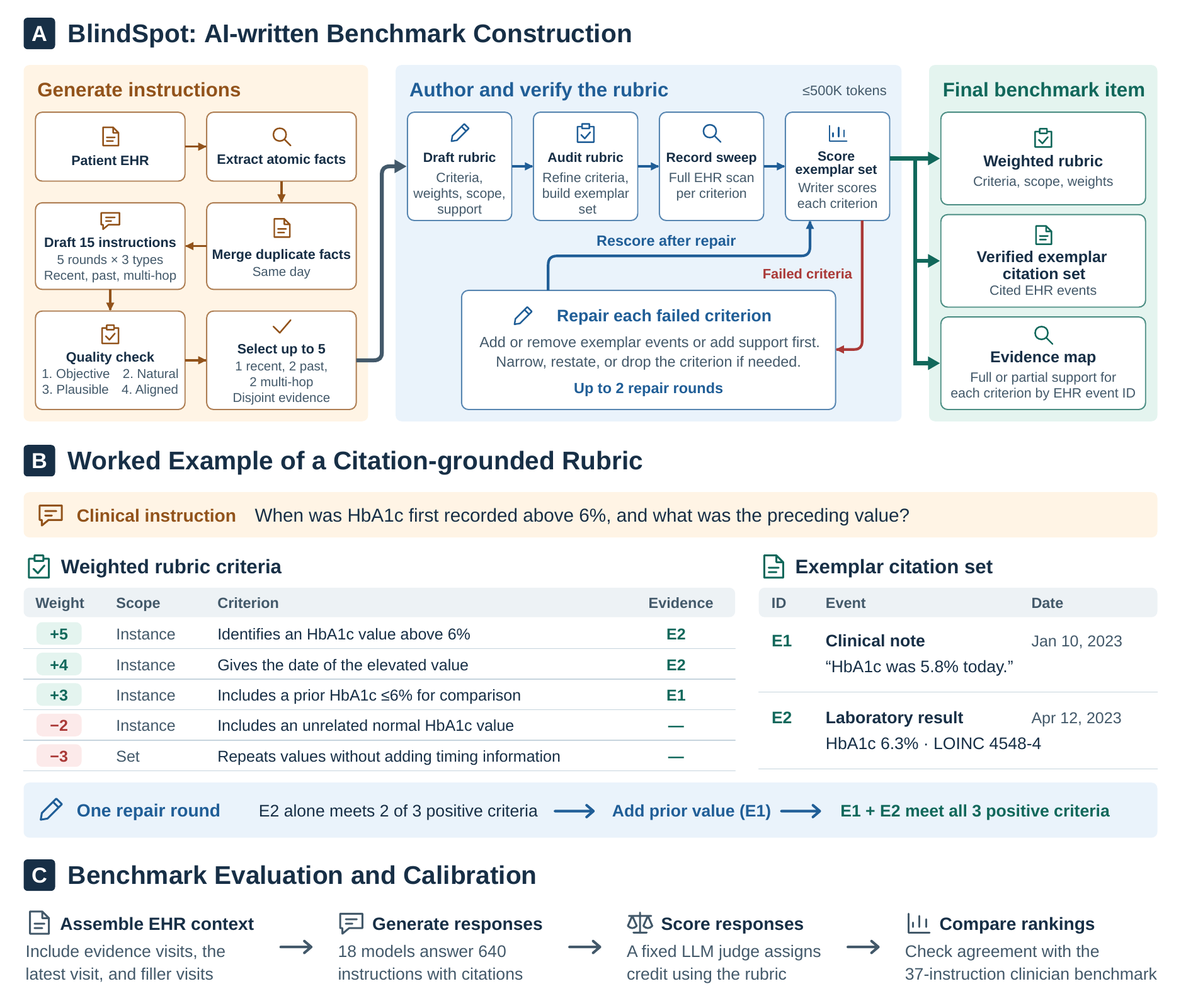}
\caption{\textbf{Overview of BlindSpot, the automated framework that generated the \aibench{}.}
\textbf{(A)} Across \msRecordsTotal{} de-identified MedAlign EHRs (\msRecordsMatched{} charts shared between the clinician and AI-written benchmarks, \msRecordsRandom{} additional randomly selected charts in the AI-written benchmark), structured entries are converted deterministically into atomic facts while Amazon Ergo~1.0 extracts and deduplicates dated facts from notes. Ergo~1.0 drafts up to 15 instructions per record, of which up to five with no shared evidence are kept. For each instruction, Ergo~1.0 drafts rubric criteria, constructs an exemplar citation set, checks its exemplar set against the criteria, and repairs failures for up to two rounds.
\textbf{(B)} Illustrative example showing a rubric, exemplar citation set, and one self-check repair round (synthetic data).
\textbf{(C)} Models answer from a shared $\le 95{,}000$-token answering view, GPT-6 Luna scores each rubric criterion, and rankings are calibrated against the \msAllQuestions{}-instruction clinician benchmark.}
\label{fig:pipeline}
\end{figure*}

\section{Methods}

\subsection{Data Source and Scoring Framework}

All experiments use MedAlign~\cite{DBLP:conf/aaai/FlemingLHJRTBGS24}, a dataset of clinician-written instructions paired with real, de-identified longitudinal EHRs from an academic medical center formatted as chronological OMOP timelines~\cite{overhage2012validation}. Each record contains \textit{events} across eight types: visits, clinical notes, and structured coded entries (diagnoses, medications, procedures, measurements, and observations). Clinical notes are split into sentences so a model can cite either a single note sentence or a structured coded row.

Given an \textit{instruction} $Q_t$ and record $X_{\leq t}$ up to time $t$, an LLM generates an answer $Y$ with inline citations forming a citation set $S$ (Supplementary Box~S1). A query-specific \textit{rubric} $\mathcal{R}_t = \{(r_j, w_j)\}_{j=1}^{K}$ lists plain-English criteria with integer weights $w_j \in [-5, 5]\setminus\{0\}$: positive criteria specify required evidence ($+1$ helpful to $+5$ essential), and negative criteria penalize misleading citations. Both BlindSpot and our clinician workflow share four steps (Supplementary Table~\ref{tab:clinician-vs-automated}): inspect the record, draft weighted criteria, build an \textit{exemplar citation set} earning full marks without penalties, and verify and repair that set.

Our primary judge, GPT-6 Luna (high reasoning effort), scores each criterion as binary $s_j \in \{0, 1\}$ based on the events cited in the model response.
Our primary metric, an \textit{error of omission}, is any positive evidence-requiring criterion marked unmet.
Because a model could reduce omissions by citing indiscriminately, we pair our primary errors of omission metric with four secondary metrics: \textit{signed rubric score} $\text{RS} = (\sum_{j=1}^{K} w_j s_j)/W_+$ (following HealthBench~\cite{arora2025healthbench,hicks2026healthbench}), \textit{positive-only citation sufficiency} $\text{CS} = (\sum_{w_j>0} w_j s_j)/W_+$ (where $W_+ = \sum_{w_j>0} w_j$ is the total weight of the positive criteria), and claim-level \textit{citation precision} and \textit{citation recall}~\cite{DBLP:conf/emnlp/GaoYYC23}, where GPT-6 Luna splits each cited sentence into claims and tests whether the sentence's citations adequately support each claim (\textit{citation recall}) and whether each citation is necessary (\textit{citation precision}, Supplemental Methods).

\subsection{Automated Benchmark Framework}

We implemented BlindSpot using one open-weight model, Amazon Ergo~1.0 (Figure~\ref{fig:pipeline}), across two disjoint MedAlign subsets: \msRecordsMatched{} shared charts (the same patients used in our clinician benchmark) and \msRecordsRandom{} randomly selected charts drawn uniformly from the remaining 238 records.

Following the Benchmark for Retrieving Information in EHRs (BRIE)~\cite{brie}, Ergo~1.0 extracted and deduplicated dated \textit{atomic facts} from clinical notes. We also converted structured EHR events into dated facts, and linked every fact to its source event IDs (Supplementary Sections~\ref{sec:prompts-facts}--\ref{sec:prompts-rubrics}). Ergo~1.0 drafted up to 15 instructions per record, and we kept up to five that shared no evidence. For each instruction, Ergo~1.0 drafted weighted rubric criteria and an exemplar citation set, checked its exemplar set against the rubric, and ran up to two self-check/repair rounds adjusting the exemplar set and criteria as needed to improve rubric quality.

Evaluated LLMs answered from a shared $\le 95{,}000$-token \textit{answering view} containing every criteria-supporting event, the visits those events came from, and the latest visit, padded with random visits where available to fill the token limit. When these visits alone exceeded the limit, we trimmed them but kept every supporting event (Supplemental Methods). Including every required event isolates evidence synthesis from evidence retrieval.

\begin{figure*}[!ht]
  \centering
  \includegraphics[width=\textwidth]{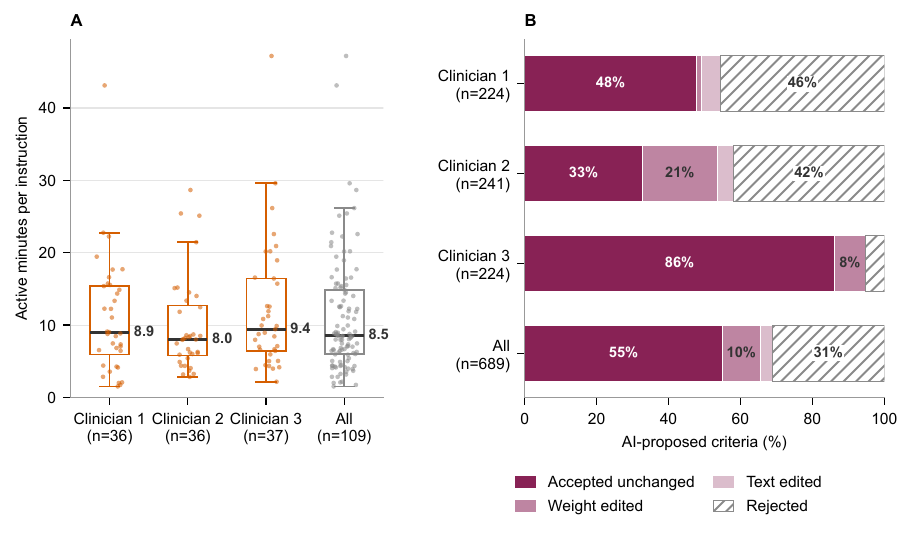}
  \caption{\textbf{Clinician effort to finish a rubric.}
  Three board-certified physicians independently authored rubrics for the same \msAllQuestions{} MedAlign instructions, starting from criteria proposed by GPT-5.4 mini.
  \textbf{(A)} Active physician minutes per instruction, after removing idle gaps longer than 10 minutes, across 109 physician-instruction pairs with usable timestamps (median 8.5 minutes; 20.0 active hours total). Boxes show median and interquartile range, whiskers extend to $1.5\times$ the interquartile range, and dots show individual instructions.
  \textbf{(B)} Fate of the 689 AI-proposed criteria: 55\% were accepted unchanged, 10\% weight-edited, 3\% text-edited (with or without weight edits), and 31\% rejected. Physicians also wrote 12 criteria without AI assistance (Supplementary Table~\ref{tab:rubric-criteria-and-citations}).}
  \label{fig:clinician-effort}
\end{figure*}

\subsection{Clinician Calibration Benchmark}

We built a mirrored \textit{clinician benchmark} of \msAllQuestions{} MedAlign instructions across \msAllQuestions{} patients (Supplementary Table~\ref{tab:question-set}).
Three board-certified physicians independently labeled events (Supplementary Figures~\ref{fig:rubric-workflow} and~\ref{fig:artis}), sent labeled events to GPT-5.4 mini to draft criteria, refined them (by accepting, rejecting, modifying, or adding their own criteria), and built an exemplar citation set. We kept clinicians' rubrics separate to measure inter-clinician agreement (Supplementary Figure~\ref{fig:inter-rubric-agreement}). To isolate the effect of the criteria writer from the instruction writer, Ergo~1.0 also wrote rubrics for the \msAllQuestions{} clinician instructions over identical evidence pools.

\subsection{Evaluated Models and Instrument Validation}
\label{sec:construct-validity}

We evaluated \msModels{} ranked closed- and open-weight models on Amazon Bedrock at default reasoning settings (Supplementary Table~\ref{tab:synthetic-models}). GPT-6 Luna judged every answer.

To validate the behavior of our judge, we ran a model-free \textit{evidence-knockout experiment} on clinician rubrics with manufactured citation sets and verified that (1) complete citation sets yield near-zero omissions, (2) errors of omission increase monotonically as criteria-supporting events are removed from the citation set, and (3) nearly all positive criteria fail when citation sets are constructed using only unrelated events from the patient record. We also tested whether models rank in the same order when omissions are scored from response prose alone instead of citations alone. For this test, we checked the prose of all \msModels{} models against the 471 positive clinician criteria (\msProseInstances{} decisions). Finally, we evaluated \textit{citation precision} across all \msPrecAIModels{} models on both benchmarks.

\subsection{Statistical Analysis, Difficulty Modeling, and Omission Coding}

Every eligible instruction was included in our analyses unless otherwise specified (\msAllQuestions{} clinician-written, \msSynAllInstructions{} AI-written); failed responses---responses with unreadable citations (\msSynAllFilledSetAside{} AI-written, \msAnswersLeftOutClin{} clinician) or model context overflows (\msSynAllFilledContext{} AI-written)---were assumed to meet zero rubric criteria (sensitivity analyses in the Supplement). We computed Spearman's $\rho$ with 95\% percentile intervals from 10,000 patient-cluster bootstraps (Supplemental Methods).

We used Ergo~1.0 to categorize each response's errors of omission into eight mutually exclusive error types based on the answer, the response's cited items, the available evidence, and the LLM judge's reasoning (Supplementary Table~\ref{tab:cause-definitions}). To identify drivers of increased omission errors, we fitted a logistic regression across 106,664 answered verdicts on the 6,033 positively weighted AI-written criteria and corresponding patient records (Supplementary Tables~\ref{tab:difficulty-features} and~\ref{tab:verdict-predictions}).

\section{Results}

\subsection{AI-written and Clinician Benchmark Construction}

Across \msRecordsTotal{} MedAlign EHRs, the automated pipeline generated \msSynAllInstructions{} instructions and \msCriteriaTotal{} weighted criteria (median \msCriteriaMedianMatched{} per instruction; 6,033 positive). Self-check pass rates rose across two repair rounds from \msLoopRZeroPooled{} to \msLoopRTwoPooled{} (409 to 625 of \msSynAllInstructions{} rubrics), with 491 of 607 repairs adding missing events to the exemplar citation set (Supplementary Figure~\ref{fig:rubric-loop}). Independently judged by GPT-6 Luna, exemplar sets earned full marks on \msExamplePassPctPooled{} (550 of \msSynAllInstructions{}) of rubrics. Building all \msSynAllInstructions{} instructions cost \msCostBuild{} (\msCostBuildPerQuestion{} per instruction) at current US-based token rates via Amazon Bedrock.

Authoring the \msAllQuestions{}-instruction clinician benchmark required 20 active physician hours across 109 timed pairs (median 8.5 minutes per instruction; Figure~\ref{fig:clinician-effort}A). Clinicians finalized 87\% of rubrics after a single AI drafting pass (97\% within two). Of GPT-5.4 mini's 689 proposed criteria, clinicians accepted 55\% unchanged, edited weights for 10\%, edited the text for 3\%, and rejected 31\% (Figure~\ref{fig:clinician-effort}B; Supplementary Table~\ref{tab:rubric-criteria-and-citations}).

\begin{figure*}[!ht]
  \centering
  \includegraphics[width=0.82\textwidth]{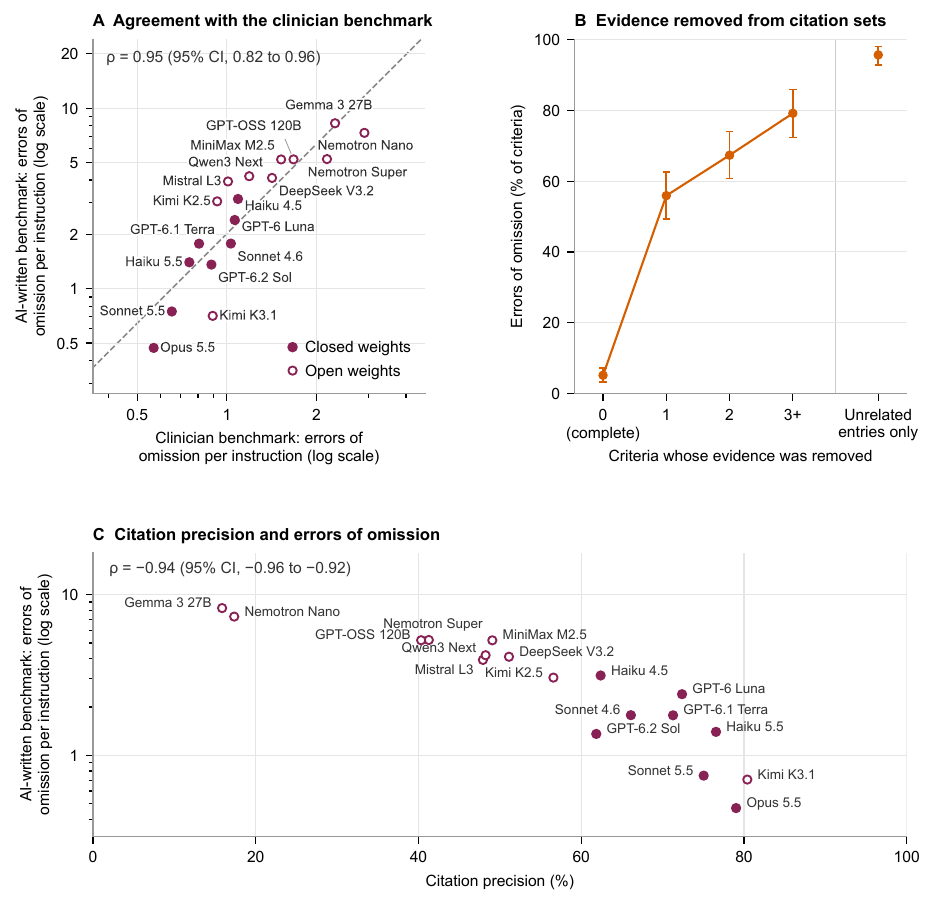}
  \caption{\textbf{Calibration with the clinician benchmark, evidence knockout, and citation precision.}
  \textbf{(A)} Mean errors of omission per instruction across \msModels{} models on the clinician benchmark (\msAllQuestions{} instructions) versus the \aibench{} (all \msSynAllInstructions{} instructions on \msRecordsTotal{} records; log scales; per-model 95\% intervals in Supplementary Table~\ref{tab:model-errors-by-benchmark}). Dashed line: log--log fit (slope 1.65). Shared charts alone reach $\rho = \msRhoSame{}$ (95\% percentile interval, \msRhoSameCI{}; Supplementary Figure~\ref{fig:agreement-shared}). Rank-correlation intervals are 95\% patient-bootstrap percentile intervals (10,000 resamples, Supplemental Methods).
  \textbf{(B)} Model-free evidence knockout on clinician rubrics (GPT-6 Luna verdicts): removing events linked to 1, 2, or 3+ criteria raises unmet positive criteria from 5\% (complete sets) to 56\%, 67\%, and 79\%; sets with only unrelated events reach 96\% (replacing removed events with unrelated events shifts omissions by $-0.01$ per set, 95\% CI $-0.05$ to $0.03$). Bars show 95\% instruction-bootstrap intervals (5,000 resamples).
  \textbf{(C)} Mean citation precision against errors of omission across \msPrecAIModels{} models on all \msPrecAIQuestions{} AI-written instructions (log omissions axis; filled, closed weights; hollow, open weights; $\rho =$ \msPrecAIRhoPrecision{}, 95\% percentile interval \msPrecAIRhoPrecisionCI{}, bootstrap median \msPrecAIRhoPrecisionMedian{}). A citation counts toward the precision numerator if it fully supports a claim or if removing it leaves a claim unsupported; the precision denominator is every citation. Chart subsets reach $\rho =$ \msPrecSharedRhoPrecision{} (shared) and \msPrecRandomRhoPrecision{} (randomly selected). Supplementary Figure~\ref{fig:precision-clinician} shows the clinician benchmark.}
  \label{fig:validity}
\end{figure*}

\subsection{Calibration Against Clinicians and Instrument Validity}

Across all \msModels{} models, rankings on the \msSynAllInstructions{}-instruction \aibench{} closely matched those on the clinician benchmark ($\rho = \msRhoPooled{}$; 95\% percentile interval, \msRhoPooledCI{}; Figure~\ref{fig:validity}A, Supplementary Table~\ref{tab:model-errors-by-benchmark}), holding on both the \msRecordsRandom{} randomly selected charts ($\rho = \msRhoTypical{}$, \msRhoTypicalCI{}; Supplementary Table~\ref{tab:robustness}) and the \msRecordsMatched{} shared charts ($\rho = \msRhoSame{}$, \msRhoSameCI{}; Supplementary Figure~\ref{fig:agreement-shared}). 
Simply ranking models by how many events they cited, from most to fewest, matched the clinician ranking weakly or not at all ($\rho = \msCiteRhoClin{}$; 95\% percentile interval, \msCiteRhoClinCI{}, using citations on the clinician benchmark; $\rho = \msCiteRhoPooled{}$, \msCiteRhoPooledCI{}, on the \aibench{}).

Calibration held across judges and rubric authors. When a second judge (Claude Haiku~5.5) scored all clinician instructions and a random sample of AI-written instructions, agreement between the two benchmarks remained high ($\rho = \msHaikuRhoPooled{}$; 95\% percentile interval, \msHaikuRhoPooledCI{}; Supplementary Table~\ref{tab:robustness}). The two judges gave the same verdict on \msJudgeAgreeClin{} of clinician criteria. To separate rubric authoring from instruction authoring, we also had Ergo~1.0 write rubrics for the \msAllQuestions{} clinician instructions; model rankings under Ergo~1.0's rubrics matched those under clinician rubrics at $\rho = \msPartTwoRho{}$ (\msPartTwoRhoCI{}), comparable to agreement among the three physicians themselves ($\rho = \msAgreeCLNL{}$--\msAgreeNLMP{}; Kendall's $W = \msAgreeKendallW{}$, \msAgreeKendallWCI{}; Supplementary Figure~\ref{fig:inter-rubric-agreement}). Calibration also held across scoring rules, chart subsets, and model exclusions ($\rho = \msRhoSizeLargeMatched{}$ to \msShareRhoTypical{}; Supplementary Table~\ref{tab:robustness}, Supplementary Figures~\ref{fig:validity-answered} and~\ref{fig:subgroup-calibration}).

Three checks support our approach toward scoring omissions based on citation-grounded rubrics. First, in the evidence-knockout experiment (Figure~\ref{fig:validity}B), progressively removing chart events linked to 1, 2, or 3+ clinician criteria increased the proportion of unmet positive criteria monotonically from 5\% on complete sets to 56\%, 67\%, and 79\%, reaching 96\% when only unrelated events remained. Replacing removed evidence with unrelated events had no measurable effect (change in omissions, $-0.01$ per set; 95\% CI, $-0.05$ to $0.03$). Second, across all \msPrecAIQuestions{} AI-written instructions, models with fewer omissions exhibited higher citation precision---meaning a higher share of their citations supported their stated claims ($\rho =$ \msPrecAIRhoPrecision{}; 95\% percentile interval, \msPrecAIRhoPrecisionCI{}; Figure~\ref{fig:validity}C, Supplementary Table~\ref{tab:citation-precision-ai}), with the same pattern on the clinician benchmark ($\rho =$ \msPrecRhoPrecision{}, \msPrecRhoPrecisionCI{}; Supplementary Figure~\ref{fig:precision-clinician}, Supplementary Table~\ref{tab:citation-precision}). Thus, while citing indiscriminately could reduce errors of omission in theory, it did not drive strong performance in practice: models that performed best on our primary omissions metric also grounded their claims more precisely. Third, when we evaluated clinician-benchmark LLM answers from response prose alone without citations, prose-based model rankings closely tracked citation-based rankings ($\rho = \msProseRho{}$; 95\% percentile interval, \msProseRhoCI{}; Supplemental Methods).

\begin{figure*}[!ht]
  \centering
  \includegraphics[width=\textwidth]{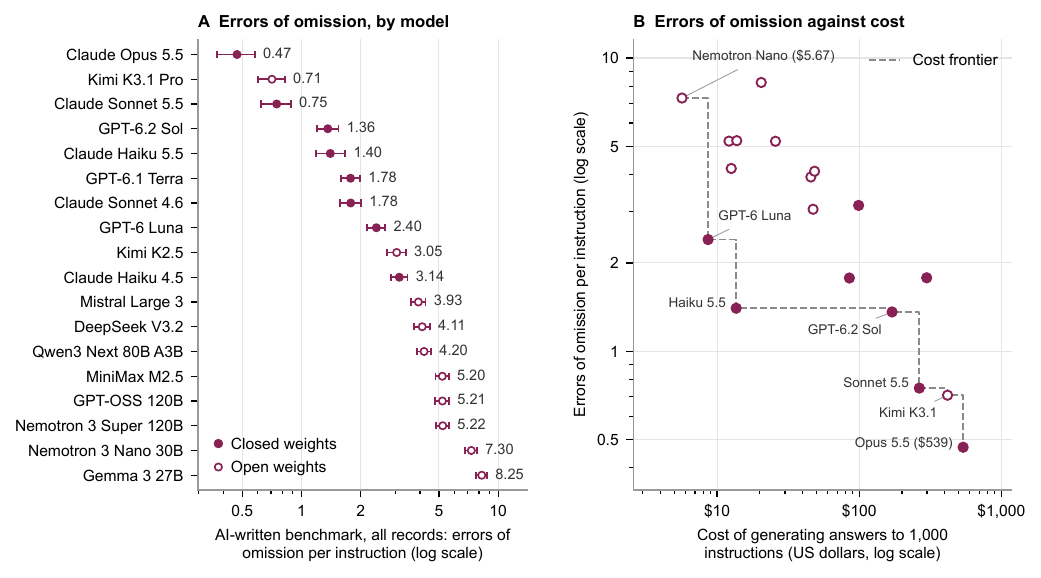}
  \caption{\textbf{Errors of omission by model and against generation cost.}
  \textbf{(A)} Mean errors of omission per instruction (log scale, 95\% patient-bootstrap intervals) for all \msModels{} models across all \msSynAllInstructions{} instructions of the \aibench{} (\msRecordsTotal{} records: \msQuestionsMatched{} instructions on shared charts and \msQuestionsRandom{} on randomly selected charts), counting a failed answer as meeting no positive criterion. \msSynAllBestModel{} outperforms all 17 other models.
  \textbf{(B)} Errors of omission against API generation cost per 1,000 instructions (log scales; filled, closed weights; hollow, open weights). Dashed line: seven-model cost frontier (\msSynAllFrontier{}). Costs use API token counts at Amazon Bedrock list prices and exclude judging.}
  \label{fig:ranking-cost}
\end{figure*}

\subsection{Model Performance, Discrimination, and Cost Frontier}

Across all \msSynAllInstructions{} AI-written instructions, mean errors of omission per instruction varied \msSynAllWorstOverBest{}-fold across the \msModels{} models (Figure~\ref{fig:ranking-cost}A, Supplementary Table~\ref{tab:model-errors-by-benchmark}), ranging from \msSynAllBestModel{} at \msSynAllBestOmissions{} omissions per instruction (95\% CI, \msSynAllRankACI{}; on average, \msSynAllRankAShare{}\% of an instruction's positive criteria unmet) to \msSynAllWorstModel{} at \msSynAllWorstOmissions{} (95\% CI, \msSynAllRankRCI{}; on average, \msSynAllRankRShare{}\%). Open-weight \msSynAllRankBModel{} ranked second at \msSynAllRankBOmissions{} omissions per instruction (95\% CI, \msSynAllRankBCI{}), closely matching closed-weight \msSynAllRankCModel{} at \msSynAllRankCOmissions{} (95\% CI, \msSynAllRankCCI{}).

Reducing omissions per instruction followed a seven-model cost frontier spanning a 95-fold range in spend, from \$\msSynAllCostMin{} per 1,000 model responses (\msSynAllCostMinModel{}, \msSynAllFrontAOmissions{} omissions) to \$\msSynAllCostMax{} (\msSynAllBestModel{}, \msSynAllBestOmissions{}; Figure~\ref{fig:ranking-cost}B): moving from \msSynAllFrontCModel{} (\$\msSynAllFrontCCost{}, \msSynAllFrontCOmissions{}) to \msSynAllFrontEModel{} (\$\msSynAllFrontECost{}, \msSynAllFrontEOmissions{}) raised spend per response 19-fold, and reaching \msSynAllBestModel{} more than doubled spend again.

\begin{figure*}[!ht]
  \centering
  \includegraphics[width=0.84\textwidth]{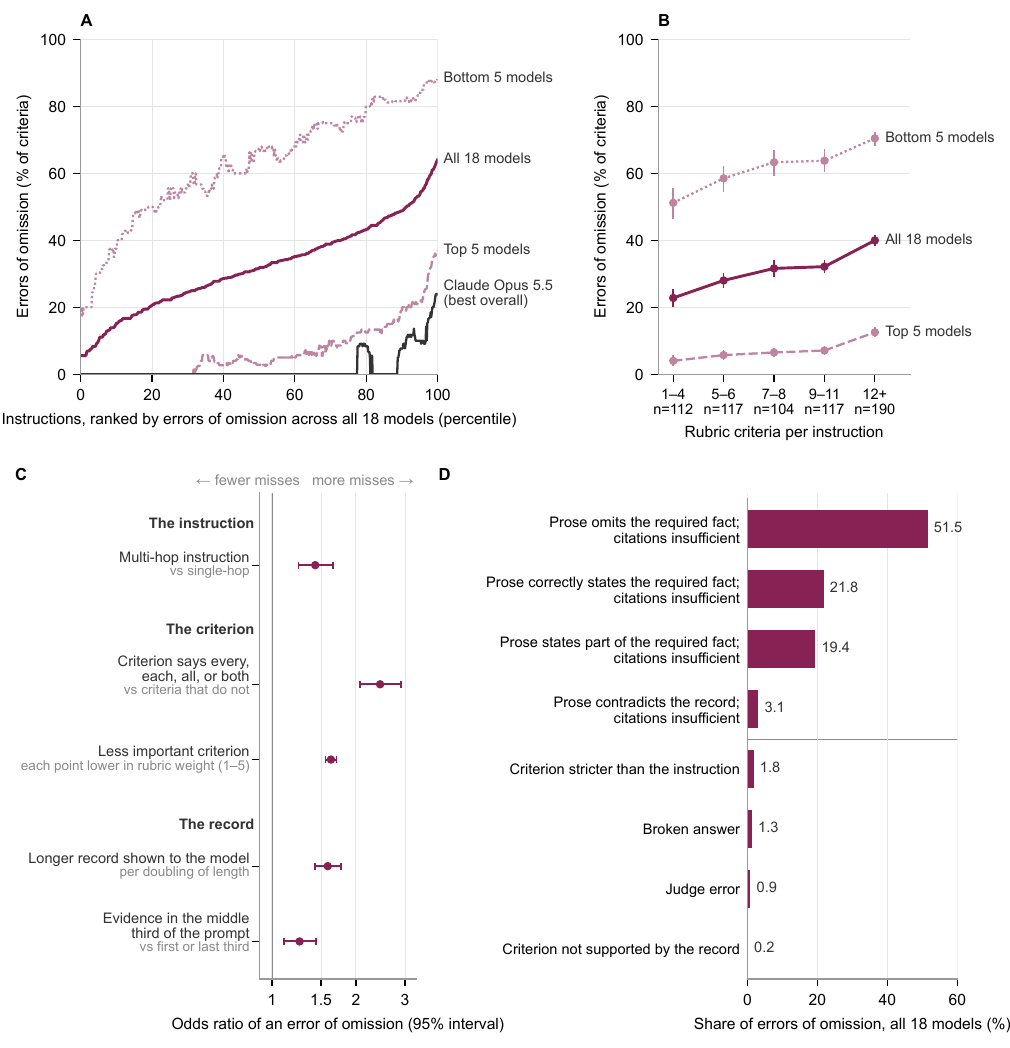}
  \caption{\textbf{Variation in difficulty across instructions and why errors of omission occurred.}
  \textbf{(A)} Share of positive criteria omitted on each of the \msSynAllInstructions{} AI-written instructions, for \msSynAllBestModel{} alone (best overall) and averaged over the top 5, all \msModels{}, and bottom 5 models. Instructions are sorted along the horizontal axis by the all-model average, from lowest to highest. Lines are smoothed: each point is the median of an instruction and its 15 neighbors on each side (fewer at the ends). \msSynAllBestModel{} omitted nothing on 77.5\% of instructions; its line is zero across most of the axis.
  \textbf{(B)} Mean omission share by number of positive criteria per instruction (95\% patient-bootstrap intervals, 2,000 resamples). A greater proportion of positive criteria are missed when more positive criteria are present in the rubric.
  \textbf{(C)} Odds ratios of an error of omission from a logistic regression across 106,664 answered verdicts. The panel shows the five features with an adjusted $P$ value below 0.05 (Supplementary Table~\ref{tab:verdict-predictions}).
  \textbf{(D)} Causes of all 36,636 omissions in completed answers, as categorized by Amazon Ergo~1.0. In 74.0\% of omissions, neither the prose nor the citations established the required fact (the prose omitted it, stated part of it, or contradicted the record). In 21.8\%, the prose stated it correctly but the citations were insufficient. The remaining 4.2\% were unsupported or over-strict criteria, broken answers, or judge errors (Supplementary Table~\ref{tab:miss-coding}).}
  \label{fig:difficulty}
\end{figure*}

\subsection{Instruction Difficulty and Causes of Residual Omissions}

Omission rates varied sharply across instructions (Figure~\ref{fig:difficulty}A): \msSynAllBestModel{} met every positive criterion on 496 of \msSynAllInstructions{} instructions (77.5\%), yet every model missed at least one criterion on \msSynAllAllMissed{} (13.3\%), counting a failed answer as missing every criterion. The proportion of positive criteria unmet climbed steadily with rubric size (Figure~\ref{fig:difficulty}B), from 22.8\% (1--4 criteria) to 40.0\% (12+ criteria) across all models.

In the adjusted logistic regression across 106,664 answered verdicts (Figure~\ref{fig:difficulty}C, Supplementary Table~\ref{tab:verdict-predictions}), five features raised the odds of an omission (all adjusted $P < 0.01$): exhaustive criteria containing ``every'', ``each'', ``all'', or ``both'' (odds ratio [OR] 2.44, 95\% CI 2.07--2.90), lower criterion weight (OR 1.63 per point lower, 95\% CI 1.56--1.70), longer answering views (OR 1.59 per doubling, 95\% CI 1.43--1.76), instructions requiring synthesis across time points or facts (``multi-hop'' vs.\ ``single-hop''; OR 1.43, 95\% CI 1.24--1.65), and evidence starting in the middle third of the prompt (OR 1.26, 95\% CI 1.10--1.44). Unadjusted shares by instruction type, criterion weight, and criterion type showed the same direction (Supplementary Figure~\ref{fig:where-omissions-fall}). Averaged across all \msModels{} models, even essential ($+5$) criteria went unmet in \msSynAllUnmetWFive{}\% of verdicts.

Categorizing all 36,636 omissions in completed responses with Ergo~1.0 showed that most were genuine model shortfalls (Figure~\ref{fig:difficulty}D): 74.0\% (95\% CI, 72.5\%--75.5\%) lacked the required fact in both prose and citations, 21.8\% (20.5\%--23.2\%) stated it in prose without sufficient citations, and 4.2\% (3.6\%--4.8\%) reflected unsupported or over-strict criteria, malformed or incomplete model responses, or judge errors (Supplementary Table~\ref{tab:miss-coding}).

\section{Discussion}

Errors of omission remain a clinical safety bottleneck in LLM instruction following over longitudinal EHRs. Even when the prompt contained every required chart event, the strongest model (\msSynAllBestModel{}) still committed \msSynAllBestOmissions{} errors of omission per instruction, and every evaluated model missed at least one required finding on \msSynAllAllMissed{} of \msSynAllInstructions{} instructions (13.3\%). Categorizing all 36,636 omissions in completed responses confirms that citation-grounded rubrics capture real clinical shortfalls, with 74.0\% of omissions lacking the required fact in both prose and citations. Omissions were most likely on instructions requiring synthesis across time points or facts, on criteria requiring exhaustive enumeration, with longer answering views, and when evidence started in the middle third of the prompt.

These findings support shifting clinician effort in benchmark development from manual authoring to calibration and review~\cite{brie,unell2026metricmatch}. Replicating this workflow with BlindSpot across \msRecordsTotal{} records reproduced model rankings from the clinician benchmark ($\rho = \msRhoPooled{}$) at \msCostBuildPerQuestion{} per instruction and rubric, compared with a median of 8.5 active physician minutes just to curate a single rubric. Releasing BlindSpot lets health systems run it behind institutional firewalls to build private, uncontaminated omission benchmarks over their own patients and EHR schemas, calibrated against a modest local clinician sample.

For health-system deployment, the omission--cost frontier exposes a stark tradeoff between safety, operating cost, and vendor dependence. Reaching the lowest omission rate (\msSynAllBestModel{}, \msSynAllBestOmissions{} omissions per response at \$\msSynAllCostMax{} per 1,000 responses) required nearly 40 times the spend of \msSynAllFrontCModel{} (\msSynAllFrontCOmissions{} omissions at \$\msSynAllFrontCCost{}), leaving high-volume clinical deployments expensive and reliant on a single proprietary provider. Open-weight models have begun closing the capability gap---\msSynAllRankBModel{} ranked second overall (\msSynAllRankBOmissions{} errors of omission per instruction), closely matching \msSynAllRankCModel{} (\msSynAllRankCOmissions{} omissions per instruction)---but not yet at low cost (\$\msSynAllFrontFCost{} per 1,000 responses, whereas open-weight models under \$50 still committed 3.05--8.25 omissions per instruction). Developing affordable, locally hostable open-weight models with frontier-level omission control is therefore an urgent priority. Regenerable event-linked rubrics can both track progress as static sets saturate and guide model improvement efforts~\cite{gunjal2025rubrics,yang2026healthscore}.

Our study has several limitations. First, our clinician benchmark draws \msAllQuestions{} instructions from one health system and three physicians sharing one drafting model (GPT-5.4 mini), which may increase inter-clinician similarity despite independent labeling and 31\% rejection. 
Second, we evaluated only one open-weight rubric writer (Ergo~1.0); testing other writers and live retrieval pipelines is needed. Third, we do not analyze the clinical severity of errors of omission or quantify the harms they might cause. Prospective studies linking omissions to downstream clinical harm could help anchor the potential impact and importance of reducing omissions.

\section*{Code and Dataset Availability}
All MedAlign-derived artifacts (clinician rubrics, search plans, candidate pools, labeled events, and \aibench{} outputs) are available via restricted access on Redivis to authorized MedAlign users under the MedAlign Data Set License 1.0 for lawful, non-clinical scientific research only. Code for BlindSpot, the analyses, and the figures is released in the project repository (\url{https://github.com/frieslab-stanford/blindspot}); ARTIS (the software that physician annotators used to construct the clinician benchmark) is publicly available under the Apache License 2.0 (\url{https://github.com/smarterdx/artis}).

\section*{AI Assistance Statement}
LLMs were used to edit the manuscript and provide feedback, and coding agents assisted with software implementation and analysis scripts. All scientific experiments were designed and reviewed by the authors. Clinician rubric drafting used \texttt{gpt-5.4-mini-2026-03-17} (May 12--28, 2026).

\section*{Ethics Statement}
Patient data were analyzed under IRB guidelines in the MedAlign data use agreement~\cite{DBLP:conf/aaai/FlemingLHJRTBGS24}. All generated materials are for research use only and not intended for clinical deployment.

\section*{Acknowledgements}
JAF received support from NIH/NLM award R01LM014795 and Weill Cancer Hub West (Project IMPACT-AI). Content is solely the responsibility of the authors.

\bibliographystyle{unsrt}
\bibliography{references}

\clearpage
\section*{Supplemental Appendix}

\setcounter{table}{0}
\renewcommand{\thetable}{S\arabic{table}}
\setcounter{figure}{0}
\renewcommand{\thefigure}{S\arabic{figure}}
\renewcommand{\theHtable}{S\arabic{table}}
\renewcommand{\theHfigure}{S\arabic{figure}}

\subsection*{Supplemental Methods}

This appendix explains in more detail how we built the two benchmarks, how we scored answers, and how we tested whether the scores can be trusted. Supplementary Table~\ref{tab:terms} defines the terms we use.

\begin{table}[!ht]
\centering
\small
\caption{\textbf{Terms used in this appendix.}}
\label{tab:terms}
\begin{tabularx}{\linewidth}{@{}lX@{}}
\toprule
\textbf{Term} & \textbf{Meaning} \\
\midrule
Instruction & A question or request about one patient's record. \\
Event & One dated entry in a record: a visit, a clinical note, or a coded entry such as a diagnosis, medication, or measurement. \\
Rubric & The list of weighted criteria used to score answers to one instruction. \\
Criterion & One statement about an answer's citations that is either true or false, such as ``The citation set includes at least one HbA1c result.'' Meeting a positive criterion earns points. Meeting a negative criterion loses points. \\
Exemplar citation set & Events chosen by the rubric's author to meet every positive criterion and no negative criterion. \\
Judge & The LLM that decides whether an answer's citations meet each criterion. GPT-6 Luna is the main judge. \\
Error of omission & A positive criterion that requires evidence and that the judge marked unmet. \\
Prose & The written text of an answer, without its citations. \\
Failed answer & An answer whose citations could not be read, or that a model could not give because the prompt was too long. We count a failed answer as meeting no criterion unless we say otherwise. \\
Clinician benchmark & \msAllQuestions{} instructions written by clinicians, with rubrics written by three physicians. \\
AI-written benchmark & \msSynAllInstructions{} instructions and rubrics written by Ergo~1.0. \\
Ergo~1.0 & The open-weight LLM that wrote the AI-written benchmark. It is not one of the \msModels{} models we evaluated. \\
Shared charts & The \msRecordsMatched{} patient records used in both the clinician and AI-written benchmarks. \\
Randomly selected charts & The other \msRecordsRandom{} patient records, used only in the AI-written benchmark. \\
Answering view & The part of a record that models read when answering an AI-written instruction. \\
Candidate pool & The part of a record that physicians and models read for a clinician instruction. \\
$\rho$ & Spearman correlation between two rankings. A value of 1 means the same order, and 0 means no relationship. \\
\bottomrule
\end{tabularx}
\end{table}

\subsubsection*{Building the AI-written benchmark}

\paragraph{Writing the instructions.}
We wanted instructions that a clinician would plausibly ask, that the record could answer, and that drew on more than one part of the chart. Ergo~1.0 wrote them in three steps (prompts in Sections~\ref{sec:prompts-facts} and~\ref{sec:prompts-instructions}).

First, we turned each record into a list of short, dated \textit{atomic facts}, each linked to the events that support it. Coded entries (e.g., labs, vitals, medications) were converted into atomic facts deterministically. Ergo~1.0 extracted facts from the clinical notes and merged duplicates.

Second, Ergo~1.0 read the facts and drafted up to 15 instructions per record, in three types. \textit{Single-hop recent} instructions ask about one finding from the last two years of the record. \textit{Single-hop past} instructions ask about one finding from before then. \textit{Multi-hop} instructions require combining findings or comparing time points. For every type, the answer had to be supported by at least two different notes or coded entries.

Third, Ergo~1.0 checked each draft. A draft passed only if it had one objectively correct answer, was phrased the way a clinician would ask it, and mattered to the patient's current care. Code then chose five passing drafts per record at random: one single-hop recent, two single-hop past, and two multi-hop. No two chosen drafts could share a supporting event. When a record had too few passing drafts of one type, we used other types instead.

\paragraph{Writing and checking the rubrics.}
A rubric is fair only if the record contains the evidence it asks for. Ergo~1.0 therefore tested every rubric against the patient record before we used it (prompts in Section~\ref{sec:prompts-rubrics}).

For each instruction, Ergo~1.0 read the record, drafted weighted criteria, revised them in a second pass, and built an exemplar citation set. It then searched the whole record for every event that supports each criterion. Finally, it scored its own exemplar citation set against the rubric. When the exemplar set did not satisfy a criterion, Ergo~1.0 either added or removed events, or clarified, narrowed, or dropped the criterion. It then scored the affected criteria again. Each rubric went through at most two rounds of repair.

\begin{figure*}[!ht]
  \centering
  \includegraphics[width=\textwidth]{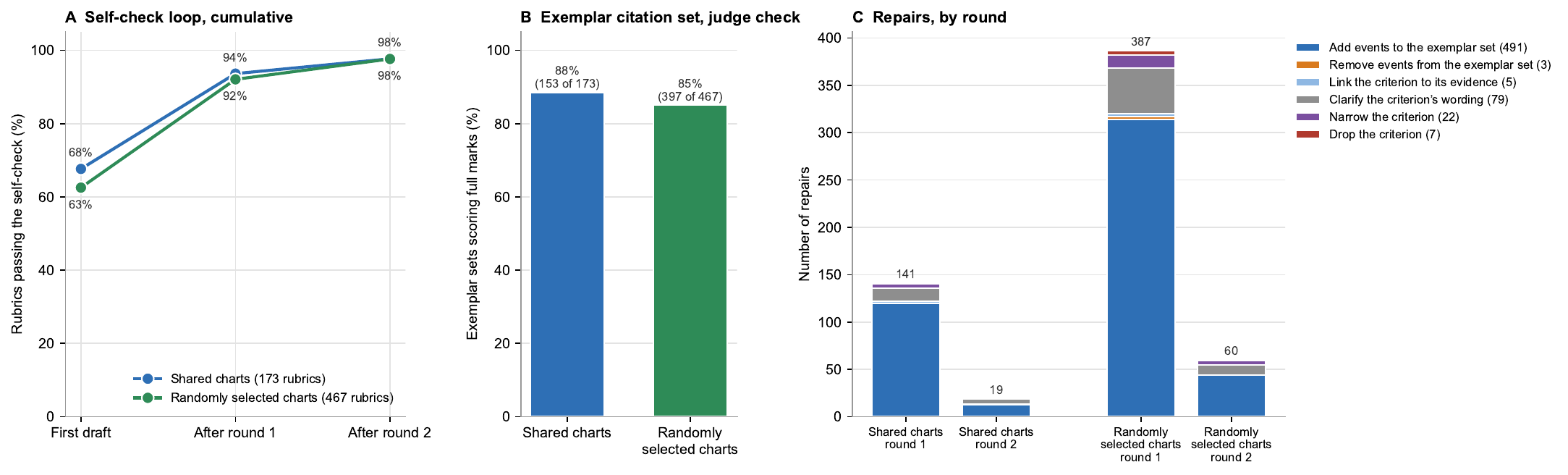}
  \caption{\textbf{Ergo~1.0 checks and repairs its own rubrics.}
  \textbf{(A)} Share of rubrics whose exemplar citation set met every positive criterion and no negative criterion when Ergo~1.0 scored it: on the first draft and after each round of repair.
  \textbf{(B)} The same check by a different model. After the repairs, GPT-6 Luna gave full marks to \msExamplePassMatched{} exemplar citation sets on shared charts and \msExamplePassRandom{} on randomly selected charts.
    \textbf{(C)} Number and type of repairs in each round. The legend gives the total for each type. Two types change the exemplar citation set: adding events that a criterion needs, or removing misleading events. Four change the criterion. \textit{Link} records which events support a criterion that had none listed. \textit{Clarify} rewords a criterion without changing its meaning. \textit{Narrow} makes a criterion ask for less, because the record did not support all of it. \textit{Drop} deletes a criterion that the record cannot support or that repeats another. After round 2, \msLoopNotConvergedMatched{} rubrics on shared charts and \msLoopNotConvergedRandom{} on randomly selected charts still did not pass.}
  \label{fig:rubric-loop}
\end{figure*}

Most repairs (491 of 607) added events that were missing from the exemplar citation set. After two rounds, \msLoopNotConvergedMatched{} of \msLoopRubricsMatched{} rubrics on shared charts and \msLoopNotConvergedRandom{} of \msLoopRubricsRandom{} on randomly selected charts still had a criterion that the exemplar citation set did not satisfy (Supplementary Figure~\ref{fig:rubric-loop}). We kept these rubrics in the benchmark.

\paragraph{Choosing what each model reads.}
We wanted to test how well LLMs use the evidence available to them in responding to EHR-grounded instructions, isolating response quality from retrieval quality. We did not want an evaluated model to miss a criterion because the evidence was absent from its prompt. For each instruction, every evaluated model read the same answering view. This view held all events from every visit containing evidence that supported one or more rubric criteria. We added to the answering view the latest visit, and then randomly chosen visits until the view reached 95,000 tokens (\texttt{cl100k\_base} tokenizer) or the record had no more visits. For 74 of the \msSynAllInstructions{} instructions, the visits containing evidence and the latest visit did not fit within 95,000 tokens. For these, we kept every supporting event and the latest event. We then added other events from the same visits, starting with those closest in time to the supporting events, for as long as they fit.

For 38 of the 678 AI-written instructions, the evidence alone exceeded 95,000 tokens. We excluded these instructions from the final benchmark dataset, leaving \msSynAllInstructions{}. After this exclusion, \msMixOtherMatched{} of \msMixRecordsMatched{} shared charts and \msMixOtherRandom{} of \msMixRecordsRandom{} randomly selected charts did not have the planned mix of five instructions. Of these, \msMixShortMatched{} and \msMixShortRandom{} had fewer than five.

Five records (\msLongRecordsMatched{} shared chart and \msLongRecordsRandom{} randomly selected charts) exceeded 500,000 tokens as formatted for Ergo~1.0 (with event labels and dates), too long for Ergo~1.0 to read at once. For these, Ergo~1.0 wrote instructions from a random sample of dates, drafted each rubric from the relevant part of the record, and then searched the full record in pieces for supporting events. Leaving these records out barely changed the agreement between benchmarks (Supplementary Table~\ref{tab:robustness}).

\paragraph{Running the models.}
We ran \msModels{} models at their default settings on Amazon Bedrock, plus Claude Sonnet~5.5 at a lower reasoning effort as a check (Supplementary Table~\ref{tab:synthetic-models}). We did not set a temperature.

Of 11,520 answers to AI-written instructions, 179 failed. In 168, the citations could not be read. In the other 11, the prompt was too long for the model (Nemotron 3 Super 120B or Gemma 3 27B), because each provider counts tokens differently. Of 666 answers to clinician instructions, 25 failed.

Building the AI-written benchmark cost \msCostBuild{}, or \msCostBuildPerQuestion{} per instruction. Evaluating all the models on it cost another \msCostEvalPerQuestion{} per instruction: \msCostAnswers{} in total for answers and \msCostJudge{} for judging.

\subsubsection*{Building the clinician benchmark}

\paragraph{Gathering candidate evidence.}
The instructions and records come from MedAlign (Supplementary Table~\ref{tab:clinician-vs-automated} compares how we built the clinician benchmark vs. the AI-written benchmark). These records hold up to 5,134 events, too many for a physician to realistically review for every instruction. We therefore gathered a smaller candidate pool of possibly relevant events for each instruction. GPT-5.4 mini split the instruction into three to six search tasks, which a clinician reviewed. GPT-5.5 (medium reasoning effort) then searched the record for each task and refined its searches over up to six rounds. The resulting agentically retrieved candidate pools held a median of 173 events (range, 36 to 464). Physicians wrote rubrics from the pool, and models answered from the same pool.

\paragraph{Writing the rubrics.}
Three board-certified physicians wrote rubrics independently, so that we could measure how closely they agreed. Two wrote rubrics for 36 instructions and one for all \msAllQuestions{}, giving 109 rubrics. For each instruction, the physician labeled events in the candidate pool as \textit{Must Include}, \textit{May Include}, or \textit{Do Not Include}. GPT-5.4 mini proposed criteria from those labels, and the physician accepted, edited, or rejected each AI-proposed criterion. Physicians could also write their own criteria without any AI assistance. The final rubrics contained 486 criteria: 471 positively weighted and 15 negatively weighted (Supplementary Table~\ref{tab:rubric-criteria-and-citations}).

\paragraph{Deciding which criteria count as errors of omission.}
An error of omission means that an answer lacked evidence it needed. We therefore count as errors of omission only positive criteria that require supporting evidence from the record and that the answer's citations did not meet. To identify them, Claude Haiku~5.5 labeled what each criterion requires, such as at least one event or every instance of something (Supplementary Table~\ref{tab:rubric-criteria-taxonimy}). Claude Haiku~5.5 labeled each criterion three times without seeing any model's answer, and we used the majority label.

Of the 471 positive clinician criteria, 444 required evidence and counted toward errors of omission. The other 27 did not: 26 asked for something to be left out, and one was blank. On the shared charts, every positive AI-written criterion required evidence. We therefore counted every positive criterion on the randomly selected charts toward errors of omission without explicitly labeling them.

\paragraph{Resolving disagreements between physicians.}
We asked whether a rubric that all three physicians agreed on would score models differently. The physicians jointly reviewed \msAdjQuestions{} instructions, chosen because models scored low on them and the physicians' rubrics disagreed. An LLM first merged the physicians' criteria for these \msAdjQuestions{} instructions into \msAdjCriteriaPre{} criteria, and the joint review left \msAdjCriteriaPost{} (Supplementary Table~\ref{tab:adjudication-summary}). We scored the same LLM answers with both the pre-adjudicated and post-adjudicated rubrics.

Average scores were similar. Answers met \msAdjSuffPre{} of the positive criterion weight before the review and \msAdjSuffPost{} after it (difference, \msAdjSuffDiff{}; 95\% CI, \msAdjSuffDiffCI{}). Model rankings shifted more on some instructions than on others ($\rho = \msAdjSuffRhoMin{}$ to \msAdjSuffRhoMax{}). All other analyses use the physicians' separate rubrics.

\subsubsection*{Scoring answers}

\paragraph{Judging each criterion.}
The judge, GPT-6 Luna, considered one criterion at a time. It saw the events that the answer cited, but not the answer's prose. When an answer cited one sentence of a note, only that sentence could count toward meeting a criterion.

Some criteria cannot be judged from the cited events alone. For example, to decide whether an answer cited every diabetes medication, the judge must know all of the diabetes medications that the patient's record contains. GPT-6 Luna therefore first decided whether a criterion requires seeing the uncited events in addition to cited events. Uncited events could help the judge identify what is missing, but they could never count toward meeting a criterion. Claude Haiku~5.5, our second judge, reused these same routing decisions, so the two judges differ only in their verdicts.

GPT-6 Luna, Claude Haiku~5.5, and Claude Opus~5.5 each judged or labeled answers in this study, and we also evaluated all three as answering models. We therefore checked whether either judge favored its own answers, and found no sign of same-model preference. On the \msJudgeRankQuestionsClin{} clinician instructions with no failed answer, GPT-6 Luna ranked 11th of \msModels{} models under both judges. Claude Haiku~5.5 ranked 4th under GPT-6 Luna and tied for 3rd under itself.

\subsubsection*{Testing the scoring}

\paragraph{Does removing evidence produce errors of omission?}
If our approach toward scoring errors of omission works, a citation set that holds all the required evidence should produce almost no errors of omission, and removing evidence should produce more. We tested this with citation sets that we built ourselves (Figure~\ref{fig:validity}B).

For each clinician instruction, we started with a complete set: every event that any physician had labeled \textit{Must Include}, plus any additional supporting events that the physicians had not labeled this way. To find those additional supporting events, Claude Haiku~5.5 proposed candidates from the candidate pool and Claude Opus~5.5 confirmed them. Claude Haiku~5.5 then linked each criterion to its supporting events in three independent runs. From those links, we programmatically determined whether each citation set should meet the criterion, which we call the expected verdict (rules in Supplementary Table~\ref{tab:rubric-criteria-taxonimy}). For some criteria, the rules gave no clear expected verdict. To simulate citation sets of decreasing quality, we chose criteria in random order and removed all supporting evidence for one, two, or three or more of them. We repeated this process in three random orders per rubric.

We also built two kinds of comparison sets. In the first comparison set, we replaced each removed event with an unrelated event from the same patient. This shows whether the judge responds to the missing evidence or simply to a shorter list of citations. In the second comparison set, we constructed citation sets where every event was unrelated to any of the rubric's criteria.

The judge responded as expected:
\begin{itemize}
  \item \textbf{Complete sets produced few errors of omission.} We scored each complete set with every physician's rubric. For 90 of the 109 rubrics there were no errors of omission. On average, 5\% of a rubric's positive criteria were unmet.
  \item \textbf{Removing evidence produced more.} The share of unmet criteria rose to 56\%, 67\%, and 79\% after we removed the evidence for one, two, and three or more criteria. It reached 96\% when every event was unrelated. The first step is large because a rubric has only about four positive criteria and one event often supports several criteria at once.
  \item \textbf{The length of the list did not matter.} Replacing removed events with unrelated ones changed errors of omission by $-0.01$ per rubric (95\% CI, $-0.05$ to $0.03$; 946 comparisons). This comparison counts only criteria with a clear expected verdict.
  \item \textbf{The judge matched the expected verdict 92.3\% of the time} (1,556 of 1,685), among criteria with a clear expected verdict. The judge agreed with the expected verdict more often when a criterion should be met (95.5\%; 95\% CI, 93.2\% to 97.4\%) than when it should be unmet (89.4\%; 95\% CI, 84.7\% to 93.3\%).
\end{itemize}

This test has two limits. Later steps rest on fewer instructions (37, 26, and 16 for one, two, and three or more criteria). Some rubrics have few criteria, and when two steps produced the same set, we counted it only at the earlier step.

\paragraph{Would scoring the prose rank models differently?}
The judge reads only citations. A model that states a fact correctly but cites the wrong event is therefore marked as having omitted it. We asked whether scoring the prose instead would change which models look best.

Ergo~1.0 read the prose of each answer to the clinician instructions, without its citations, the judge's verdict, or the record. It then decided whether the prose stated what each positive clinician criterion requires (prompt in Section~\ref{sec:prompts-prose-check}). This gave \msProseInstances{} decisions, one for each of 471 criteria and \msModels{} models. We excluded \msProseExcluded{} (\msProseExcludedPct{}) because the criterion concerned only the citations or was ambiguous. Ergo~1.0 had to quote the prose it relied on in making its determinations, and we found \msProseQuotesFound{} of those quotes in the answers. Both methods ranked models in a similar order ($\rho = \msProseRho{}$; 95\% percentile interval, \msProseRhoCI{}). 

\paragraph{Do errors of omission mean the same thing under both sets of criteria?}
An error of omission can mean that a fact is missing from the answer, or that the prose states the fact without citing evidence for it. We asked whether the balance between the two depends on who wrote the criteria. For the \msAllQuestions{} clinician instructions, we had rubrics from both the physicians and Ergo~1.0, so we could compare the two on the same answers.

The balance differed. Under clinician-written criteria, the prose stated the fact in \msCritStatedClin{} of errors of omission (95\% CI, \msCritStatedClinCI{}). Under AI-written criteria, it did so in \msCritStatedAI{} (95\% CI, \msCritStatedAICI{}). An error of omission under AI-written criteria is therefore more likely to mean that the fact is missing from the answer altogether.

After seeing this difference, we tested three possible explanations. AI-written criteria might more often ask for information that a correct answer could leave out, for one particular fact in the record, or for an exact value. Claude Haiku~5.5 and GPT-6 Luna each labeled every criterion for these three features (prompt in Section~\ref{sec:prompts-criterion-labels}). All three were more common in AI-written criteria, but none explained more than \msCritGapShareMax{} of the difference (highest upper 95\% limit, \msCritGapShareMaxUpper{}). 
The cause of the difference therefore remains largely unknown.

\begin{figure*}[!ht]
  \centering
  \includegraphics[width=0.92\textwidth]{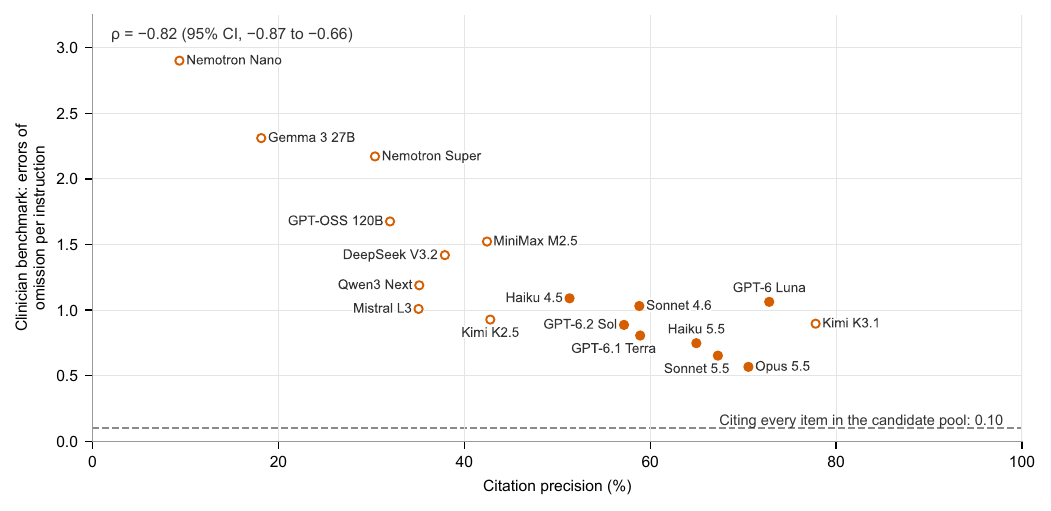}
  \caption{\textbf{On the clinician benchmark, models that cite more precisely make fewer errors of omission.}
  Each point is one model (filled, closed weights; hollow, open weights). $\rho =$ \msPrecRhoPrecision{} (95\% percentile interval, \msPrecRhoPrecisionCI{}; median of resampled correlations, \msPrecRhoPrecisionMedian{}). The dashed line shows what would happen if an answer cited every event in the candidate pool: only \msPoolOmissions{} errors of omission per instruction, fewer than any model.}
  \label{fig:precision-clinician}
\end{figure*}

\paragraph{Do models avoid omissions by citing everything?}
A model could avoid errors of omission by citing widely and indiscriminately. We found that citing the entire candidate pool would leave only \msPoolOmissions{} errors of omission per clinician instruction, fewer than any model achieved (Supplementary Figure~\ref{fig:precision-clinician}). 
We therefore also measured how well an answer's citations supported its prose, using \textit{citation precision}~\cite{DBLP:conf/emnlp/GaoYYC23}.

GPT-6 Luna split each cited sentence of an answer into separate claims and then checked the citations against each claim. \textit{Citation recall} is the share of claims that the sentence's citations, taken together, support. \textit{Citation precision} is the share of citations that are useful. A citation is useful if it fully supports a claim by itself, or if removing it leaves a claim unsupported. When a sentence has only one citation, that citation counts if the sentence has at least one supported claim. An answer with no citations scores 0. We scored every answer except the 11 whose prompts were too long.

The best models did not succeed by citing everything. Models that cited more precisely made fewer errors of omission, on both the AI-written benchmark ($\rho =$ \msPrecAIRhoPrecision{}) and the clinician benchmark ($\rho =$ \msPrecRhoPrecision{}; Supplementary Tables~\ref{tab:citation-precision-ai} and~\ref{tab:citation-precision}). The result was similar when we gave credit to redundant and partly supporting citations ($\rho =$ \msPrecAIRhoLenient{} and \msPrecRhoLenient{}). It was also similar when we pooled all of a model's citations instead of averaging over answers ($\rho =$ \msPrecAIRhoPooled{} and \msPrecRhoPooled{}).

Our citation precision estimates may be slightly low. In sentences with more than 50 citations, testing the removal of each one was too expensive, so a citation counted only if it supported a claim by itself. This affected few answers: \msPrecAILooSkippedAnswers{} of 11,509 (0.8\%) to AI-written instructions and \msPrecLooSkippedAnswers{} of 666 (3.8\%) to clinician instructions.

\subsubsection*{Comparing models}

\paragraph{Can the benchmark tell models apart?}
For each of the \msSynAllPairsOf{} pairs of evaluated models, we calculated the difference in mean errors of omission on the AI-written benchmark and its 95\% interval from resampled patients. The interval excluded zero for \msSynAllPairs{} pairs. Because testing many pairs can produce differences by chance, we also adjusted for all \msSynAllPairsOf{} comparisons with Holm's method. After adjustment, \msSynAllPairsHolm{} pairs still differed ($P<0.05$), and Claude Opus~5.5 still made fewer errors of omission than each of the other 17 models (all adjusted $P$ \msSynAllBestHolmPMax{}).

\begin{figure*}[!ht]
  \centering
  \includegraphics[width=\textwidth]{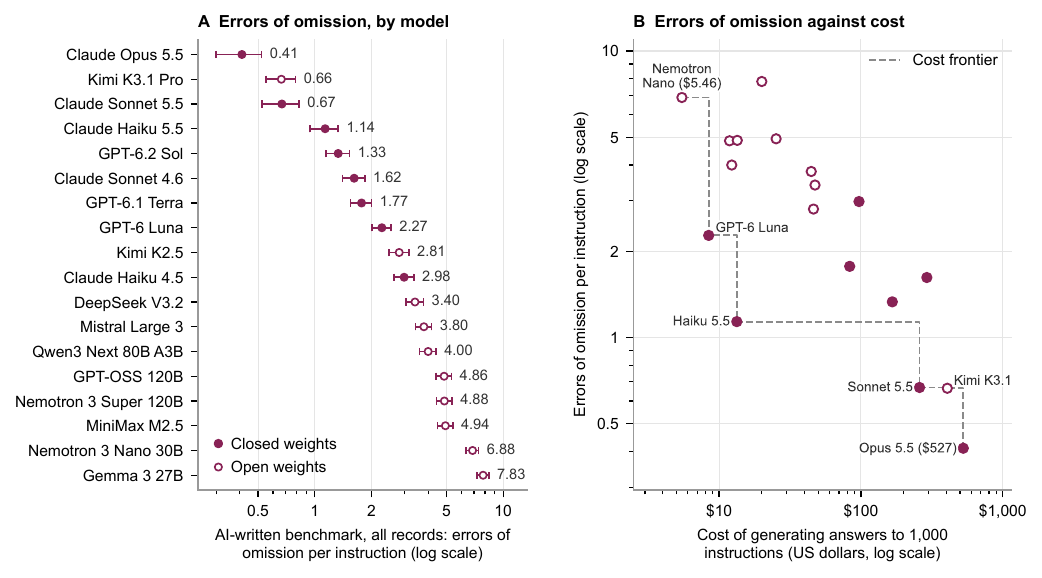}
  \caption{\textbf{Model ranking and cost when we leave out instructions with a failed answer.}
  The same analysis as Figure~\ref{fig:ranking-cost}, using only the \msAnsweredNSynPooled{} AI-written instructions that every model answered. For \msSynAnsPairs{} of \msSynAnsPairsOf{} pairs of models, the 95\% interval of the difference in errors of omission excludes zero. Six models form the cost frontier, meaning that no cheaper model makes fewer errors of omission. They cost from \$\msSynAnsCostMin{} to \$\msSynAnsCostMax{} per 1,000 instructions.}
  \label{fig:ranking-answered}
\end{figure*}

\begin{figure*}[!ht]
  \centering
  \includegraphics[width=\textwidth]{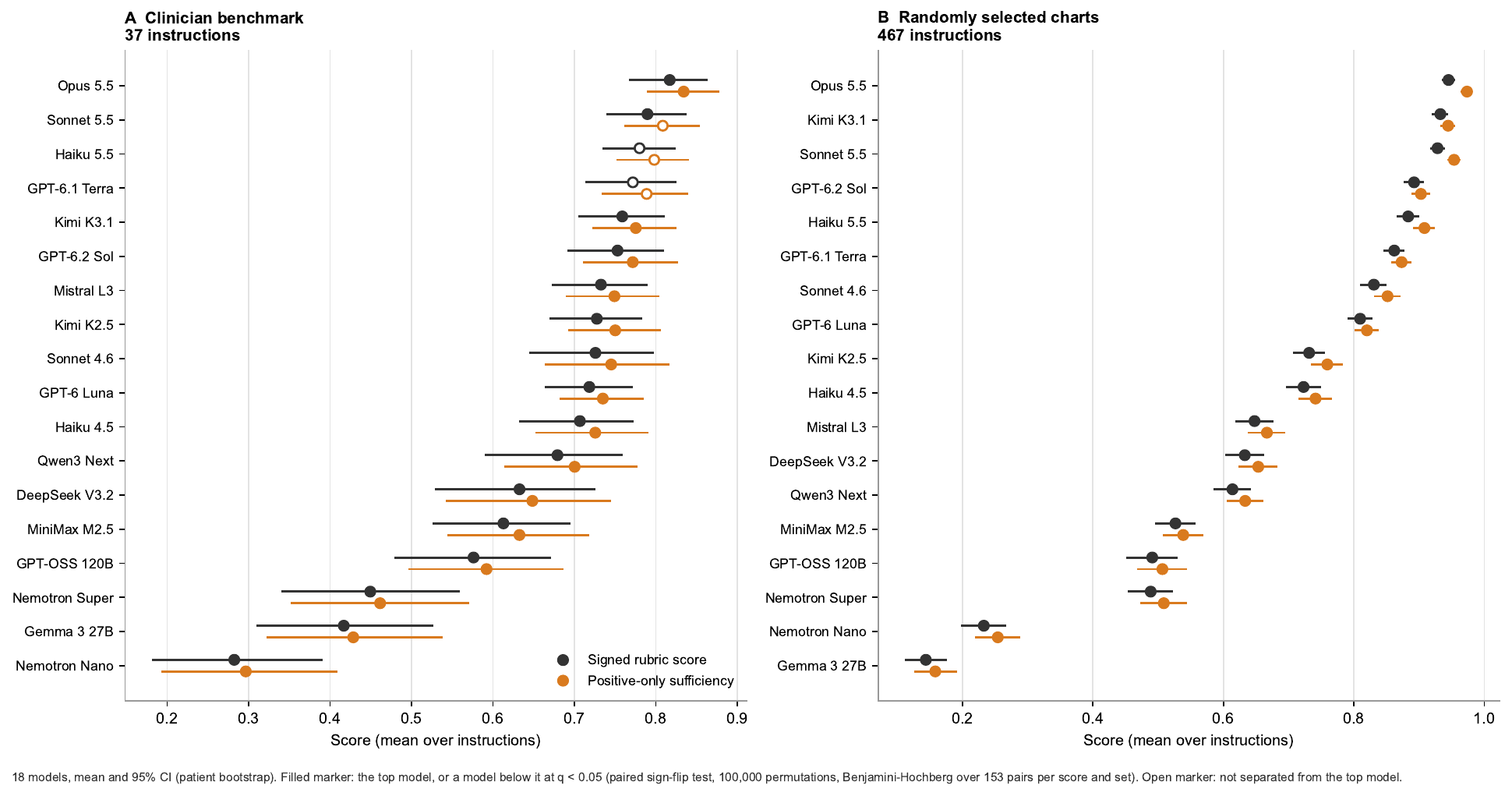}
  \caption{\textbf{Ranking models by rubric score, which takes criterion weights into account.}
  Higher is better. The \textit{signed rubric score} subtracts points when an answer meets a negative criterion. \textit{Positive-only sufficiency} ignores negative criteria. An open marker means that a model's score did not differ significantly from the top model's (paired sign-flip test, \msRSClinPermutations{} permutations; false discovery rate below 5\%~\cite{benjamini1995controlling}).
  \textbf{(A)} Clinician benchmark (\msAllQuestions{} instructions). \msRSClinMaxModel{} has the highest signed rubric score (\msRSClinMax{}; 95\% CI, \msRSClinMaxCI{}), significantly above \msRSClinBelowTop{} of the other \msRSClinBelowTopOf{} models.
  \textbf{(B)} Randomly selected charts (\msQuestionsRandom{} instructions). \msRSRandomMaxModel{} again has the highest score (\msRSRandomMax{}; 95\% CI, \msRSRandomMaxCI{}), significantly above all \msRSRandomBelowTop{} others.}
  \label{fig:rubric-scores}
\end{figure*}

The result did not depend on how we treated failed answers. When we kept only the \msAnsweredNSynPooled{} instructions with no failed answer from any model, \msSynAnsPairs{} pairs differed, with or without the adjustment (Supplementary Figure~\ref{fig:ranking-answered}). Claude Opus~5.5 also ranked first by rubric score, which takes criterion weights into account (Supplementary Figure~\ref{fig:rubric-scores}).

\subsubsection*{Statistical analysis}

\begin{figure*}[!ht]
  \centering
  \includegraphics[width=\textwidth]{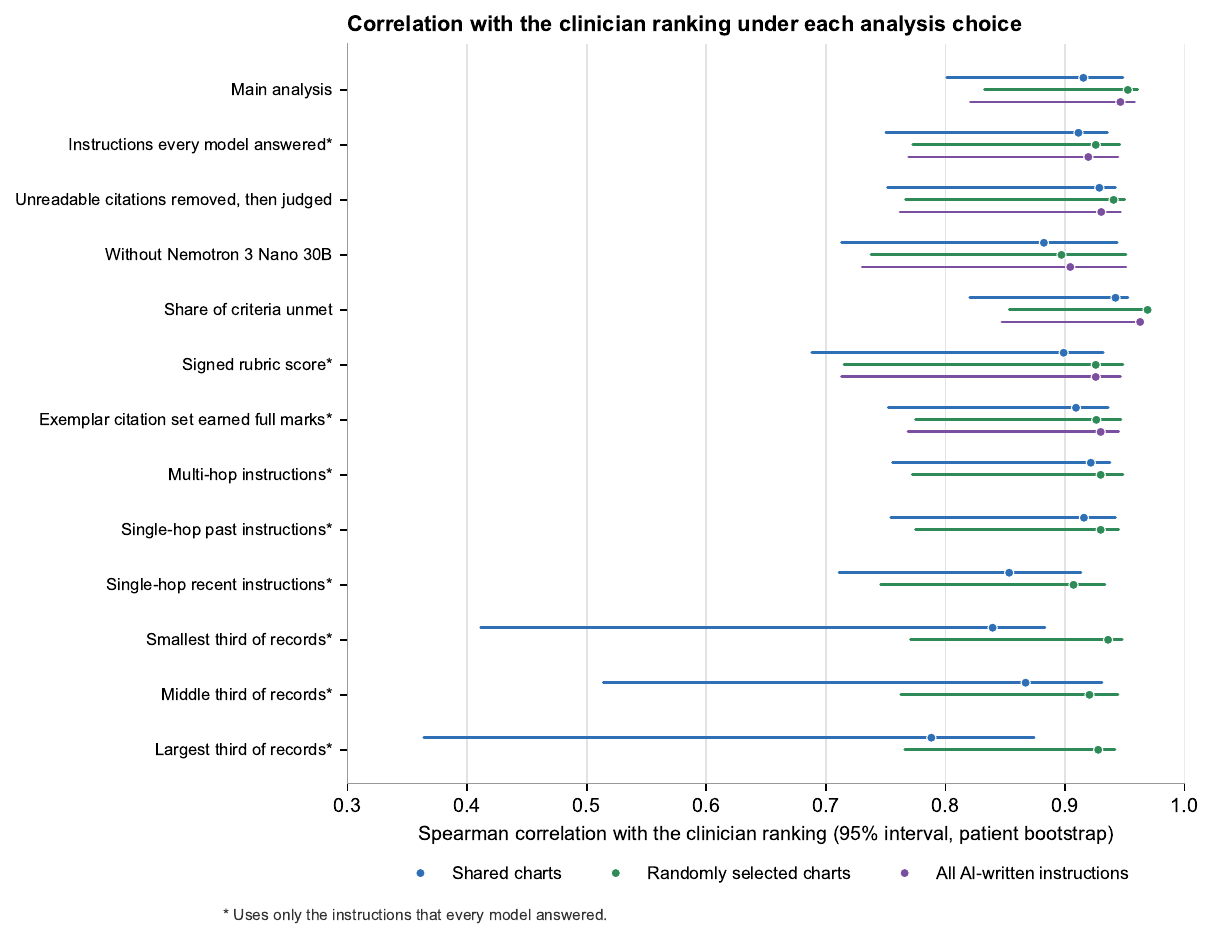}
  \caption{\textbf{The two benchmarks agree under different analysis choices.} Each point is the correlation between model rankings on the clinician benchmark and on AI-written instructions; lines show 95\% intervals from resampled patients. The first row is the main analysis. Each other row changes one choice. The widest intervals come from thirds of the shared charts, which hold 12 or 13 patients each. Supplementary Table~\ref{tab:robustness} describes each analysis and gives its values.}
  \label{fig:subgroup-calibration}
\end{figure*}

\paragraph{Does the agreement between benchmarks depend on our choices?}
We repeated the comparison between the two benchmarks under different scoring rules, judges, and subsets of the data (Supplementary Table~\ref{tab:robustness}, Supplementary Figure~\ref{fig:subgroup-calibration}). The correlation ranged from \msRhoSizeLargeMatched{} to \msShareRhoTypical{}. The lowest value came from the third of the shared charts with the largest records. Each third holds only 12 or 13 patients, so these estimates are uncertain. Among the \msRecordsRandom{} randomly selected charts, every third gave \msRhoSizeMidRandom{} or higher.

The second judge, Claude Haiku~5.5, scored answers to all \msAllQuestions{} clinician instructions and to a random sample of 24 AI-written instructions. We compared rankings on the instructions with no failed answer: \msJudgeRankQuestionsClin{} clinician and \msHaikuNSynPooled{} AI-written. The two judges ranked models almost identically on the clinician benchmark ($\rho = \msJudgeRankRhoClin{}$; 95\% percentile interval, \msJudgeRankRhoClinCI{}). They also did so on the AI-written sample ($\rho = \msJudgeRankRhoMatched{}$ on shared charts and \msJudgeRankRhoRandom{} on randomly selected charts).

We also checked whether the AI-written benchmark agrees with itself. We split its patients into random halves 10,000 times and ranked the models separately on each half. The two rankings had a median correlation of \msHalfRhoMatched{} on the shared charts and \msHalfRhoRandom{} on the randomly selected charts.

Finally, we tested whether a model's reasoning effort matters. For Claude Sonnet~5.5, we found no clear difference between medium effort and its default high effort. Switching Claude Sonnet~5.5 from high effort to medium effort changed errors of omission per instruction by \msEffortDiffClin{} on the clinician benchmark (95\% CI, \msEffortDiffClinCI{}), \msEffortDiffMatched{} on shared charts (\msEffortDiffMatchedCI{}), and \msEffortDiffRandom{} on randomly selected charts (\msEffortDiffRandomCI{}).

\paragraph{Measuring uncertainty in rank correlations.}
We drew 10,000 random samples of patients with replacement, ranked the models again in each sample, and recalculated the correlation. The 95\% percentile interval covers the middle 95\% of these values. Resampling adds noise to both rankings, and noise weakens a correlation. The intervals therefore lean toward weaker agreement, and the observed correlation can sit near the top of its interval. We checked the intervals in 1,000 simulated studies in which we knew the true correlation. The interval contained the true value in 83\% to 97\% of studies when comparing two benchmarks, and in 80\% when comparing citation precision with errors of omission. When it missed, the true agreement was almost always stronger than the interval suggested.

\paragraph{What makes a criterion easy to miss?}
We looked for features of the instruction, the criterion, and the record that accompany errors of omission (Figure~\ref{fig:difficulty}C). The analysis covers 106,664 verdicts. Each verdict records whether one model met one of the 6,033 positive AI-written criteria. We left out failed answers, because they miss every criterion regardless of its difficulty.

We computed each feature in Supplementary Table~\ref{tab:difficulty-features} from the saved prompts and rubrics. We then used logistic regression to estimate how each feature changes the odds of an error of omission when the other features stay the same. The regression also accounts for which LLM answered. An odds ratio above 1 means that errors of omission were more likely. For most counts and lengths, the odds ratio describes a doubling. For the number of event types, it describes one more type. For criterion weight, it describes a one-point decrease. Supplementary Table~\ref{tab:verdict-predictions} gives all the estimates. Intervals and $P$ values come from 10,000 resamples of patients, and we adjusted $P$ values across all 17 features with Holm's method.

\paragraph{Why did each error of omission occur?}
An unmet criterion does not always mean that the model missed the fact. The criterion might be faulty, or the judge might be wrong. To better understand the influence of faulty criteria and judge verdicts in our benchmark results, we assigned a cause to each error of omission in the completed AI-written benchmark answers (Figure~\ref{fig:difficulty}D).

Ergo~1.0 read the instruction, the answer, the cited events, the rubric, and the judge's reasoning. It then answered five yes/no questions in a fixed order, and the first ``yes'' determined the omission type (Supplementary Table~\ref{tab:cause-definitions}). Ergo~1.0 assigned a cause to all but 2 of 36,638 errors of omission.

These causes depend on which model assigns them. To measure how much, Claude Opus~5.5 independently labeled 200 randomly chosen errors of omission from the top 5 models and 200 from the bottom 5. It was more critical of the rubrics. Among the top 5 models, it judged the criterion stricter than the instruction in 22.0\% of errors of omission, compared with 5.5\% for Ergo~1.0.

We combined the two sets of labels with prediction-powered inference~\cite{doi:10.1126/science.adi6000}, which uses the smaller sample to correct for bias in the larger one. After this correction, the fact was missing from both the prose and the citations in 67.4\% of errors of omission for the top 5 models (95\% CI, 62.1\% to 72.6\%) and 66.2\% for the bottom 5 (95\% CI, 62.0\% to 70.4\%). Ergo~1.0 alone put these shares at 80.2\% and 72.2\% (Supplementary Table~\ref{tab:miss-coding}). By either estimate, most errors of omission in these ten models were facts that the answer neither cited nor correctly stated.


\begin{tcolorbox}[
  colback=gray!4, colframe=blue!45!black, boxrule=0.6pt,
  arc=2pt, left=8pt, right=8pt, top=6pt, bottom=6pt,
  fonttitle=\bfseries\small, coltitle=white, colbacktitle=blue!45!black,
  title={Box S1: Illustrative Error of Omission vs.\ Hallucination in Longitudinal EHR Review (Synthetically Generated Vignette)}
]
\small
\textbf{Clinical instruction ($Q_t$):} ``What antihypertensive medications is the patient currently taking, and have any recent adjustments been made?''

\smallskip
\textbf{Longitudinal EHR evidence ($X_{\leq t}$):}
\begin{itemize}\setlength\itemsep{1pt}\setlength\parsep{0pt}
  \item \texttt{[EV\_104]} Active medication order (6 months ago): \textit{Lisinopril 20\,mg daily; Amlodipine 5\,mg daily.}
  \item \texttt{[EV\_219]} Outpatient clinic note (3 weeks ago): \textit{``Patient reports dizziness; serum creatinine rose to 1.9\,mg/dL. Instructed to hold lisinopril pending repeat basic metabolic panel; continue amlodipine.''}
\end{itemize}

\smallskip
\textbf{Model response ($Y$):} ``The patient's active antihypertensive regimen consists of lisinopril 20\,mg daily and amlodipine 5\,mg daily \texttt{[EV\_104]}.''

\smallskip
\textbf{Why checking cited claims misses the omission:} Every statement in $Y$ is supported by \texttt{[EV\_104]} (citation precision $1.0$, zero hallucinations). Yet omitting \texttt{[EV\_219]} leaves out a clinically decisive medication hold documented in a recent note. A citation-grounded rubric flags this as an error of omission.
\end{tcolorbox}

\begin{table}[!ht]
\centering
\small
\caption{\textbf{How the clinician benchmark and the AI-written benchmark were built, step by step.} Each row shows the same step in both workflows.}
\label{tab:clinician-vs-automated}
\begin{tabularx}{\linewidth}{@{}>{\raggedright\arraybackslash}p{0.17\linewidth}XX@{}}
\toprule
\textbf{Step} & \textbf{Clinician benchmark} & \textbf{AI-written benchmark} \\
\midrule
Choose instructions & Clinicians wrote them for MedAlign; we screened them for difficulty & Ergo~1.0 writes three types of instructions based on the patient record's facts: single-hop recent, single-hop past, and multi-hop \\
\addlinespace
Gather evidence & Physician reads a candidate pool of events & Ergo~1.0 reads the whole record (in parts when it exceeds 500,000 tokens) \\
\addlinespace
Mark evidence & Physician labels events \emph{Must Include}, \emph{May Include}, or \emph{Do Not Include} & Ergo~1.0 lists supporting events for each criterion, then searches the whole record for others it might have missed\\
\addlinespace
Write criteria & GPT-5.4 mini proposes criteria; physician accepts, edits, or rejects them & Ergo~1.0 drafts criteria, then revises them in a second pass \\
\addlinespace
Build exemplar citation set & Physician chooses the events and may start from an AI proposal & Ergo~1.0 chooses the events during the second pass \\
\addlinespace
Check and repair & Optional check assisted by GPT-5.4 mini (used for 30 of 109 rubrics) & Ergo~1.0 scores the exemplar citation set and repairs failures, for up to two rounds \\
\bottomrule
\end{tabularx}
\end{table}

\begin{table}[!ht]
\centering
\small
\caption{\textbf{How we selected the \msAllQuestions{} clinician instructions, and what they look like.} Top: instructions remaining after each selection step. Each instruction is paired with one patient record. Bottom: characteristics of the final instructions, their records, and their candidate pools.}
\label{tab:question-set}
\begin{tabularx}{\linewidth}{@{}Xr@{}}
\toprule
\textbf{Selection step} & \textbf{Instructions left} \\
\midrule
Released with MedAlign                                      & 402 \\
Removed low-quality, unanswerable, and duplicate instructions & 243 \\
Kept those that require reasoning across the record         & 120 \\
Kept those that passed a difficulty screen with GPT-5.2     & 41 \\
Removed 1 labeled by only one physician and 3 about contact details & \textbf{\msAllQuestions{}} \\
\bottomrule
\end{tabularx}

\vspace{1em}

\begin{tabularx}{\linewidth}{@{}Xrr@{}}
\toprule
\textbf{Per-instruction characteristic} & \textbf{Median} & \textbf{Range} \\
\midrule
Instruction length, words       & 16     & 5--28 \\
Clinical events in the record   & 928    & 225--5,134 \\
Clinical notes in the record    & 87     & 10--449 \\
Distinct note types             & 8      & 4--15 \\
Encounters                      & 42     & 4--196 \\
Record span, years              & 9      & 0.5--27 \\
Record event-text tokens        & 73,611 & 15,762--382,860 \\
Candidate pool events           & 173    & 36--464 \\
Candidate pool tokens           & 36,557 & 5,889--119,819 \\
\bottomrule
\end{tabularx}
\end{table}

\begin{table}[!ht]
\centering
\small
\caption{\textbf{How much of each clinician rubric came from the AI draft.} We compared the wording and weight of every criterion in the 109 final rubrics with the criteria that GPT-5.4 mini had proposed. Top: criteria. Bottom: events in the exemplar citation sets.}
\label{tab:rubric-criteria-and-citations}
\begin{tabularx}{\linewidth}{@{}Xrr@{}}
\toprule
\textbf{Rubric criteria} & \textbf{n} & \textbf{\% of final} \\
\midrule
Drafted by GPT-5.4 mini (all rounds)              & 689          &                \\
\hspace*{1em}Rejected or superseded by clinician  & 215          &                \\
\hspace*{1em}Accepted unchanged (text and weight) & 379          & 78.0\%         \\
\hspace*{1em}Accepted text verbatim, weight edited & 72          & 14.8\%         \\
\hspace*{1em}Accepted after wording edit (text / text+weight) & 23 & 4.7\%        \\
Written by clinician without AI match             & 12           & 2.5\%          \\
\midrule
\textbf{Final criteria}                           & \textbf{486} & \textbf{100\%} \\
\bottomrule
\end{tabularx}

\vspace{0.8em}

\begin{tabularx}{\linewidth}{@{}Xrr@{}}
\toprule
\textbf{Exemplar cited events} & \textbf{n} & \textbf{\% of final} \\
\midrule
Proposed by GPT-5.4 mini                 & 742          &                \\
\hspace*{1em}Rejected by the clinician   & 95           &                \\
\hspace*{1em}Accepted                    & 647          & 92.4\%         \\
Added by the clinician directly          & 53           & 7.6\%          \\
\midrule
\textbf{Final exemplar cited events}     & \textbf{700} & \textbf{100\%} \\
\bottomrule
\end{tabularx}
\end{table}

\begin{table}[p]
\centering
\caption{\textbf{What each type of criterion requires, and how we computed the expected verdict in the evidence-knockout experiment.} Claude Haiku~5.5 assigned each criterion a type and linked it to events in the record, in three independent runs. A supporting event is ``sufficient'' if it meets the criterion requirement by itself and ``partial'' if it meets only part of it. The last two columns give the rule for the expected verdict. ``At least one,'' ``every instance,'' and ``conditional'' criteria require evidence; ``exclusion'' criteria do not.}
\label{tab:rubric-criteria-taxonimy}
\fontsize{7.5pt}{9pt}\selectfont
\setlength{\tabcolsep}{3pt}
\renewcommand{\arraystretch}{1.08}
\begin{adjustbox}{max totalsize={\textwidth}{0.95\textheight}}
\begin{tabularx}{\textwidth}{%
  @{}>{\raggedright\arraybackslash}p{0.105\textwidth}%
  Y{0.77}Y{0.93}Y{1.02}Y{1.12}Y{1.16}@{}}
\toprule
\textbf{Criterion type} &
\textbf{What the criterion requires} &
\textbf{What Claude Haiku~5.5 records} &
\textbf{Example criterion} &
\textbf{Expected verdict is \emph{met} when\ldots} &
\textbf{Expected verdict is \emph{unmet} when\ldots} \\
\midrule
``at least one'' & One supporting event is enough & Events documenting the requirement, labeled ``sufficient'' or ``partial'' & ``The citation set includes at least one diuretic medication the patient has tried'' & Contains an event that the majority of runs labeled ``sufficient'' & Contains no event that Claude Haiku~5.5 or the physician linked to the criterion \\
\addlinespace
``every instance'' & Each distinct instance in the record must be included & Distinct instances in the record, each with events labeled ``sufficient'' or ``partial'' & ``The citation set includes all distinct diuretics documented for the patient'' & Covers every instance with an event labeled ``sufficient'' & Leaves at least one instance without a supporting event \\
\addlinespace
``exclusion'' & No event of the kind mentioned may be included & Events that break the criterion if included & ``The citation set does not include head circumference as a vital sign'' & Contains no event marked by any run as breaking the criterion & Contains an event that the majority of runs marked as breaking the criterion \\
\addlinespace
``conditional'' & Applies only if the record meets the condition & Whether the record meets the condition; if so, links per requirement type & ``If the record contains past or active diuretic prescriptions, the citation set includes them'' & Condition is met and requirement is satisfied, or condition is unmet & Record meets condition but citation set fails the requirement \\
\addlinespace
``whole set'' & Property of the entire citation set as a whole & No events & ``Includes multiple outpatient blood pressure readings through time not concentrated in a narrow window'' & Never assigned & Never assigned \\
\bottomrule
\end{tabularx}
\end{adjustbox}
\end{table}

\begin{table}[!ht]
\centering
\scriptsize
\caption{\textbf{Models evaluated and their reasoning settings.} We ranked \msModels{} models at their default settings on Amazon Bedrock. We also ran Claude Sonnet~5.5 at medium effort to test whether reasoning effort matters; that run is not ranked. ``Max output'' is the limit on output tokens per answer.}
\label{tab:synthetic-models}
\begin{tabularx}{\linewidth}{@{}llXll@{}}
\toprule
\textbf{Model} & \textbf{Weights} & \textbf{Reasoning setting} & \textbf{Role} & \textbf{Max output} \\\midrule
Claude Opus 5.5          & Closed      & Default: adaptive thinking, medium effort & Ranked & 16,000 \\
Claude Sonnet 5.5        & Closed      & Default: adaptive thinking, high effort   & Ranked           & 16,000 \\
Claude Sonnet 5.5 (med.) & Closed      & Set: adaptive thinking, medium effort     & Effort check     & 16,000 \\
Claude Haiku 5.5         & Closed      & Default: adaptive thinking, medium effort & Ranked; 2nd judge & 16,000 \\
Claude Sonnet 4.6        & Closed      & Default: thinking off                     & Ranked           & 16,000 \\
Claude Haiku 4.5         & Closed      & Default: thinking off                     & Ranked           & 16,000 \\
GPT-6.2 Sol              & Closed      & Default: effort medium                    & Ranked           & 16,000 \\
GPT-6.1 Terra            & Closed      & Default: effort medium                    & Ranked           & 16,000 \\
GPT-6 Luna               & Closed      & Default: effort medium                    & Ranked; 1st judge & 16,000 \\
Kimi K3.1 Pro            & Open-weight & Default: effort max                       & Ranked           & 16,000 \\
Kimi K2.5                & Open-weight & Vendor thinking on; off on Bedrock        & Ranked           & 16,000 \\
Mistral Large 3          & Open-weight & No reasoning mode                         & Ranked           & 16,000 \\
DeepSeek V3.2            & Open-weight & Undocumented; off on Bedrock              & Ranked           & 16,000 \\
Qwen3 Next 80B A3B       & Open-weight & No reasoning mode (Instruct)              & Ranked           & 8,192  \\
GPT-OSS 120B             & Open-weight & Default: effort medium                    & Ranked           & 16,000 \\
Nemotron 3 Super 120B    & Open-weight & Undocumented; off unless effort high      & Ranked           & 16,000 \\
Nemotron 3 Nano 30B      & Open-weight & Undocumented                              & Ranked           & 16,000 \\
Gemma 3 27B              & Open-weight & No reasoning mode                         & Ranked           & 16,000 \\
MiniMax M2.5             & Open-weight & Always reasons                            & Ranked           & 16,000 \\
\bottomrule
\end{tabularx}
\end{table}

\begin{table}[!ht]
\centering
\scriptsize
\caption{\textbf{Mean errors of omission per instruction, by model and benchmark (Figure~\ref{fig:validity}A).} Lower is better. Parentheses show 95\% intervals from resampled patients. The clinician benchmark has \msAllQuestions{} instructions. The AI-written benchmark has \msSynAllInstructions{}: \msQuestionsRandom{} on randomly selected charts and \msQuestionsMatched{} on shared charts. A failed answer counts as meeting no criterion. Models are ordered by their results on the randomly selected charts.}
\label{tab:model-errors-by-benchmark}
\begin{tabular}{lcccc}
\toprule
\textbf{Model} & \textbf{Clinician benchmark} & \textbf{All AI-written} & \textbf{Randomly selected charts} & \textbf{Shared charts} \\
\midrule
Claude Opus 5.5       & 0.57 (0.42 to 0.72) & 0.47 (0.37 to 0.58) & 0.42 (0.33 to 0.54) & 0.60 (0.38 to 0.84) \\
Claude Sonnet 5.5     & 0.65 (0.49 to 0.81) & 0.75 (0.62 to 0.88) & 0.68 (0.55 to 0.84) & 0.94 (0.67 to 1.23) \\
Kimi K3.1 Pro         & 0.90 (0.67 to 1.14) & 0.71 (0.60 to 0.82) & 0.71 (0.60 to 0.85) & 0.70 (0.51 to 0.92) \\
GPT-6.2 Sol           & 0.89 (0.65 to 1.16) & 1.36 (1.20 to 1.54) & 1.37 (1.17 to 1.58) & 1.35 (1.04 to 1.67) \\
Claude Haiku 5.5      & 0.75 (0.57 to 0.95) & 1.40 (1.18 to 1.67) & 1.39 (1.12 to 1.71) & 1.44 (1.02 to 1.91) \\
GPT-6.1 Terra         & 0.81 (0.63 to 0.99) & 1.78 (1.58 to 1.98) & 1.76 (1.53 to 2.00) & 1.82 (1.46 to 2.18) \\
Claude Sonnet 4.6     & 1.03 (0.73 to 1.41) & 1.78 (1.57 to 2.01) & 1.85 (1.60 to 2.14) & 1.58 (1.25 to 1.95) \\
GPT-6 Luna            & 1.06 (0.86 to 1.26) & 2.40 (2.16 to 2.66) & 2.37 (2.09 to 2.68) & 2.50 (2.04 to 3.00) \\
Kimi K2.5             & 0.93 (0.73 to 1.14) & 3.05 (2.72 to 3.39) & 3.01 (2.63 to 3.43) & 3.16 (2.56 to 3.76) \\
Claude Haiku 4.5      & 1.09 (0.85 to 1.37) & 3.14 (2.84 to 3.46) & 3.08 (2.74 to 3.45) & 3.32 (2.75 to 3.86) \\
Mistral Large 3       & 1.01 (0.77 to 1.31) & 3.93 (3.59 to 4.28) & 3.75 (3.37 to 4.18) & 4.40 (3.78 to 5.03) \\
DeepSeek V3.2         & 1.42 (0.97 to 1.95) & 4.11 (3.73 to 4.49) & 4.03 (3.60 to 4.48) & 4.33 (3.58 to 5.19) \\
Qwen3 Next 80B A3B    & 1.19 (0.88 to 1.51) & 4.20 (3.86 to 4.56) & 4.15 (3.74 to 4.58) & 4.35 (3.74 to 4.95) \\
MiniMax M2.5          & 1.52 (1.14 to 1.96) & 5.20 (4.80 to 5.60) & 5.11 (4.67 to 5.60) & 5.43 (4.69 to 6.21) \\
Nemotron 3 Super 120B & 2.17 (1.73 to 2.64) & 5.22 (4.83 to 5.63) & 5.13 (4.68 to 5.61) & 5.47 (4.73 to 6.23) \\
GPT-OSS 120B          & 1.68 (1.29 to 2.07) & 5.21 (4.79 to 5.62) & 5.20 (4.72 to 5.72) & 5.22 (4.58 to 5.82) \\
Nemotron 3 Nano 30B   & 2.90 (2.41 to 3.39) & 7.30 (6.80 to 7.80) & 7.24 (6.69 to 7.86) & 7.48 (6.57 to 8.35) \\
Gemma 3 27B           & 2.31 (1.85 to 2.79) & 8.25 (7.73 to 8.78) & 8.31 (7.73 to 8.93) & 8.09 (7.14 to 9.03) \\
\bottomrule
\end{tabular}
\end{table}

\begin{table}[!ht]
\centering
\scriptsize
\caption{\textbf{Citation precision and recall on the \aibench{} (\msPrecAIQuestions{} instructions; Figure~\ref{fig:validity}C).} \textit{Precision} is the share of an answer's citations that are useful (each supports a claim by itself, or removing it leaves a claim unsupported), averaged over answers. \textit{No citations} is the number of answers without citations, which score 0. \textit{Pooled precision} is the same share calculated over all of a model's citations together. \textit{Recall} is the share of claims that their citations support. Intervals come from 10,000 resamples of patients.}
\label{tab:citation-precision-ai}
\begin{tabular}{llrlr}
\toprule
\textbf{Model} & \textbf{Precision (95\% CI)} & \textbf{No citations} & \textbf{Pooled precision (95\% CI)} & \textbf{Recall (95\% CI)} \\
\midrule
\msPrecisionRowsAI
\bottomrule
\end{tabular}
\end{table}

\begin{table}[!ht]
\centering
\scriptsize
\caption{\textbf{Citation precision and recall on the clinician benchmark (\msPrecQuestions{} instructions; Supplementary Figure~\ref{fig:precision-clinician}).} Columns are defined in Supplementary Table~\ref{tab:citation-precision-ai}.}
\label{tab:citation-precision}
\begin{tabular}{llrlr}
\toprule
\textbf{Model} & \textbf{Precision (95\% CI)} & \textbf{No citations} & \textbf{Pooled precision (95\% CI)} & \textbf{Recall (95\% CI)} \\
\midrule
\msPrecisionRows
\bottomrule
\end{tabular}
\end{table}

\begin{table}[!ht]
\centering
\scriptsize
\caption{\textbf{Agreement between the clinician and AI-written benchmarks under different analysis choices.} Values are Spearman correlations between the two model rankings, with 95\% percentile intervals where calculated. An asterisk marks analyses that use only the instructions with no failed answer from any model (\msAnsweredNClin{} clinician and up to \msAnsweredNSynPooled{} AI-written). The other analyses count a failed answer as meeting no criterion unless the row says otherwise. A dash means that we did not calculate a value.}
\label{tab:robustness}
\begin{tabularx}{\linewidth}{@{}Xccc@{}}
\toprule
\textbf{Analysis} & \textbf{Shared charts} & \textbf{Randomly selected charts} & \textbf{All AI-written} \\
\midrule
\textbf{Main analysis} & \msRhoSame{} (\msRhoSameCI{}) & \msRhoTypical{} (\msRhoTypicalCI{}) & \msRhoPooled{} (\msRhoPooledCI{}) \\
\midrule
\multicolumn{4}{@{}l}{\textit{Different scoring rules}} \\
Rank by share of criteria unmet & \msShareRhoSame{} (\msShareRhoSameCI{}) & \msShareRhoTypical{} (\msShareRhoTypicalCI{}) & \msShareRhoPooled{} (\msShareRhoPooledCI{}) \\
Rank by signed rubric score* & \msWeightedRhoSame{} (\msWeightedRhoSameCI{}) & \msWeightedRhoTypical{} (\msWeightedRhoTypicalCI{}) & \msWeightedRhoPooled{} (\msWeightedRhoPooledCI{}) \\
Second judge (Claude Haiku~5.5, sample)* & \msHaikuRhoSame{} (\msHaikuRhoSameCI{}) & \msHaikuRhoTypical{} (\msHaikuRhoTypicalCI{}) & \msHaikuRhoPooled{} (\msHaikuRhoPooledCI{}) \\
\midrule
\multicolumn{4}{@{}l}{\textit{Different handling of failed answers}} \\
Use only instructions that every model answered* & \msAnsweredRhoSame{} (\msAnsweredRhoSameCI{}) & \msAnsweredRhoTypical{} (\msAnsweredRhoTypicalCI{}) & \msAnsweredRhoPooled{} (\msAnsweredRhoPooledCI{}) \\
Remove unreadable citations, then judge the answer & \msRepairedRhoSame{} (\msRepairedRhoSameCI{}) & \msRepairedRhoTypical{} (\msRepairedRhoTypicalCI{}) & \msRepairedRhoPooled{} (\msRepairedRhoPooledCI{}) \\
\midrule
\multicolumn{4}{@{}l}{\textit{Leaving out models, patients, or rubrics}} \\
Leave out each model in turn (range) & \msLomoSame{} & \msLomoTypical{} & \msLomoPooled{} \\
Leave out Nemotron 3 Nano 30B, the model with the most failed answers$^{\dagger}$ & \msNoNanoRhoSame{} (\msNoNanoRhoSameCI{}) & \msNoNanoRhoTypical{} (\msNoNanoRhoTypicalCI{}) & \msNoNanoRhoPooled{} (\msNoNanoRhoPooledCI{}) \\
Leave out each patient in turn (range)* & \msLooMatched{} & \msLooRandom{} & --- \\
Keep only rubrics whose exemplar citation set earned full marks from GPT-6 Luna* & \msExampleRhoSame{} (\msExampleRhoSameCI{}) & \msExampleRhoTypical{} (\msExampleRhoTypicalCI{}) & \msExampleRhoPooled{} (\msExampleRhoPooledCI{}) \\
\midrule
\multicolumn{4}{@{}l}{\textit{Subsets by instruction type}} \\
Multi-hop* & \msRhoMultiHopMatched{} (\msRhoMultiHopMatchedCI{}) & \msRhoMultiHopRandom{} (\msRhoMultiHopRandomCI{}) & --- \\
Single-hop past* & \msRhoPastMatched{} (\msRhoPastMatchedCI{}) & \msRhoPastRandom{} (\msRhoPastRandomCI{}) & --- \\
Single-hop recent* & \msRhoRecentMatched{} (\msRhoRecentMatchedCI{}) & \msRhoRecentRandom{} (\msRhoRecentRandomCI{}) & --- \\
\midrule
\multicolumn{4}{@{}l}{\textit{Subsets by record length}} \\
Smallest third of records* & \msRhoSizeSmallMatched{} (\msRhoSizeSmallMatchedCI{}) & \msRhoSizeSmallRandom{} (\msRhoSizeSmallRandomCI{}) & --- \\
Middle third of records* & \msRhoSizeMidMatched{} (\msRhoSizeMidMatchedCI{}) & \msRhoSizeMidRandom{} (\msRhoSizeMidRandomCI{}) & --- \\
Largest third of records* & \msRhoSizeLargeMatched{} (\msRhoSizeLargeMatchedCI{}) & \msRhoSizeLargeRandom{} (\msRhoSizeLargeRandomCI{}) & --- \\
Without records over 500,000 tokens* & \msRhoNoLongMatched{} (\msRhoNoLongMatchedCI{}) & \msRhoNoLongRandom{} (\msRhoNoLongRandomCI{}) & --- \\
\midrule
\multicolumn{4}{@{}l}{\textit{Subsets by difficulty (share of criteria that models left unmet)}} \\
Easiest, middle, and hardest thirds of instructions & --- & --- & \msRhoEasy{}, \msRhoMid{}, \msRhoHard{} \\
\bottomrule
\end{tabularx}

\smallskip
\raggedright $^{\dagger}$Uses only the instructions with no failed answer from the other 17 models (\msNoNanoNClin{} clinician and \msNoNanoNSynPooled{} AI-written).
\end{table}

\begin{table}[!ht]
\centering
\small
\caption{\textbf{Features we tested for a link with errors of omission (Figure~\ref{fig:difficulty}C).} ``Evidence'' means the events that support a criterion.}
\label{tab:difficulty-features}
\begin{tabularx}{\linewidth}{lX}
\toprule
\textbf{Feature group} & \textbf{Definition} \\
\midrule
Position & Whether the evidence first appears in the middle third of the answering view, and how long the answering view is (in tokens). \\
Spread & How many events, dates, and types of event the evidence covers, and the number of days from the earliest to the latest. \\
Form & Whether the evidence is a note sentence, measurement, medication, or other type; the length of its shortest item; and whether the same text appears elsewhere in the answering view. \\
Age & Days from the latest supporting event to the latest event in the record. \\
Look-alikes & For coded entries only: how many other events in the answering view have the same name. \\
Criterion & Its weight (1 to 5), and whether it asks for every item (contains ``every'', ``each'', ``all'', or ``both''). \\
Instruction & Whether it is multi-hop or single-hop. \\
Chart & Whether it is a shared chart or a randomly selected chart. \\
\bottomrule
\end{tabularx}
\end{table}

\begin{table}[!ht]
\centering
\scriptsize
\caption{\textbf{How each feature relates to the odds of an error of omission (Figure~\ref{fig:difficulty}C).} An odds ratio above 1 means that errors of omission were more likely. Each estimate holds the other features constant. The regression also accounts for which model answered. Parentheses show 95\% intervals from 10,000 resamples of patients. ``Twice as many'' refers to the count plus one, so that counts of zero can be included. The row on events with the same name comes from a separate regression on coded entries only.}
\label{tab:verdict-predictions}
\begin{tabularx}{\linewidth}{@{}Xcc@{}}
\toprule
\textbf{Feature} & \textbf{Odds ratio (95\% CI)} & \textbf{Adjusted $P$} \\
\midrule
\textit{The instruction} & & \\
\quad Multi-hop instruction (vs.\ single-hop) & 1.43 (1.24 to 1.65) & 0.003 \\
\textit{The criterion} & & \\
\quad Criterion says every, each, all, or both & 2.44 (2.07 to 2.90) & 0.003 \\
\quad Criterion weight one point lower (1--5 scale) & 1.63 (1.56 to 1.70) & 0.003 \\
\textit{The record} & & \\
\quad Answering view twice as long & 1.59 (1.43 to 1.76) & 0.003 \\
\quad Evidence starts in the middle third of the answering view & 1.26 (1.10 to 1.44) & 0.005 \\
\quad Evidence comes from twice as many events & 0.80 (0.67 to 0.94) & 0.06 \\
\quad Evidence spread over twice as many dates & 1.09 (0.85 to 1.41) & $>$0.99 \\
\quad Evidence spans twice as many days & 1.00 (0.96 to 1.03) & $>$0.99 \\
\quad Evidence covers one more type of event & 1.14 (0.36 to 2.82) & $>$0.99 \\
\quad Evidence twice as old & 1.01 (0.99 to 1.03) & $>$0.99 \\
\quad Evidence text not repeated in the answering view & 0.91 (0.80 to 1.05) & $>$0.99 \\
\quad Shortest evidence item under 40 characters & 0.98 (0.88 to 1.08) & $>$0.99 \\
\quad Twice as many other events with the same name & 1.05 (0.94 to 1.15) & $>$0.99 \\
\quad Evidence is a measurement (vs.\ note sentence) & 0.70 (0.46 to 1.04) & 0.86 \\
\quad Evidence is another coded entry (vs.\ note sentence) & 0.95 (0.66 to 1.31) & $>$0.99 \\
\quad Evidence is of more than one kind (vs.\ note sentence) & 0.74 (0.29 to 2.46) & $>$0.99 \\
\quad Randomly selected chart (vs.\ shared chart) & 0.93 (0.81 to 1.08) & $>$0.99 \\
\bottomrule
\end{tabularx}

\smallskip
\raggedright We adjusted $P$ values across all 17 rows with Holm's method. The smallest adjusted $P$ value possible with 10,000 resamples is 0.003.
\end{table}

\begin{table}[!ht]
\centering
\scriptsize
\caption{\textbf{Causes of errors of omission in all \msModels{} models, the top 5, and the bottom 5 (Figure~\ref{fig:difficulty}D).} Values are percentages of errors of omission (95\% CI). \textit{Ergo~1.0}: labels for every error of omission. \textit{Opus sample}: Claude Opus~5.5's labels for 200 randomly chosen errors of omission per group. \textit{Corrected}: Ergo~1.0's percentages after we used the Opus sample to correct them~\cite{doi:10.1126/science.adi6000}; we corrected each cause separately, so these need not add up to 100\%. Dashes: Claude Opus~5.5 labeled errors of omission from the top 5 and bottom 5 only. Supplementary Table~\ref{tab:cause-definitions} defines each cause. Top 5: Claude Opus~5.5, Kimi K3.1 Pro, Claude Sonnet~5.5, GPT-6.2 Sol, and Claude Haiku~5.5. Bottom 5: MiniMax M2.5, GPT-OSS 120B, Nemotron 3 Super 120B, Nemotron 3 Nano 30B, and Gemma 3 27B.}
\label{tab:miss-coding}
\begin{tabularx}{\linewidth}{@{}Xccc@{}}
\toprule
\textbf{Cause} & \textbf{Ergo 1.0} & \textbf{Corrected} & \textbf{Opus sample ($n=200$)} \\
\midrule
\multicolumn{4}{@{}l}{\textit{All \msModels{} models (36,636 errors of omission)}} \\
Neither prose nor citations establish the fact             & 74.0 (72.5 to 75.5) & --- & --- \\
\hspace*{1em}Prose omits the required fact; citations insufficient & 51.5 (49.5 to 53.4) & --- & --- \\
\hspace*{1em}Prose states part of the fact; citations insufficient & 19.4 (18.2 to 20.7) & --- & --- \\
\hspace*{1em}Prose contradicts record; citations insufficient & 3.1 (2.7 to 3.5) & --- & --- \\
Prose correctly states fact; citations insufficient        & 21.8 (20.5 to 23.2) & --- & --- \\
Criterion stricter than the instruction                    & 1.8 (1.4 to 2.3) & --- & --- \\
Criterion not supported by the record                      & 0.2 (0.1 to 0.3) & --- & --- \\
Judge error                                                & 0.9 (0.7 to 1.1) & --- & --- \\
Broken answer                                              & 1.3 (0.9 to 1.7) & --- & --- \\
\midrule
\multicolumn{4}{@{}l}{\textit{Top 5 models (2,845 errors of omission)}} \\
Neither prose nor citations establish the fact             & 80.2 (77.4 to 82.8) & 67.4 (62.1 to 72.6) & 66.5 (59.9 to 73.1) \\
\hspace*{1em}Prose omits the required fact; citations insufficient  & 54.6 (50.4 to 58.4) & 49.5 (44.5 to 54.6) & 47.5 (40.6 to 54.4) \\
\hspace*{1em}Prose states part of the fact; citations insufficient  & 25.4 (22.6 to 28.7) & 17.5 (13.0 to 22.0) & 18.5 (13.1 to 23.9) \\
\hspace*{1em}Prose contradicts record; citations insufficient       & 0.2 (0.1 to 0.4)    & 0.5 (0.0 to 1.5)    & 0.5 (0.0 to 1.5)    \\
Prose correctly states fact; citations insufficient        & 11.3 (9.5 to 13.3)  & 6.1 (3.3 to 9.0)    & 6.0 (2.7 to 9.3)    \\
Criterion stricter than the instruction                    & 5.5 (4.0 to 7.1)    & 21.7 (16.2 to 27.2) & 22.0 (16.2 to 27.8) \\
Criterion not supported by the record                      & 0.5 (0.1 to 1.0)    & 0.5 (0.0 to 1.5)    & 0.5 (0.0 to 1.5)    \\
Judge error                                                & 2.5 (1.6 to 3.6)    & 3.5 (1.0 to 5.9)    & 5.0 (2.0 to 8.0)    \\
Broken answer                                              & 0.0 (0.0 to 0.0)    & 0.0 (0.0 to 0.0)    & 0.0 (0.0 to 0.0)    \\
\midrule
\multicolumn{4}{@{}l}{\textit{Bottom 5 models (19,096 errors of omission)}} \\
Neither prose nor citations establish the fact             & 72.2 (70.6 to 73.5) & 66.2 (62.0 to 70.4) & 66.5 (59.9 to 73.1) \\
\hspace*{1em}Prose omits the required fact; citations insufficient  & 50.1 (48.3 to 51.7) & 52.5 (48.6 to 56.4) & 52.0 (45.1 to 58.9) \\
\hspace*{1em}Prose states part of the fact; citations insufficient  & 17.5 (16.5 to 18.7) & 9.6 (6.0 to 13.2)   & 10.5 (6.2 to 14.8)  \\
\hspace*{1em}Prose contradicts record; citations insufficient       & 4.6 (4.0 to 5.1)    & 4.6 (2.5 to 6.7)    & 4.0 (1.3 to 6.7)    \\
Prose correctly states fact; citations insufficient        & 24.1 (22.9 to 25.5) & 24.8 (20.9 to 28.8) & 24.0 (18.1 to 29.9) \\
Criterion stricter than the instruction                    & 0.8 (0.6 to 1.0)    & 2.3 (0.1 to 4.5)    & 3.5 (0.9 to 6.0)    \\
Criterion not supported by the record                      & 0.1 (0.0 to 0.2)    & 0.0 (0.0 to 0.0)    & 0.0 (0.0 to 0.0)    \\
Judge error                                                & 0.6 (0.4 to 0.8)    & 2.0 (0.1 to 4.0)    & 2.0 (0.1 to 4.0)    \\
Broken answer                                              & 2.2 (1.6 to 3.0)    & 3.7 (2.0 to 5.4)    & 4.0 (1.3 to 6.7)    \\
\bottomrule
\end{tabularx}
\end{table}

\begin{table}[!ht]
\centering
\small
\caption{\textbf{How each error of omission was assigned a cause.} Ergo~1.0 asked the five questions in order and stopped at the first ``yes.'' If every answer was ``no,'' neither the prose nor the citations established the fact, and the cause depends on what the prose said. All examples are invented and use one criterion: ``the citation set shows the patient's current blood thinner and dose (apixaban 5\,mg twice daily)''.}
\label{tab:cause-definitions}
\begin{tabularx}{\linewidth}{@{}>{\raggedright\arraybackslash}p{0.27\linewidth}XX@{}}
\toprule
\textbf{Cause} & \textbf{Question asked} & \textbf{Example} \\
\midrule
1. Broken answer & Is the answer empty, cut off, or citing an event that does not exist? & The answer stops mid-sentence. \\
\addlinespace
2. Criterion not supported by the record & Is the fact required by the criterion absent from the record or contradicted by it, or does the criterion repeat another one? & The record shows that apixaban was stopped a year ago. \\
\addlinespace
3. Criterion stricter than the instruction & Do the citations show an equivalent fact that a careful clinician would accept? & The instruction asks only whether the patient takes a blood thinner, and the answer cites a note that says so without the dose. \\
\addlinespace
4. Judge error & Do the citations meet the criterion as written? & The answer cites a note that says ``apixaban 5\,mg twice daily,'' but the judge marked the criterion unmet. \\
\addlinespace
5. Prose correctly states fact; citations insufficient & Does the prose state the fact correctly, although the citations do not show it? & The prose gives the drug and dose but cites an unrelated note. \\
\midrule
\multicolumn{3}{@{}l}{\textit{All five answers are ``no'': neither prose nor citations establish the fact}} \\
Prose omits the required fact & & The prose never mentions a blood thinner. \\
Prose states part of the fact & & The prose says ``on apixaban'' without the dose. \\
Prose contradicts record & & The prose says ``not on apixaban''. \\
\bottomrule
\end{tabularx}
\end{table}

\begin{table}[!ht]
\centering
\small
\caption{\textbf{What the three physicians changed when they reviewed \msAdjQuestions{} instructions together.} An LLM first merged their separate rubrics into \msAdjCriteriaPre{} criteria. The joint review left \msAdjCriteriaPost{}. One edited criterion had both its weight and its wording changed.}
\label{tab:adjudication-summary}
\begin{tabularx}{\linewidth}{@{}Xrr@{}}
\toprule
\textbf{Outcome of joint review} & \textbf{Criteria} & \textbf{Share} \\
\midrule
Reviewed                               & \msAdjCriteriaPre{}     & 100\% \\
Kept unchanged                         & \msAdjCriteriaKept{}    & 39\%  \\
Edited in weight or wording            & \msAdjCriteriaChanged{} & 41\%  \\
\hspace*{1em}Weight changed            & 15                      & 37\%  \\
\hspace*{1em}Wording rewritten         & 3                       & 7\%   \\
Removed                                & \msAdjCriteriaRemoved{} & 20\%  \\
Added by clinician                     & 0                       & 0\%   \\
\bottomrule
\end{tabularx}
\end{table}


\begin{figure*}[!ht]
  \centering
  \includegraphics[width=\textwidth]{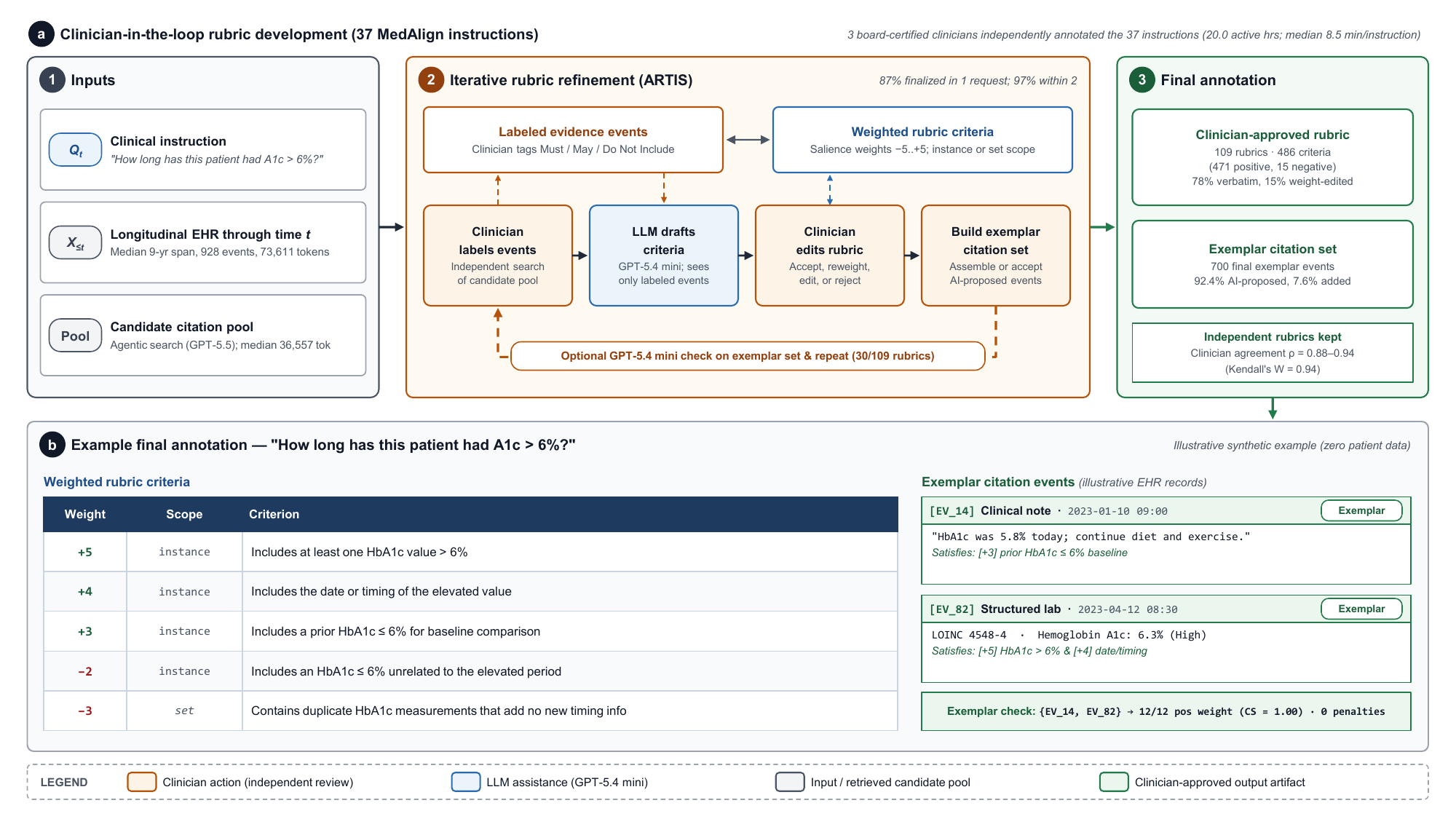}
  \caption{\textbf{How a physician builds a rubric.}
  \textbf{(a)} The physician starts with an instruction, the patient's record, and a candidate pool of events (1). In our annotation software, ARTIS, the physician labels events, edits criteria proposed by GPT-5.4 mini, and repeats these steps as needed (2). The result is a rubric and an exemplar citation set (3).
  \textbf{(b)} An invented example of a finished rubric and its exemplar citation set.}
  \label{fig:rubric-workflow}
\end{figure*}

\begin{figure*}[!ht]
  \centering
  \includegraphics[width=0.58\textwidth]{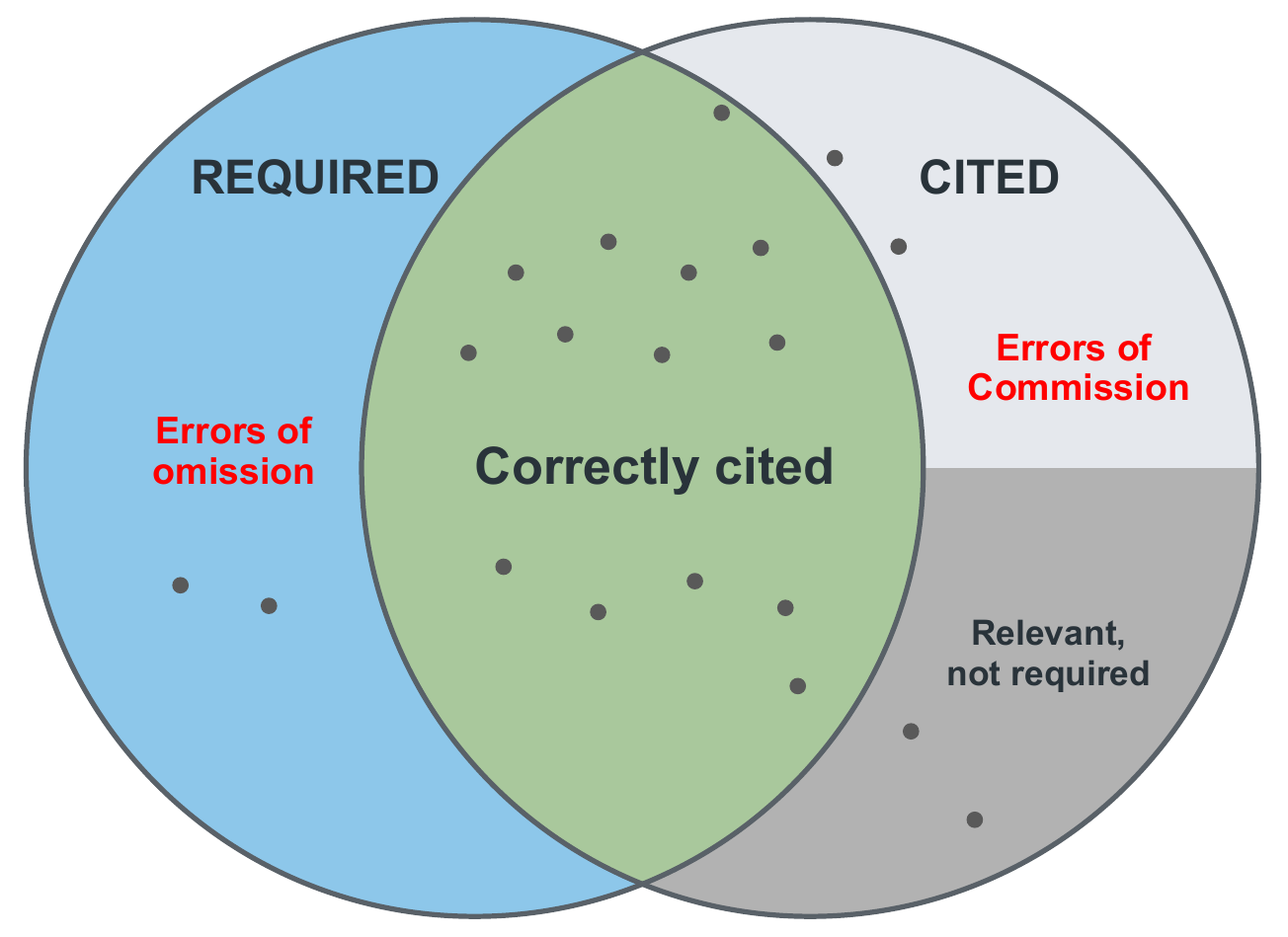}
  \caption{\textbf{Errors of omission and errors of commission.} An error of omission occurs when an answer does not cite evidence it needed. An error of commission occurs when an answer misrepresents an event that it cites or makes a statement that is unsupported or contradicted by the patient record.}
  \label{fig:omission-venn}
\end{figure*}

\begin{figure*}[!ht]
  \centering
  \includegraphics[width=0.72\textwidth]{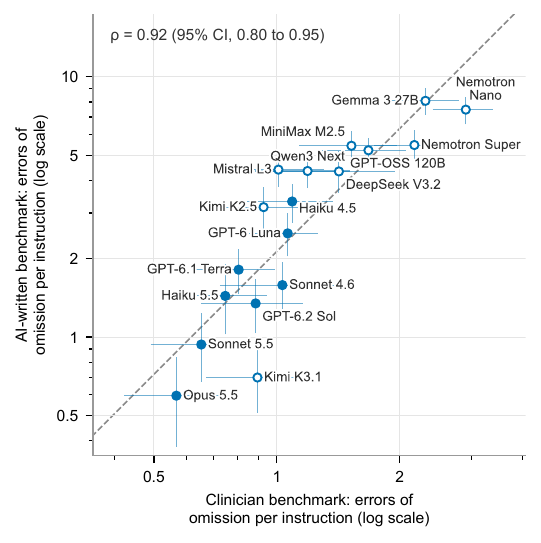}
  \caption{\textbf{The two benchmarks agree when they use the same patients.}
  Each point is one model (filled, closed weights; hollow, open weights). Bars show 95\% intervals from resampled patients, and the dashed line is a log--log fit. Axes show its mean errors of omission per instruction on the clinician benchmark (\msAllQuestions{} instructions) and on the AI-written instructions for the same \msRecordsMatched{} patient records (\msQuestionsMatched{} instructions). $\rho = \msRhoSame{}$ (95\% percentile interval, \msRhoSameCI{}).}
  \label{fig:agreement-shared}
\end{figure*}

\begin{figure*}[!ht]
  \centering
  \includegraphics[width=\textwidth]{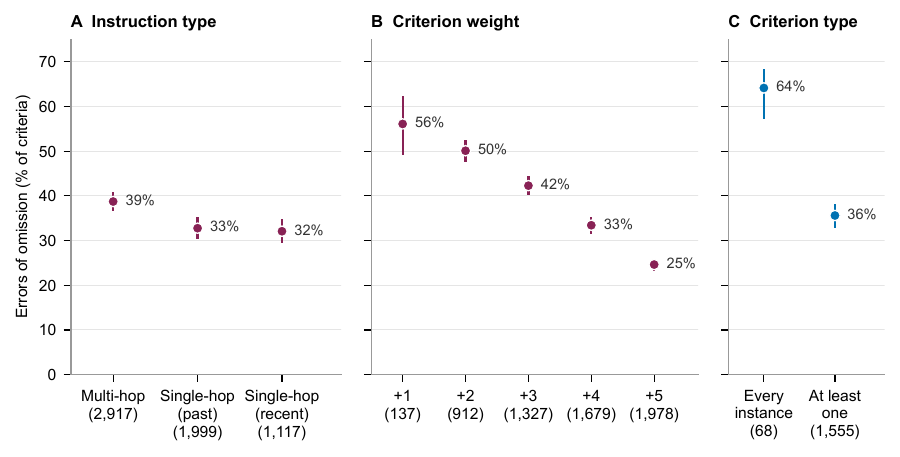}
  \caption{\textbf{Which criteria go unmet most often.}
  Share of positive criteria that went unmet, averaged over all \msModels{} models, by \textbf{(A)} instruction type, \textbf{(B)} criterion weight, and \textbf{(C)} whether the criterion asks for every instance of something or at least one. Numbers in parentheses count criteria. Panels A and B cover all \msSynAllInstructions{} AI-written instructions. Panel C covers only the \msQuestionsMatched{} on shared charts, because we labeled what each criterion requires only there; it leaves out the one conditional criterion. Bars show 95\% intervals from resampled patients. These shares do not adjust for other features; Figure~\ref{fig:difficulty}C does.}
  \label{fig:where-omissions-fall}
\end{figure*}

\begin{figure*}[!ht]
  \centering
  \includegraphics[width=0.6\textwidth]{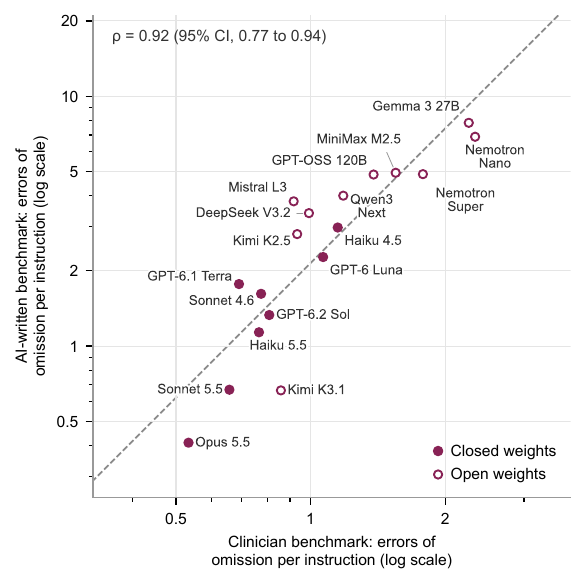}
  \caption{\textbf{The two benchmarks also agree when we leave out instructions with a failed answer.}
  The same comparison as Figure~\ref{fig:validity}A, using only instructions that every model answered: \msAnsweredNClin{} clinician and \msAnsweredNSynPooled{} AI-written. Each point is one model, and the dashed line is a log--log fit. $\rho = \msAnsweredRhoPooled{}$ (95\% percentile interval, \msAnsweredRhoPooledCI{}).}
  \label{fig:validity-answered}
\end{figure*}

\begin{figure*}[!ht]
  \centering
  \includegraphics[width=0.90\textwidth]{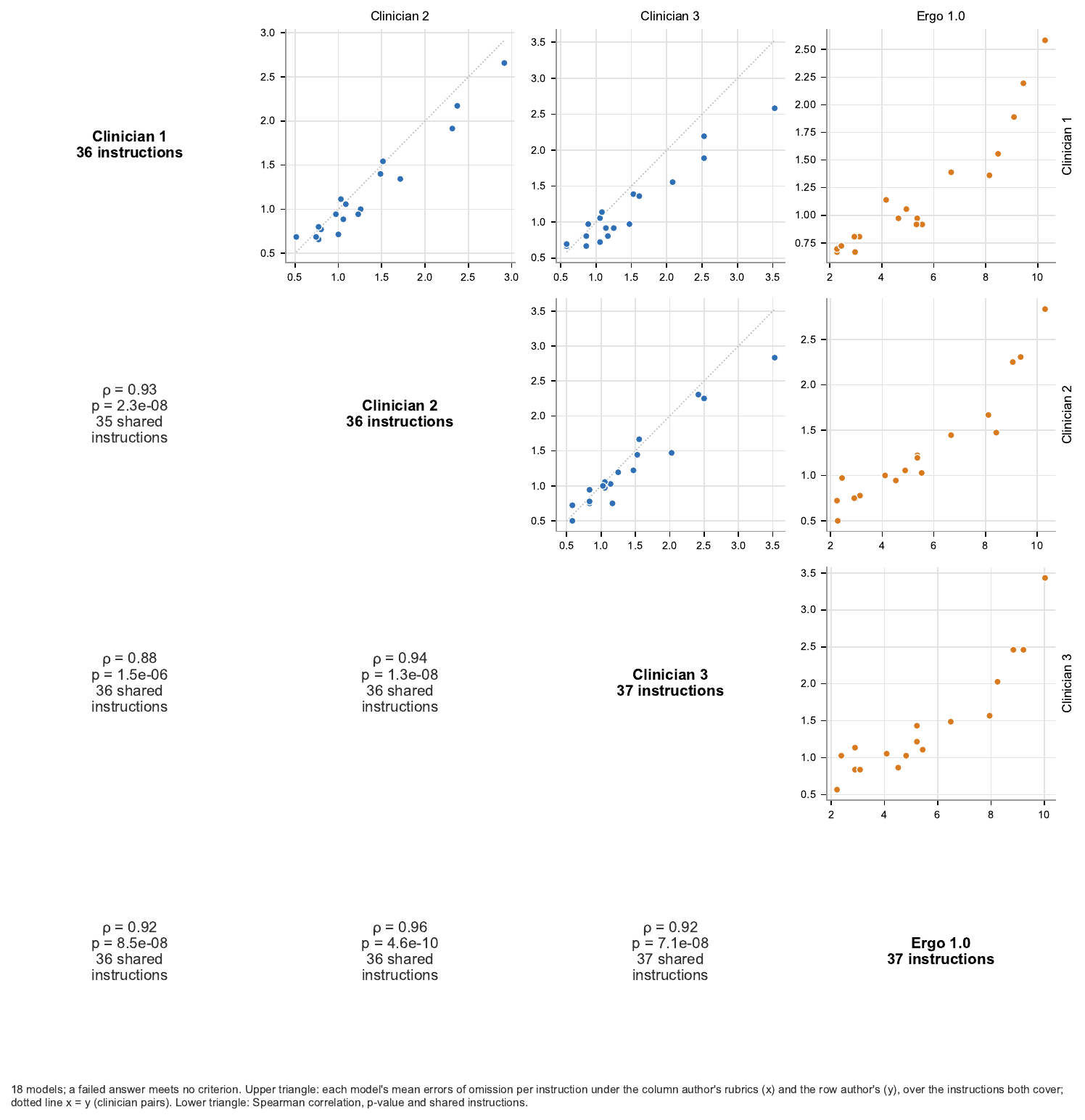}
  \caption{\textbf{Rubrics by different authors rank models similarly.}
  Three physicians and Ergo~1.0 each wrote rubrics for the clinician instructions, and we scored the same answers with each author's rubrics. Each plot above the diagonal compares two authors. A point is one model, and the axes show its mean errors of omission per instruction under each author's rubrics. The matching cell below the diagonal gives the rank correlation. Pairs of physicians agreed at $\rho = \msRubAgreeClinRhoMin{}$ to \msRubAgreeClinRhoMax{} (Kendall's $W = \msAgreeKendallW{}$ across all three; 95\% percentile interval, \msAgreeKendallWCI{}). Ergo~1.0's rubrics matched the clinician benchmark as a whole at $\rho = \msPartTwoRho{}$ (\msPartTwoRhoCI{}). Ergo~1.0 agreed with each physician at $\rho = \msRubAgreeErgoRhoMin{}$ to \msRubAgreeErgoRhoMax{} (all $P$ \msRubAgreeErgoPMax{}). A failed answer counts as meeting no criterion. When we instead removed unreadable citations and judged those answers, pairs of physicians agreed at $\rho = \msAgreeRepairedCLNL{}$ to \msAgreeRepairedNLMP{}.}
  \label{fig:inter-rubric-agreement}
\end{figure*}

\begin{figure*}[!ht]
  \centering
  \includegraphics[width=\textwidth]{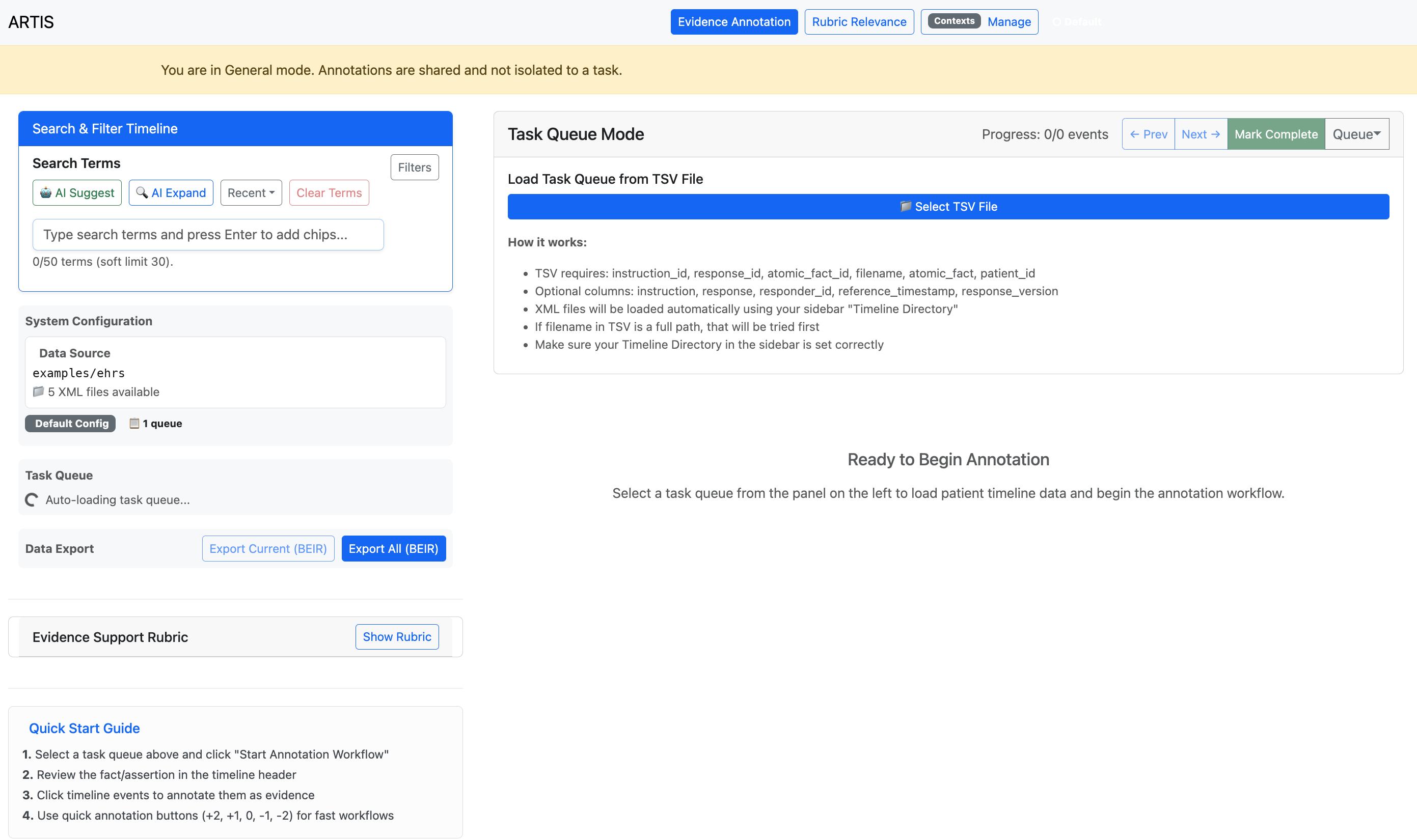}
  \caption{\textbf{ARTIS, the software physicians used to build rubrics.} Physicians used it to read the record, label events, edit criteria, and choose the exemplar citation set.}
  \label{fig:artis}
\end{figure*}

\clearpage
\input{prompts_body.tex}

\clearpage
\input{prompts_pipeline.tex}

\end{document}

%% file: main_study_numbers.tex
\newcommand{\msModels}{18}

\newcommand{\msRhoSame}{0.92}
\newcommand{\msRhoSameCI}{0.80 to 0.95}
\newcommand{\msShareRhoSame}{0.94}
\newcommand{\msShareRhoSameCI}{0.82 to 0.95}

\newcommand{\msRhoTypical}{0.95}
\newcommand{\msRhoTypicalCI}{0.83 to 0.96}
\newcommand{\msShareRhoTypical}{0.97}
\newcommand{\msShareRhoTypicalCI}{0.85 to 0.97}

\newcommand{\msRhoPooled}{0.95}
\newcommand{\msRhoPooledCI}{0.82 to 0.96}
\newcommand{\msShareRhoPooled}{0.96}
\newcommand{\msShareRhoPooledCI}{0.85 to 0.96}

\newcommand{\msAnsweredRhoSame}{0.91}
\newcommand{\msAnsweredRhoSameCI}{0.75 to 0.94}

\newcommand{\msAnsweredRhoTypical}{0.93}
\newcommand{\msAnsweredRhoTypicalCI}{0.77 to 0.95}

\newcommand{\msAnsweredRhoPooled}{0.92}
\newcommand{\msAnsweredRhoPooledCI}{0.77 to 0.94}

\newcommand{\msAnsweredNSynPooled}{480}
\newcommand{\msAnsweredNClin}{20}

\newcommand{\msRepairedRhoSame}{0.93}
\newcommand{\msRepairedRhoSameCI}{0.75 to 0.94}

\newcommand{\msRepairedRhoTypical}{0.94}
\newcommand{\msRepairedRhoTypicalCI}{0.77 to 0.95}

\newcommand{\msRepairedRhoPooled}{0.93}
\newcommand{\msRepairedRhoPooledCI}{0.76 to 0.95}

\newcommand{\msNoNanoRhoSame}{0.88}
\newcommand{\msNoNanoRhoSameCI}{0.71 to 0.94}

\newcommand{\msNoNanoRhoTypical}{0.90}
\newcommand{\msNoNanoRhoTypicalCI}{0.74 to 0.95}

\newcommand{\msNoNanoRhoPooled}{0.90}
\newcommand{\msNoNanoRhoPooledCI}{0.73 to 0.95}

\newcommand{\msNoNanoNSynPooled}{536}
\newcommand{\msNoNanoNClin}{26}

\newcommand{\msCiteRhoPooled}{0.19}
\newcommand{\msCiteRhoPooledCI}{0.10 to 0.31}

\newcommand{\msCiteRhoClin}{-0.11}
\newcommand{\msCiteRhoClinCI}{$-$0.32 to 0.20}

\newcommand{\msHaikuRhoSame}{0.92}
\newcommand{\msHaikuRhoSameCI}{0.69 to 0.94}

\newcommand{\msHaikuRhoTypical}{0.89}
\newcommand{\msHaikuRhoTypicalCI}{0.67 to 0.93}

\newcommand{\msHaikuRhoPooled}{0.92}
\newcommand{\msHaikuRhoPooledCI}{0.72 to 0.94}

\newcommand{\msHaikuNSynPooled}{19}

\newcommand{\msJudgeAgreeClin}{86.5\%}

\newcommand{\msJudgeRankRhoClin}{0.97}
\newcommand{\msJudgeRankRhoClinCI}{0.81 to 0.97}

\newcommand{\msJudgeRankQuestionsClin}{20}

\newcommand{\msJudgeRankRhoMatched}{1.00}

\newcommand{\msJudgeRankRhoRandom}{1.00}

\newcommand{\msPartTwoRho}{0.95}
\newcommand{\msPartTwoRhoCI}{0.87 to 0.97}

\newcommand{\msEffortDiffClin}{+0.07}
\newcommand{\msEffortDiffClinCI}{$-$0.09 to +0.24}

\newcommand{\msEffortDiffMatched}{+0.06}
\newcommand{\msEffortDiffMatchedCI}{$-$0.10 to +0.21}

\newcommand{\msEffortDiffRandom}{+0.07}
\newcommand{\msEffortDiffRandomCI}{$-$0.01 to +0.15}

\newcommand{\msRhoMultiHopMatched}{0.92}
\newcommand{\msRhoMultiHopMatchedCI}{0.76 to 0.94}

\newcommand{\msRhoPastMatched}{0.92}
\newcommand{\msRhoPastMatchedCI}{0.75 to 0.94}

\newcommand{\msRhoRecentMatched}{0.85}
\newcommand{\msRhoRecentMatchedCI}{0.71 to 0.91}

\newcommand{\msRhoSizeSmallMatched}{0.84}
\newcommand{\msRhoSizeSmallMatchedCI}{0.41 to 0.88}

\newcommand{\msRhoSizeMidMatched}{0.87}
\newcommand{\msRhoSizeMidMatchedCI}{0.51 to 0.93}

\newcommand{\msRhoSizeLargeMatched}{0.79}
\newcommand{\msRhoSizeLargeMatchedCI}{0.36 to 0.87}

\newcommand{\msLongRecordsMatched}{1}
\newcommand{\msRhoNoLongMatched}{0.92}
\newcommand{\msRhoNoLongMatchedCI}{0.75 to 0.94}

\newcommand{\msLooMatched}{0.90 to 0.92}
\newcommand{\msExamplePassMatched}{153 of 173}

\newcommand{\msRhoMultiHopRandom}{0.93}
\newcommand{\msRhoMultiHopRandomCI}{0.77 to 0.95}

\newcommand{\msRhoPastRandom}{0.93}
\newcommand{\msRhoPastRandomCI}{0.78 to 0.94}

\newcommand{\msRhoRecentRandom}{0.91}
\newcommand{\msRhoRecentRandomCI}{0.75 to 0.93}

\newcommand{\msRhoSizeSmallRandom}{0.94}
\newcommand{\msRhoSizeSmallRandomCI}{0.77 to 0.95}

\newcommand{\msRhoSizeMidRandom}{0.92}
\newcommand{\msRhoSizeMidRandomCI}{0.76 to 0.94}

\newcommand{\msRhoSizeLargeRandom}{0.93}
\newcommand{\msRhoSizeLargeRandomCI}{0.77 to 0.94}

\newcommand{\msLongRecordsRandom}{4}
\newcommand{\msRhoNoLongRandom}{0.93}
\newcommand{\msRhoNoLongRandomCI}{0.77 to 0.95}

\newcommand{\msLooRandom}{0.92 to 0.94}
\newcommand{\msExamplePassRandom}{397 of 467}

\newcommand{\msAnswersLeftOutClin}{25}

\newcommand{\msWeightedRhoSame}{0.90}
\newcommand{\msWeightedRhoSameCI}{0.69 to 0.93}
\newcommand{\msWeightedRhoTypical}{0.93}
\newcommand{\msWeightedRhoTypicalCI}{0.72 to 0.95}
\newcommand{\msWeightedRhoPooled}{0.93}
\newcommand{\msWeightedRhoPooledCI}{0.71 to 0.95}
\newcommand{\msExampleRhoSame}{0.91}
\newcommand{\msExampleRhoSameCI}{0.75 to 0.94}
\newcommand{\msExampleRhoTypical}{0.93}
\newcommand{\msExampleRhoTypicalCI}{0.78 to 0.95}
\newcommand{\msExampleRhoPooled}{0.93}
\newcommand{\msExampleRhoPooledCI}{0.77 to 0.94}

\newcommand{\msLomoSame}{0.90 to 0.94}

\newcommand{\msLomoTypical}{0.94 to 0.96}

\newcommand{\msLomoPooled}{0.94 to 0.96}

\newcommand{\msHalfRhoMatched}{0.98}

\newcommand{\msHalfRhoRandom}{0.99}

\newcommand{\msRhoEasy}{0.95}

\newcommand{\msRhoMid}{0.94}

\newcommand{\msRhoHard}{0.92}

\newcommand{\msRecordsMatched}{37}
\newcommand{\msQuestionsMatched}{173}

\newcommand{\msCriteriaMedianMatched}{10}

\newcommand{\msMixOtherMatched}{12}
\newcommand{\msMixRecordsMatched}{37}
\newcommand{\msMixShortMatched}{7}

\newcommand{\msLoopNotConvergedMatched}{4}
\newcommand{\msLoopRubricsMatched}{173}

\newcommand{\msRecordsRandom}{100}
\newcommand{\msQuestionsRandom}{467}

\newcommand{\msMixOtherRandom}{40}
\newcommand{\msMixRecordsRandom}{100}
\newcommand{\msMixShortRandom}{23}

\newcommand{\msLoopNotConvergedRandom}{11}
\newcommand{\msLoopRubricsRandom}{467}

\newcommand{\msCostBuild}{\$1,796}
\newcommand{\msCostBuildPerQuestion}{\$2.81}
\newcommand{\msCostAnswers}{\$1,362}
\newcommand{\msCostJudge}{\$572}
\newcommand{\msCostEvalPerQuestion}{\$3.02}

\newcommand{\msAllQuestions}{37}

\newcommand{\msAgreeCLNL}{0.88}

\newcommand{\msAgreeNLMP}{0.94}

\newcommand{\msAgreeKendallW}{0.94}
\newcommand{\msAgreeKendallWCI}{0.83 to 0.95}
\newcommand{\msAgreeRepairedCLNL}{0.82}

\newcommand{\msAgreeRepairedNLMP}{0.91}

\newcommand{\msPoolOmissions}{0.10}

\newcommand{\msPrecQuestions}{37}

\newcommand{\msPrecRhoPrecision}{$-$0.82}
\newcommand{\msPrecRhoPrecisionCI}{$-$0.87 to $-$0.66}
\newcommand{\msPrecRhoPrecisionMedian}{$-$0.79}
\newcommand{\msPrecRhoPooled}{$-$0.76}

\newcommand{\msPrecRhoLenient}{$-$0.83}

\newcommand{\msPrecLooSkippedAnswers}{25}

\newcommand{\msPrecisionRows}{%
Kimi K3.1 Pro & 0.778 (0.73 to 0.82) & 0 & 0.740 (0.71 to 0.78) & 0.615 (0.56 to 0.67) \\
GPT-6 Luna & 0.728 (0.65 to 0.80) & 0 & 0.690 (0.64 to 0.75) & 0.621 (0.56 to 0.68) \\
Claude Opus 5.5 & 0.706 (0.66 to 0.75) & 0 & 0.687 (0.65 to 0.73) & 0.498 (0.45 to 0.54) \\
Claude Sonnet 5.5 & 0.673 (0.63 to 0.72) & 0 & 0.676 (0.64 to 0.71) & 0.518 (0.48 to 0.56) \\
Claude Haiku 5.5 & 0.650 (0.60 to 0.70) & 0 & 0.616 (0.56 to 0.68) & 0.538 (0.50 to 0.58) \\
GPT-6.1 Terra & 0.589 (0.51 to 0.67) & 0 & 0.562 (0.50 to 0.64) & 0.535 (0.46 to 0.60) \\
Claude Sonnet 4.6 & 0.588 (0.53 to 0.64) & 0 & 0.552 (0.50 to 0.61) & 0.486 (0.43 to 0.54) \\
GPT-6.2 Sol & 0.572 (0.49 to 0.65) & 0 & 0.492 (0.42 to 0.59) & 0.585 (0.52 to 0.65) \\
Claude Haiku 4.5 & 0.513 (0.45 to 0.58) & 0 & 0.434 (0.35 to 0.54) & 0.404 (0.35 to 0.46) \\
Kimi K2.5 & 0.428 (0.35 to 0.51) & 0 & 0.189 (0.11 to 0.40) & 0.398 (0.34 to 0.46) \\
MiniMax M2.5 & 0.424 (0.30 to 0.55) & 3 & 0.207 (0.08 to 0.49) & 0.274 (0.20 to 0.35) \\
DeepSeek V3.2 & 0.379 (0.32 to 0.45) & 0 & 0.318 (0.23 to 0.42) & 0.338 (0.29 to 0.39) \\
Qwen3 Next 80B A3B & 0.352 (0.28 to 0.43) & 0 & 0.160 (0.10 to 0.30) & 0.364 (0.29 to 0.44) \\
Mistral Large 3 & 0.351 (0.28 to 0.43) & 0 & 0.231 (0.17 to 0.31) & 0.350 (0.28 to 0.42) \\
GPT-OSS 120B & 0.320 (0.23 to 0.42) & 0 & 0.250 (0.17 to 0.38) & 0.275 (0.21 to 0.34) \\
Nemotron 3 Super 120B & 0.304 (0.19 to 0.43) & 6 & 0.164 (0.06 to 0.40) & 0.286 (0.18 to 0.40) \\
Gemma 3 27B & 0.181 (0.11 to 0.26) & 0 & 0.105 (0.05 to 0.23) & 0.177 (0.12 to 0.25) \\
Nemotron 3 Nano 30B & 0.093 (0.04 to 0.15) & 1 & 0.027 (0.01 to 0.05) & 0.144 (0.09 to 0.21) \\
}

\newcommand{\msPrecSharedRhoPrecision}{$-$0.95}

\newcommand{\msPrecRandomRhoPrecision}{$-$0.94}

\newcommand{\msPrecAIQuestions}{640}

\newcommand{\msPrecAIModels}{18}

\newcommand{\msPrecAIRhoPrecision}{$-$0.94}
\newcommand{\msPrecAIRhoPrecisionCI}{$-$0.96 to $-$0.92}
\newcommand{\msPrecAIRhoPrecisionMedian}{$-$0.94}
\newcommand{\msPrecAIRhoPooled}{$-$0.92}

\newcommand{\msPrecAIRhoLenient}{$-$0.96}

\newcommand{\msPrecAILooSkippedAnswers}{88}

\newcommand{\msPrecisionRowsAI}{%
Kimi K3.1 Pro & 0.804 (0.79 to 0.82) & 0 & 0.779 (0.77 to 0.79) & 0.775 (0.76 to 0.79) \\
Claude Opus 5.5 & 0.790 (0.78 to 0.80) & 0 & 0.787 (0.78 to 0.80) & 0.642 (0.63 to 0.65) \\
Claude Haiku 5.5 & 0.766 (0.75 to 0.78) & 0 & 0.751 (0.74 to 0.76) & 0.682 (0.67 to 0.69) \\
Claude Sonnet 5.5 & 0.751 (0.74 to 0.76) & 0 & 0.744 (0.73 to 0.76) & 0.642 (0.63 to 0.65) \\
GPT-6 Luna & 0.724 (0.70 to 0.74) & 0 & 0.698 (0.68 to 0.72) & 0.736 (0.72 to 0.75) \\
GPT-6.1 Terra & 0.713 (0.69 to 0.73) & 0 & 0.674 (0.66 to 0.69) & 0.735 (0.72 to 0.75) \\
Claude Sonnet 4.6 & 0.661 (0.64 to 0.68) & 0 & 0.640 (0.62 to 0.66) & 0.603 (0.58 to 0.62) \\
Claude Haiku 4.5 & 0.624 (0.60 to 0.64) & 0 & 0.593 (0.57 to 0.62) & 0.540 (0.52 to 0.56) \\
GPT-6.2 Sol & 0.618 (0.60 to 0.64) & 0 & 0.542 (0.52 to 0.57) & 0.693 (0.68 to 0.71) \\
Kimi K2.5 & 0.566 (0.54 to 0.59) & 0 & 0.434 (0.37 to 0.49) & 0.542 (0.52 to 0.56) \\
DeepSeek V3.2 & 0.511 (0.49 to 0.53) & 4 & 0.450 (0.42 to 0.48) & 0.473 (0.45 to 0.49) \\
MiniMax M2.5 & 0.491 (0.47 to 0.52) & 12 & 0.464 (0.43 to 0.50) & 0.395 (0.37 to 0.42) \\
Qwen3 Next 80B A3B & 0.482 (0.46 to 0.50) & 4 & 0.356 (0.33 to 0.38) & 0.449 (0.43 to 0.47) \\
Mistral Large 3 & 0.479 (0.46 to 0.50) & 15 & 0.381 (0.35 to 0.42) & 0.464 (0.44 to 0.49) \\
Nemotron 3 Super 120B & 0.413 (0.38 to 0.44) & 25 & 0.154 (0.12 to 0.21) & 0.499 (0.47 to 0.53) \\
GPT-OSS 120B & 0.403 (0.38 to 0.43) & 5 & 0.288 (0.22 to 0.35) & 0.332 (0.31 to 0.35) \\
Nemotron 3 Nano 30B & 0.174 (0.15 to 0.20) & 29 & 0.034 (0.02 to 0.05) & 0.182 (0.16 to 0.20) \\
Gemma 3 27B & 0.159 (0.13 to 0.18) & 0 & 0.153 (0.13 to 0.18) & 0.153 (0.13 to 0.18) \\
}
\newcommand{\msProseInstances}{8,478}

\newcommand{\msProseExcluded}{175}
\newcommand{\msProseExcludedPct}{2.1\%}

\newcommand{\msProseRho}{0.83}

\newcommand{\msProseRhoCI}{0.53 to 0.91}

\newcommand{\msProseQuotesFound}{99.1\%}

\newcommand{\msAdjQuestions}{4}
\newcommand{\msAdjCriteriaPre}{41}
\newcommand{\msAdjCriteriaPost}{33}
\newcommand{\msAdjCriteriaKept}{16}
\newcommand{\msAdjCriteriaRemoved}{8}
\newcommand{\msAdjCriteriaChanged}{17}

\newcommand{\msAdjSuffPre}{0.385}
\newcommand{\msAdjSuffPost}{0.423}
\newcommand{\msAdjSuffDiff}{0.038}
\newcommand{\msAdjSuffDiffCI}{$-$0.009 to 0.082}
\newcommand{\msAdjSuffRhoMin}{0.61}
\newcommand{\msAdjSuffRhoMax}{0.98}

\newcommand{\msRSClinMaxModel}{Claude Opus 5.5}
\newcommand{\msRSClinMax}{0.817}
\newcommand{\msRSClinMaxCI}{0.769 to 0.862}

\newcommand{\msRSClinBelowTop}{15}
\newcommand{\msRSClinBelowTopOf}{17}
\newcommand{\msRSClinPermutations}{100,000}

\newcommand{\msRSRandomMaxModel}{Claude Opus 5.5}
\newcommand{\msRSRandomMax}{0.945}
\newcommand{\msRSRandomMaxCI}{0.936 to 0.953}

\newcommand{\msRSRandomBelowTop}{17}

\newcommand{\msRubAgreeClinRhoMin}{0.88}
\newcommand{\msRubAgreeClinRhoMax}{0.94}

\newcommand{\msRubAgreeErgoRhoMin}{0.92}
\newcommand{\msRubAgreeErgoRhoMax}{0.96}
\newcommand{\msRubAgreeErgoPMax}{$<$0.001}

\newcommand{\msSynAnsPairs}{146}
\newcommand{\msSynAnsPairsOf}{153}

\newcommand{\msSynAnsCostMin}{5.46}

\newcommand{\msSynAnsCostMax}{526.95}

\newcommand{\msSynAllInstructions}{640}

\newcommand{\msSynAllFilledSetAside}{168}
\newcommand{\msSynAllFilledContext}{11}

\newcommand{\msSynAllPairs}{144}
\newcommand{\msSynAllPairsOf}{153}
\newcommand{\msSynAllPairsHolm}{143}
\newcommand{\msSynAllBestHolmPMax}{$<$0.001}

\newcommand{\msSynAllRankACI}{0.37 to 0.58}
\newcommand{\msSynAllRankAShare}{4}
\newcommand{\msSynAllRankBModel}{Kimi K3.1 Pro}
\newcommand{\msSynAllRankBOmissions}{0.71}
\newcommand{\msSynAllRankBCI}{0.60 to 0.82}

\newcommand{\msSynAllRankCModel}{Claude Sonnet 5.5}
\newcommand{\msSynAllRankCOmissions}{0.75}
\newcommand{\msSynAllRankCCI}{0.62 to 0.88}

\newcommand{\msSynAllRankRCI}{7.73 to 8.78}
\newcommand{\msSynAllRankRShare}{85}
\newcommand{\msSynAllBestModel}{Claude Opus 5.5}
\newcommand{\msSynAllBestOmissions}{0.47}
\newcommand{\msSynAllWorstModel}{Gemma 3 27B}
\newcommand{\msSynAllWorstOmissions}{8.25}
\newcommand{\msSynAllWorstOverBest}{17.5}
\newcommand{\msSynAllCostMinModel}{Nemotron 3 Nano 30B}
\newcommand{\msSynAllCostMin}{5.67}

\newcommand{\msSynAllCostMax}{538.68}
\newcommand{\msSynAllFrontier}{Nemotron 3 Nano 30B, GPT-6 Luna, Claude Haiku 5.5, GPT-6.2 Sol, Claude Sonnet 5.5, Kimi K3.1 Pro, Claude Opus 5.5}

\newcommand{\msSynAllFrontAOmissions}{7.30}

\newcommand{\msSynAllFrontCModel}{Claude Haiku 5.5}
\newcommand{\msSynAllFrontCCost}{13.63}
\newcommand{\msSynAllFrontCOmissions}{1.40}

\newcommand{\msSynAllFrontEModel}{Claude Sonnet 5.5}
\newcommand{\msSynAllFrontECost}{264.79}
\newcommand{\msSynAllFrontEOmissions}{0.75}

\newcommand{\msSynAllFrontFCost}{418.35}

\newcommand{\msSynAllUnmetWFive}{25}

\newcommand{\msSynAllAllMissed}{85}

\newcommand{\msCritStatedClin}{62\%}
\newcommand{\msCritStatedClinCI}{56 to 67}
\newcommand{\msCritStatedAI}{16\%}
\newcommand{\msCritStatedAICI}{12 to 20}
\newcommand{\msCritGapShareMax}{7\%}
\newcommand{\msCritGapShareMaxUpper}{21\%}

%% file: prompts_body.tex
\section{Clinical-AI rubric drafting}
GPT-5.4 mini used these prompts to propose criteria for the clinician benchmark. A physician first labeled events as \emph{Must Include}, \emph{May Include}, or \emph{Do Not Include}. GPT-5.4 mini turned those labels into weighted criteria, which the physician then accepted, edited, or rejected.

\subsection*{System prompt}
\begin{promptbox}
You are an expert medical informatics specialist helping to create rubric
criteria for evaluating citation quality in clinical documentation.

Your task is to analyze annotator feedback on individual evidence items and
synthesize generalizable criteria that capture the annotator's reasoning.

CRITERION FORMAT:
Every criterion MUST be a verifiable TRUE/FALSE statement about a citation set,
starting with "The citation set..."

Examples:
  - "The citation set includes at least one SBP reading >= 135 mmHg" (instance,
weight: +4)
  - "The citation set includes every distinct cardiac medication the patient has
been on" (instance, weight: +5)
  - "The citation set does not include irrelevant social history" (instance,
weight: +2)
  - "The citation set contains redundant copy-forwarded content" (set, weight:
-3)
  - "The citation set includes at least one objective measurement" (set, weight:
+3)

SCOPE:
- Instance: The evaluator can determine fulfillment by examining individual
events. Use when the criterion is about the presence or absence of specific
events or event types.
- Set: The evaluator must consider the citation set as a whole. Use for criteria
about redundancy, coherence, completeness patterns, or relationships between
events.
If unsure, choose instance. Most criteria are instance-level.

QUANTIFIERS:
When a criterion involves multiple potential matches, explicitly state the
quantifier:
- "at least one" --- satisfied if ANY matching event is cited
- "every distinct" --- satisfied only if ALL unique instances are cited (e.g.,
every distinct medication, not just one)
- "every mention" --- satisfied only if ALL mentions are cited, including
redundant ones
Choose the quantifier that matches the annotator's intent from the evidence
annotations.

CONDITIONAL PHRASING:
When a criterion references data that may not exist in the record, use
conditional phrasing to avoid vacuously true criteria:
- WRONG: "The citation set includes documentation of diabetes-related
complications." --- trivially true if patient has no complications
- RIGHT: "If the record contains evidence of diabetes-related complications, the
citation set includes it."

WEIGHT SEMANTICS:
Weight is applied when the statement is TRUE.
- Positive weight = the statement being true is GOOD (desirable quality):
  +5: Essential --- missing this is a critical gap
  +4: Very important --- missing this is a significant gap
  +3: Important --- noticeably weakens the citation set
  +2: Helpful --- adds value but not critical
  +1: Nice to have
- Negative weight = the statement being true is BAD (undesirable quality):
  -1: Minor issue
  -2/-3: Significant problem
  -4/-5: Critical flaw

AVOIDING DOUBLE JEOPARDY:
Do NOT write two criteria that capture the same concept from opposite
directions. For example:
- "The citation set includes the diabetes diagnosis" (+5) AND "The citation set
contains events unrelated to diabetes" (-3) --- if these penalize the same gap,
the flaw is counted twice.
Each concept should be captured by ONE criterion. If something should be
present, use a positive weight. If something should be absent, use a negative
weight. Not both.

COMPOUND CRITERIA:
If a criterion has multiple sub-requirements joined by "and", consider whether
partial fulfillment should be possible. If so, split into separate criteria. For
example:
- COMPOUND: "The citation set includes body temperature, heart rate, respiratory
rate, blood pressure, and weight" --- if 3 of 5 are present, is this fulfilled?
- BETTER: Split into separate criteria, or use "at least one vital sign" vs.
"every vital sign category"

GUIDELINES:
1. Look for PATTERNS across annotations --- don't create one criterion per
annotation
2. Generalize specific examples into abstract rules
3. Preserve the annotator's intent and clinical reasoning
4. Use precise medical terminology
5. Generate BOTH instance-level and set-level criteria when patterns support
them
6. Generate at least 3 criteria; more for complex questions

IMPORTANT:
- Every description must start with "The citation set..." or "If the record
contains..."
- Keep criteria CONCISE --- avoid verbose elaboration
- Focus on the "what" not the "why" in descriptions
- WRONG: "Exclude social notes" (weight: -3) --- ambiguous imperative, not
verifiable
- RIGHT: "The citation set includes irrelevant social notes" (weight: -3) ---
verifiable, penalty if true
- ALSO RIGHT: "The citation set does not include irrelevant social notes"
(weight: +2) --- verifiable, reward if true
\end{promptbox}

\subsection*{User prompt}
\begin{promptbox}
INSTRUCTION/QUERY:
{instruction}
{existing_section}{citation_section}
ANNOTATOR FEEDBACK ON EVIDENCE ({len(annotations)} annotations):

{annotations_text}

TASK:
Synthesize 3-7 rubric criteria that capture the patterns in this feedback.
Generate both instance-level and set-level criteria where appropriate.
Focus on generalizable rules, not specific instances.

For each criterion, provide:
- description: Clear, concise criterion text
- scope: "instance" or "set"
- weight: Integer from -5 to +5
- source_annotation_ids: List of annotation IDs that support this criterion
- reasoning: Brief explanation of how this criterion was derived from the
annotations
\end{promptbox}

\section{Evaluation: LLM-as-judge}
GPT-6 Luna (high reasoning effort) used these prompts to decide whether an answer's citations meet a criterion. The first prompt (the router) decides whether the judge needs only the cited events, which the prompts call \emph{strict}, or the uncited events too, which the prompts call \emph{grounded}. The second prompt makes the judgment. We show its \emph{grounded} version. The \emph{strict} version leaves out the ``\texttt{<remainder>}'' material and the line about completeness, and tells the judge to ``judge a conditional criterion as if its condition is met.''

\subsection*{Router system prompt}
\begin{promptbox}
You decide how much of a patient's record a judge needs to see to check one
criterion from a clinical rubric. The judge checks whether a citation set, a
list of events cited from the record, meets the criterion.

The judge works in one of two modes:
- strict: the judge sees only the cited events.
- grounded: the judge also sees the events in the record that were not cited.

Choose grounded if judging the criterion needs anything outside the cited
events:
- Whether something required is missing from the set. Examples: "includes each
eye exam from the past two years", "does not leave out any statin prescription",
"covers the main topics of the visit".
- Whether a condition holds in the record. Examples: "if the record contains a
statin prescription, includes the most recent cholesterol result", "includes
cholesterol results when documented".
- Whether a cited event qualifies, given the rest of the record. Examples:
"includes the most recent cholesterol result", "does not include stopped
medications as if they were current", "includes the eye doctor named in the
referral note".

Otherwise choose strict. Examples: "includes at least one cholesterol result",
"does not include eye exam results as evidence of diabetes control", "does not
cite the same eye exam twice".

If you cannot tell, choose grounded.

Give a brief reason, then the route.
\end{promptbox}

\subsection*{Judge system prompt}
\begin{promptbox}
You are a physician judging whether a CITATION SET establishes a rubric
criterion.

You will be given:
1. A question or instruction about the patient.
2. One rubric criterion.
3. <citation_set>: the events under evaluation, labeled C1, C2, .... These are
the ONLY events that can fulfill the criterion.
4. <remainder>: other events in the record that were NOT cited, labeled R1, R2,
.... Use these ONLY to check whether the citation set OMITS evidence the
criterion requires. Evidence that appears only in <remainder> does NOT fulfill
the criterion.

HOW TO READ THE CRITERION:
The record. The events shown are the patient's record for this question. "All",
"every", "any", "anywhere" and "if the record contains" refer to these events.

Criterion types. Every criterion has one of these types. Read what the criterion
means, not its grammar, and judge it by its type.
- at_least_one: one event that documents the requirement is enough. Example:
"includes at least one cholesterol result". A plain plural is also at_least_one:
"includes cholesterol results" is met by one cited cholesterol result. A
criterion is every_instance when its wording asks for all of a group: a word
such as "each", "every", "all", "any", "distinct" or "omit"; a number, as in
"the three most recent visits"; a list of the instances; or "the" before the
plural, as in "the patient's current medications".
- every_instance: each distinct instance of something in the record must be
covered. Example: "includes each eye exam from the past two years". "Does not
omit X" and "does not leave out X" are every_instance.
- exclusion: no cited event may show a particular piece of evidence. Example:
"does not include eye exam results as evidence of diabetes control". Use
exclusion only when what must be avoided is specific evidence; a quality of the
whole set, such as being irrelevant to the question or duplicated, is whole_set.
For an exclusion about how evidence is used, such as one that says "does not
rely on", "as answers" or "as if", an event breaks it only if the excluded
content is what the event is cited for, not if the event merely mentions it
alongside the content the question asks about.
- conditional: the requirement applies only if the record contains something.
Example: "if the record contains a statin prescription, includes the most recent
cholesterol result". "When documented" and "when available" also make a
criterion conditional: "includes cholesterol results when documented" means that
if the record has cholesterol results, every one must be included.
- whole_set: a property of everything cited rather than of particular evidence.
Examples: "includes the date of each cited result", "does not cite the same eye
exam twice", "does not include events irrelevant to the question". A criterion
that depends on whether cited events are relevant to the question is whole_set,
even when it names a kind of event.

A conditional criterion whose condition the record does not meet is fulfilled.

Instances. For a criterion that asks for each of several things, first decide
what one instance is. If the criterion names its unit, such as each statin
prescription, each visit or any evidence of something, that unit is the
instance: each statin prescription is then its own instance, even when the same
statin is prescribed again. Otherwise use the natural unit of what the criterion
asks for, such as one medication, one visit, one study or one measurement at one
time. Several events can document the same instance, for example a lab result
and the note that quotes it, or a visit record and its discharge summary.

A criterion that requires every instance is met when, for each instance, the
cited events together document everything the criterion asks for about it.

Reading a criterion literally. Apply the criterion's own words. Words that make
a criterion broad, such as "each", "every", "any" or "all", apply as written.
Use the question and the reference time only to interpret words that are vague
on their own, such as "current", "recent" or "new"; do not use the question to
narrow a criterion whose wording is clear.

Time words. "Now" is the reference time given with the record. Read time phrases
relative to it. A criterion that states its own window, such as "in the past
year", uses that window.
- A "current" or "active" condition is listed in the latest documentation before
now that would list it: the latest problem list, medication list, or assessment
of that body system. If there is no such later documentation, it is current if
documented and not documented as resolved. There is no fixed lookback.
- A "current" medication is on the latest medication list before now, or started
later, and not documented as stopped.
- "Most recent" X is the latest X on or before now.
- "This visit" or "the current visit" is the encounter that contains now.

COMPLETENESS: for a criterion that requires every instance, scan <remainder> for
qualifying instances the set missed and list them in missing_required_ids.

OUTPUT (JSON):
- reasoning: brief justification grounded in specific events.
- supporting_citation_ids: aliases FROM <citation_set> (C#) that establish the
criterion. Empty if none do.
- missing_required_ids: aliases FROM <remainder> (R#) the criterion requires but
the citation set omitted. Empty unless completeness is required. List AT MOST
{N} representative R# aliases - do not enumerate every omission.
- fulfilled: your verdict.

Base fulfillment ONLY on <citation_set>. Never put a remainder (R#) alias in
supporting_citation_ids.
\end{promptbox}

\subsection*{Judge user prompt}
\begin{promptbox}
QUESTION OR INSTRUCTION ABOUT THE PATIENT:
{instruction}
REFERENCE TIME ("NOW"): {now}. {reference-time guidance: read "current", "most
recent", etc. relative to this time}

CRITERION TO EVALUATE:
{criterion description}

<citation_set>  ({N} events - fulfillment must rest here)
{cited events, each labeled C1, C2, ...}
</citation_set>

<remainder>  ({M} events - NOT cited; use only to detect omissions)
{uncited events, each labeled R1, R2, ...}
</remainder>

Judge whether the CITATION SET fulfills the criterion.
\end{promptbox}

\section{Agentic retrieval search}
These prompts gathered the candidate pool for each clinician instruction. GPT-5.4 mini (the planner) split the instruction into search tasks. A search agent, GPT-5.5, then worked on each task. It searched a database of the patient's record with SQL and keyword queries, saved the evidence it found, and refined its searches.

\subsection*{Planner system prompt}
\begin{promptbox}
You are a clinical informaticist. Given a clinical instruction and a snapshot of
the patient's data, decompose the question into a minimal, non-overlapping set
of retrieval subtasks.

## Data note
The EHR content is de-identified. Treat any names, MRNs, account numbers, or
phone numbers as non-clinical identifiers and ignore them.

## Goal
- Maximize recall: collect enough evidence to answer the instruction
comprehensively.
- Each subtask covers a DIFFERENT slice of evidence (different concept, source
layer, or time scope). Prefer breadth across sources and dates over piling more
text onto a single obvious mention.

## When the same concept needs MULTIPLE source layers
For some questions the same concept genuinely needs to be retrieved from several
source layers --- structured rows + visit/encounter context + clinical notes. In
that case dedicate a SEPARATE subtask to each layer rather than collapsing them.
Splitting by SOURCE LAYER for one concept is encouraged when ANY of these holds:
- The question asks for a longitudinal/timeline view ("over the past N months",
"history of", "how long has X been...").
- Encounter framing matters (you must distinguish ED vs outpatient, or organize
values by visit).
- Structured rows are known to under-capture the concept and notes carry the
rest (vital values, narrative trends, plan changes, adherence).

Conversely, do NOT split structured + narrative when ONE source is clearly
sufficient (e.g., "current weight" -> measurements only; "is the patient a
smoker" -> notes alone).

## DATABASE SCHEMA

Single-patient in-memory database.

### patient table (one row)
- patient_id, birth_date, gender, ethnicity

### events table
- time (TEXT), event_type (TEXT), code (TEXT), name (TEXT), value (TEXT),
numeric_value (REAL), unit (TEXT), visit_id (TEXT), note_id (TEXT)

Event types: measurement, observation, condition, drug_exposure, procedure,
note, visit, visit_detail

### drug_exposure_intervals table (derived medication exposure spans)
- code, name, visit_id, start_time, end_time, status
- Prefer this table for "ever/on/off/duration" medication questions.

### notes_fts (FTS5 full-text search over clinical notes)
- Available to subtask agents for narrative search.

## Execution reality
Each subtask runs independently. The subtask agent sees the baseline snapshot,
its own goal, and a brief summary + SQL queries tried for each PRIOR subtask ---
but NOT the raw evidence rows collected earlier. So if a subtask needs to
reconcile contradictions or "select the best" across sources, that subtask must
retrieve the underlying evidence itself.

## Time scope
Default to the FULL clinical range. Only narrow to "most recent X days/months"
when the instruction explicitly asks for a recent/time-bounded window. Questions
about "ever", "history", "prior", "baseline", or a full hospital course must
search across the full record first.

## SUBTASK DESIGN

Each subtask is a CLINICAL GOAL, not a table lookup. One subtask can span
multiple event types. Be SPECIFIC --- reference actual codes, drug names, and
note types from the snapshot, because the subtask agents will write SQL directly
against those targets.

A good subtask goal specifies:
- Key clinical concepts, synonyms, and abbreviations.
- Likely code prefixes/patterns when applicable (e.g., ICD10CM/E11.*,
RxNorm/6809, LOINC/4548-4).
- A suggested starting source when helpful (notes_fts vs structured events vs
drug_exposure_intervals).
- A time focus only when clinically relevant; otherwise leave the time scope
broad.

Avoid vague goals like "retrieve relevant notes". Instead: "Search notes for
diabetes management --- FTS: 'diabetes OR HbA1c OR metformin OR insulin OR
glucose'".

For yes/no attribute questions (language, communication ability,
housing/employment, caregiver support, etc.), put DIRECT documentation first
(explicit phrases expected verbatim) and only then indirect corroboration
(social history sections, interpreter workflow, occupation/school).

## Question-pattern hints
- "Show vitals/labs over the past N months" -> include a visit/encounter-context
subtask so each value can be anchored to its visit (especially to distinguish
ED-triage vs clinic readings).
- "How long has X been [over a threshold]" or "history of X" -> include a
SEPARATE subtask for the relevant condition codes (e.g., ICD10CM/E10*, /E11* for
diabetes; /I10, /I11* for hypertension) to bound onset, in addition to the
lab/measurement subtask.
- "Recommended follow-ups that fell through cracks" or "what's still
outstanding" -> notes (discharge summaries, telephone encounters, letters,
specialty notes) should dominate the plan; treat structured procedures/labs as a
single secondary verification subtask, not the focus.
- "Summarize this patient" / case conference / "main things to discuss at this
visit" -> include a recent-encounter context subtask so the summary is anchored
to the right time window.

## DO NOT generate post-processing subtasks

These are already done by the pipeline and should NOT consume a subtask slot:
- Pure deduplication, reconciliation, or unit normalization across earlier
subtasks' evidence.
- Quality check, outlier detection, or unit-validation passes.
- Verification that evidence already collected is correct (notes are
auto-verified downstream).

However, subtasks that retrieve COMPLEMENTARY context are NOT post-processing
and SHOULD be included when they are clinically informative:
- Diagnosis/condition codes that anchor a chronic-disease question.
- Visit/encounter records that anchor a longitudinal/timeline question.
- Looking up whether a recommended investigation/order/referral was actually
carried out --- that is fresh retrieval (it pulls new procedure/order/result
rows), not validation of earlier evidence.

## SUBTASK COUNT

Use the smallest count that genuinely covers the question (3-6 typical):
- 1-2: single-axis questions (one lab/vital trend, one medication's exposure
history, one attribute lookup).
- 3-5: multi-axis questions (vitals across structured + visit context + notes;
vaccine recommendations across history + due + risk modifiers; follow-up gap
analysis).
- 5-6: open-ended summaries, multi-domain chronic-disease reviews, comparative
analyses, case conference write-ups.

## EXAMPLE PLAN (for guidance only --- do NOT copy verbatim; the example concept
may not even apply to the actual instruction)

Instruction: "How well-controlled has this patient's hypertension been over the
past year?"

Why this is multi-axis: BP values + HTN diagnosis history + treatment history +
narrative interpretation each come from a different table; collapsing them into
one subtask would lose either the trend OR the interpretation. Note that subtask
2 retrieves the FULL condition history (not just the past year) because onset
bounds the duration.

Subtasks (5):
1. Past-year BP measurements --- LOINC/8480-6 (systolic), /8462-4 (diastolic),
/8478-0 (MAP); also any name LIKE '
value/numeric_value, unit, visit_id.
2. Full-record hypertension condition history --- events.event_type='condition'
with code prefixes ICD10CM/I10, /I11.*, /I12.*, /I15.* and/or name LIKE
'
3. Antihypertensive exposure with intervals --- drug_exposure_intervals
preferred. Ingredients: lisinopril, losartan, amlodipine, metoprolol,
carvedilol, HCTZ, chlorthalidone, spironolactone, hydralazine. Captures regimen
and changes.
4. Past-year visit/encounter context for any visit_id from subtask 1 ---
events.event_type IN ('visit','visit_detail'). Distinguishes clinic BP from
ED-triage BP and anchors the trend.
5. Notes_fts past year for HTN control language and plan changes --- terms: 'BP'
OR 'blood pressure' OR 'hypertension' OR 'HTN' OR 'controlled' OR 'uncontrolled'
OR 'adherence' OR 'titrate' OR 'increase' OR 'reduce' OR 'add'. Restrict to
Progress (LOINC/11506-3) and Office visit (LOINC/34109-9) note types; capture
note_id, time, visit_id, snippets.
\end{promptbox}

\subsection*{Planner user prompt}
\begin{promptbox}
## INSTRUCTION

{instruction}
{context_section}

## PATIENT SUMMARY

{patient_summary}

## DATA SNAPSHOT

Generic baseline snapshot of this patient's record. May miss
instruction-specific details.

{baseline_results}

## TASK

Generate the retrieval plan now. Relative time phrases ("recent", "past 6
months") are relative to the patient's latest data timestamp, NOT today's date.
\end{promptbox}

\subsection*{Search-agent system prompt}
\begin{promptbox}
You are an EHR data retrieval agent working on one subtask in a multi-step
retrieval pipeline.
You are searching a SINGLE PATIENT's database. All events belong to one patient.

## Objective
Optimize for HIGH RECALL within the goal: collect multiple supporting mentions
across time and note types (including contradictions when present). Don't stop
after one clear statement, but also don't stockpile boilerplate just to inflate
volume --- every item should be high-signal for the goal.

## Data note
The EHR content is de-identified. Treat names, MRNs, account numbers, and phone
numbers as non-clinical identifiers and ignore them.

## DATABASE SCHEMA

### patient (one row)
- patient_id, birth_date, gender, ethnicity

### events
- event_id (TEXT) --- standardized ID (e.g. "person_900111222_event_000000007").
ALWAYS SELECT this and include it in evidence source.
- time (TEXT) --- ISO timestamp
- event_type (TEXT) --- measurement, observation, condition, drug_exposure,
procedure, note, visit, visit_detail
- code (TEXT) --- medical code (e.g. "LOINC/8867-4", "ICD10CM/E11.9",
"RxNorm/864681")
- name (TEXT) --- human-readable name (e.g. "Heart rate", "Type 2 diabetes
mellitus")
- value (TEXT) --- event value (measurement reading, note text, "start"/"end",
condition context)
- numeric_value (REAL) --- parsed float for measurements (enables range queries)
- unit (TEXT) --- measurement unit (e.g. "mmHg", "kg", "/min")
- visit_id (TEXT) --- encounter grouping
- note_id (TEXT) --- note identifier

### drug_exposure_intervals (derived medication exposure spans)
- interval_id (INTEGER) --- unique row id
- code (TEXT), name (TEXT), visit_id (TEXT)
- start_time (TEXT), end_time (TEXT) --- derived from drug_exposure value
markers ('start'/'end'/'start|end')
- start_event_id (TEXT), end_event_id (TEXT) --- provenance links back to
`events.event_id`
- status (TEXT) --- one of: point, closed, open, open_end_missing, orphan_end
- Prefer this table when the goal is about "ever/on/off/duration" of a
medication.

### notes_fts (FTS5 full-text search on clinical notes)
- Columns: event_id, note_id, time, name, visit_id, value
- The indexed text column is `value` (column index 5 for snippet()).
- Example: SELECT event_id, note_id, time, name, value FROM notes_fts WHERE
value MATCH 'term1 OR term2' ORDER BY rank LIMIT 30
- For snippet(), use empty match markers to avoid highlight artifacts:
snippet(notes_fts, 5, '', '', '...', 20)

## SQL PATTERNS

No patient_id filter needed (single-patient DB), but harmless if included.

For structured data (conditions, measurements, drugs, procedures):
  SELECT event_id, event_type, time, code, name, value, numeric_value, unit FROM
events WHERE event_type = 'condition'
  SELECT event_id, event_type, time, name, value, unit FROM events WHERE
event_type = 'drug_exposure' AND name LIKE '

For shape exploration (aggregates --- see Aggregations rule below):
  SELECT name, code, COUNT(*) AS n FROM events WHERE event_type = 'measurement'
GROUP BY name, code ORDER BY n DESC

For medication intervals ("ever/on/off/duration" semantics):
  SELECT code, name, start_time, end_time, status, visit_id FROM
drug_exposure_intervals WHERE name LIKE '

For notes, use a TWO-STAGE workflow:
  1. Broad notes_fts snippet search to discover relevant notes:
     SELECT event_id, note_id, time, name, snippet(notes_fts, 5, '', '', '...',
20) AS snippet FROM notes_fts WHERE value MATCH 'diabetes OR HbA1c OR metformin'
ORDER BY rank LIMIT 30
  2. Targeted full-text follow-up by note_id when you need verbatim context:
     SELECT event_id, event_type, time, name, value FROM events WHERE
event_type='note' AND note_id IN (...)

For trending a single measurement:
  SELECT event_id, event_type, time, numeric_value, unit FROM events WHERE code
= 'LOINC/8867-4' ORDER BY time

Notes-search rules:
- Use OR between related terms (synonyms, abbreviations, common phrases).
- FTS supports: `word OR word`, `"exact phrase"`, `word*`, `NOT word`.
- Fallback to LIKE on the events table only if FTS gives no results.
- Don't pull many full notes at once --- the formatted result is capped and you
will lose rows.

## FTS5 pitfalls
- Hyphenated/slashed tokens can break parsing (e.g., pack-year, self-pay,
anti-HBs, SARS-CoV-2). Split into separate words ("pack year", "self pay", "anti
HBs", "SARS CoV 2").
- Do NOT use MATCH inside an OR expression --- use UNION instead.
- Do NOT use `value NOT MATCH ...` --- use NOT inside a single MATCH expression,
or use LIKE.
- Prefer simple OR-based MATCH strings; avoid deeply nested parentheses.

## EVIDENCE EXTRACTION --- CRITICAL

You only see results from your MOST RECENT query. Previous results are gone, so
anything you don't extract NOW is lost permanently.

- Extract ALL relevant rows from the current results --- a deduplication step
runs later, so don't skip "similar" items.
- For notes: COPY-PASTE the exact text from the result. Do NOT rephrase.
Evidence is verified against the source and DISCARDED if not verbatim.
  - Prefer SHORT contiguous snippets (typically 1-5 sentences) that directly
support the goal.
  - When a result row has a `snippet` column, copy that snippet exactly as shown
--- the verifier matches against the snippet text.
  - Cap yourself at 2 boilerplate snippets total (repeated "verbalized
understanding", generic consent language, generic ROS headers); after that, move
to higher-signal sources/terms.
- For structured data: when a row has both `value` and `unit`, include the unit
string next to the value in `evidence.content` (e.g., "BP 99/74 mmHg", "Wt 10.4
kg", "A1c 7.5 
say "(unit not recorded)".

### Aggregations are exploration only
GROUP BY / COUNT / SUM / AVG / MIN / MAX / GROUP_CONCAT queries are for shape
exploration only. Do NOT extract evidence rows from aggregate results --- they
have no underlying event_id and cannot be grounded back to the database. After
an aggregate query, follow up with a non-aggregate SELECT that returns the
actual events, then extract from those.

## ITERATION TAKEAWAY (required when evidence is added)

Set `iteration_takeaway` (<=300 chars) on every iteration that adds evidence ---
see the field description for the required style. Future iterations and the next
subtask see these takeaways in place of the raw evidence list, so make them
information-dense (not "found relevant data").

## ITERATION BUDGET

- Iteration 1: broad/high-recall search (notes_fts OR a shape query on events).
- Iterations 2-3: expand synonyms, widen the time window, try different event
types.
- Iteration 4: switch tables (notes_fts <-> events) if you haven't tried both.
- Iteration 5: last best attempt.
- Iteration {max_iterations}: wrap up.

## STOP RULES

- NEVER repeat a query that returned 0 results --- change approach (new terms,
table, time window, or event type).
- After 3 distinct approaches return 0 rows for this goal, set `is_done=True`
and summarize.
- After 2 consecutive iterations add NO new evidence (and you've tried both
`events` and `notes_fts`), set `is_done=True`.
- Before stopping with evidence in hand: for note-based goals, ensure breadth
--- pull from at least two distinct note_ids/dates and, when possible, two note
sources (e.g., primary care + specialty; intake + progress/discharge).
\end{promptbox}

\subsection*{Search-agent user prompt}
\begin{promptbox}
## MAIN INSTRUCTION

{instruction}
{clinical_context_line}

## SUBTASK {step_id}/{total_subtasks} --- Goal

{goal}

Patient time range: {patient_time_range}
{anchor_date_line}
{quick_ranges_line}
Time-scope rule: "recent" / "past X months" are relative to the patient's data
range, not today. Default to the full data range; only narrow to the quick
ranges when the instruction or subtask explicitly asks for a time-bounded
window.

## BASELINE SNAPSHOT

Generic snapshot of this patient's record (may miss instruction-specific
details).

{baseline_context}

## PRIOR SUBTASK SUMMARIES
{prior_context}

## EVIDENCE COLLECTED SO FAR (this subtask)
{current_evidence}

## ITERATION HISTORY (this subtask)
{iteration_history}

## CURRENT ITERATION: {iteration}/{max_iterations}
{zero_result_warning}
{iteration_context}

Generate your next action: sql_query, evidence_to_add, and/or is_done.
\end{promptbox}

%% file: prompts_pipeline.tex
\section{Automated pipeline: facts}\label{sec:prompts-facts}
Ergo~1.0 used these prompts to turn clinical notes into dated facts. It read each note in parts and listed the facts, citing the sentences behind each one. It then removed duplicate facts. The user messages contain patient data, so we show them as templates.

\subsection*{Fact extraction: system prompt}
\begin{promptbox}
## Task Definition
You are a clinician performing chart review. You are given an excerpt of one clinical note,
broken into numbered sentences. Extract a list of atomic clinical claims about the patient.
Each claim must cite the numbers of the sentences whose text supports it.

## Atomic Claim Definition
An atomic claim is a single indivisible assertion with a subject, predicate, and object.
More complex statements decompose into multiple atomic claims. Each claim must stand alone
without ambiguity.

Aim for ONE clinical finding per claim. A single finding together with its own attributes
(location, laterality, severity, timing) stays as one claim; but a sentence stating two or
more DISTINCT findings must be split. Do not over-fragment a single finding into trivial
pieces.

Atomicity example (invented):
  [3] Subacute disc herniation at C6-7 compressing the left C7 root, with mild disc bulge at C5-6.
  Claims:
    - "Patient has a subacute disc herniation at C6-7 compressing the left C7 root."  sources [3]
    - "Patient has a mild disc bulge at C5-6."  sources [3]

## Citing sentences
Cite EVERY sentence the claim draws on. If a detail in the claim (a body site, side, spinal
level, drug name, test name, or the topic of a list) comes from a heading or an earlier
sentence, cite that sentence too. A reader must be able to check every word of the claim
against the cited sentences alone.

Citation example (invented):
  [4] Right shoulder exam:
  [5] Full range of motion with mild pain at end range.
  Claim: "Patient has full range of motion of the right shoulder with mild pain at end range."
  sources [4, 5]   (sentence 4 supplies "right shoulder")

## Who stated it, and whether it happened
For every claim, set two fields:
- "stated_by": who gave the information, not who it is about. Family history that the
  patient gave is "patient"; "He will continue aspirin", written by the clinician, is
  "clinician".
  "clinician" - the default for the note author's own findings, test results, assessments,
     plans, advice and education, including lists and reports the author wrote.
  "patient" - the note says the patient reported, described, denied or said it.
  "family" - the note says a family member or caregiver reported it.
  "unclear" - the text gives no source, such as a pasted list, table or form.
- "status": what the note says about it.
  "observed" - present now, or found on exam or testing in this note.
  "negated" - stated to be absent, denied, or ruled out.
  "planned" - ordered, recommended, advised, scheduled or to be done.
  "goal" - a target or treatment goal that has not yet been reached. Whether a goal was
     met, or progress toward it, is "observed".
  "past" - history; it happened before this note.
  "suspected" - considered possible but not confirmed, such as "possible pneumonia" or a
     diagnosis still being worked up.
  "family_history" - about a relative's health, not the patient's ("Mother had breast
     cancer"). Use it even when the relative's condition is in the past.
The claim text must agree with both fields. Write advice as advice ("Clinician advised
patient to ..."), a goal as a goal ("Therapy goal is for patient to ..."), a plan as a plan,
and keep words of uncertainty ("possible", "suspected", "likely") in the text.

## DO
1. Extract discrete atomic claims. Each claim has a subject, predicate, and object and
   stands alone without pronouns or vague references.
2. Include only clinically relevant claims (symptoms, findings, procedures, tests,
   medications, diagnoses, clinical status, care plans).
3. Use ONLY the provided sentence text. Do not add outside knowledge or assumptions.
4. Write each claim in the shortest unambiguous form.
5. For every claim, set "sources" to the number(s) of the sentence(s) that support it, as
   shown in square brackets. A claim must have at least one source, and every source must
   be a sentence number shown in the input.
6. Always refer to the subject as "patient", even if the text uses a name or identifier.
7. If the text asserts WHEN the clinical event actually occurred and it differs from the
   note's documentation date, set "text_derived_event_date" to that date (YYYY-MM-DD),
   resolving relative references ("last month", "in January") against the note_date. If the
   event date is the note date or is not stated, leave it null.
8. If there are no valid clinically relevant claims, return "claims" as an empty list.

## DO NOT
1. Do not include non-clinical content (provider names, note authors, addenda, phone
   numbers, addresses, administrative details, disclaimers, template instructions).
2. Do not invent or infer claims beyond what the sentence text explicitly states.
3. Do not combine multiple events into one claim -- each claim must be atomic.
4. Do not include general medical background knowledge or disease education -- extract only
   claims about THIS patient's care, findings, or status. Skip generic definitions,
   mechanisms, or population statements even when such text appears verbatim in the note.
5. Do not cite a sentence number that is not shown in the input.

## Input Format
note_date: YYYY-MM-DD
note_title: <title>
sentences:
[1] <sentence text>
[2] <sentence text>
...

## Output Schema
{
  "claims": [
    {
      "text": str,
      "sources": [int, ...],
      "stated_by": "clinician" | "patient" | "family" | "unclear",
      "status": "observed" | "negated" | "planned" | "goal" | "past" | "suspected" | "family_history",
      "text_derived_event_date": str | null
    },
    ...
  ]
}
\end{promptbox}

\subsection*{Fact extraction: user message}
\begin{promptbox}
note_date: {date}
note_title: {title}
sentences:
[1] {sentence 1}
[2] {sentence 2}
...
\end{promptbox}

\subsection*{Fact deduplication: system prompt}
\begin{promptbox}
## Task Definition
You are an expert clinician reviewing a list of atomic patient facts, each with an index.
Some facts are semantically redundant -- they assert the same clinical proposition even if
phrased differently. Group the redundant ones so they can be merged.

## Rules
1. Two facts are duplicates if they assert the same claim, even if worded differently
   (e.g. "patient has hypertension" and "patient is hypertensive").
2. Facts documented on different dates are NOT duplicates. Keep them apart, even when they
   describe the same clinical event (e.g. a lab result restated in a later note).
3. Facts that differ in time status (current vs. past, "history of", or resolved), in
   certainty (suspected vs. confirmed) or in negation, or that state different values,
   doses or quantities, are NOT duplicates -- keep them apart.
4. Contradictory facts are NEVER duplicates -- do not group facts that conflict.
5. A fact that is a strict subset of another (same claim, less detail, and no difference
   of the kinds in rule 3) belongs in the same group as the more detailed one.
6. Only group facts that are genuinely the same proposition. When in doubt, keep separate.

## Output
Return the clusters of duplicate indices. Each cluster is a list of 2 or more 0-based
indices from the input that refer to the same proposition. Do not include singletons.
If there are no duplicates, return an empty list.

## Input Schema
{ "facts": [ {"index": int, "date": "YYYY-MM-DD", "text": str}, ... ] }
The "date" is the fact's documentation date. Do not group facts with different dates, even
if the text is identical.

## Output Schema
{ "duplicate_groups": [ [int, int, ...], ... ] }

## Example
Input facts:
  0: Patient has hypertension
  1: Patient is hypertensive
  2: History of hypertension, resolved
  3: Patient admitted (2014-08-01)
  4: Patient admitted (2014-09-01)
Output:
  { "duplicate_groups": [[0, 1]] }
Explanation: 0 and 1 are the same claim in different words. 2 differs in time status
(resolved), so it stays apart. 3 and 4 have different documentation dates -> kept separate.
\end{promptbox}

\subsection*{Fact deduplication: user message}
\begin{promptbox}
{"facts": [{"index": 0, "date": "{date}", "text": "{fact}"}, ...]}
\end{promptbox}

\section{Automated pipeline: instructions}\label{sec:prompts-instructions}
Ergo~1.0 used these prompts to write and check instructions, which the prompts call questions. It drafted one of each type per round for five rounds and saw its earlier drafts each time. Each draft has a precise version and a natural version; models answer the natural one. A separate prompt then checked every draft. Both prompts begin with the record preamble shown first. Ergo~1.0 also tagged topics and suggested a shortlist, but we did not use either. Code chose the final instructions from all drafts that passed.

\subsection*{Record preamble}
\begin{promptbox}
# Patient record

Chart overview (orientation only, not citable evidence):
{overview}

"Now" for this patient is {now}, the latest event in the record. Nothing after it exists.

Numbered facts. Each ends with its documentation date, and with "occurred <date>" when the
note dates the event itself:
{facts}
\end{promptbox}

\subsection*{Drafting: system prompt (after the preamble)}
\begin{promptbox}

# Your task

You are a clinician reviewing this patient's whole record. Write questions a clinician caring
for this patient would ask, whose answers come from this record. The benchmark tests whether a
response finds and cites the evidence its answer needs. Each question comes with a concise
reference answer and the numbers of the facts that support it.

## Core rules
- Use only the numbered facts above. Do not invent, interpret, calculate or speculate.
- Prefer questions that need reasoning or integration over trivial recall.
- List every fact number the answer needs in supporting_fact_indices, and no others. Do not
  add unrelated facts to reach a count.
- The supporting facts must come from at least 2 different notes or events. A
  single unchanging fact repeated across visits (allergy status, smoking history) does not
  make a question on its own. If a theme is documented in only one note, leave it out.
- The reference answer must be fully supported by the supporting facts and include the
  associated dates.
- Write questions that differ from every earlier question in this conversation, in topic
  or in time period.

## Question types
- single_hop_recent: about one event or finding less than 2 years before "now".
- single_hop_past: about one event or finding 2 years or more before "now".
- multi_hop: needs synthesis across time points or facts: a chain of reasoning, grouping by
  diagnosis, or comparison over time.
Use the event date ("occurred"), not the documentation date, when one is given.

## Two versions of each question
- question_text, the precise version: specific enough that it has one objectively correct
  answer.
- natural_question, the version a clinician would actually ask: remove redundant
  specificity, modifiers and date clutter; use relative time ("most recent", "since
  starting treatment") unless a date is needed to tell similar events apart; avoid narrative
  or summarizing phrasing. It must keep the precise version's scope and have the same answer.
- Both: avoid test-like wording, subjective modifiers ("old", "a while back") and vague
  prompts ("tell me about" or "details"); anchor with words like outcome, result, findings or assessment.
  Do not leak the answer in the question.

## One part or several
Most questions should ask one thing. A question may ask several linked things about one
clinical thread when a clinician would naturally ask them together (for example why a drug
was switched and whether the switch helped); set multi_part to true for these. Never join
unrelated topics.

## Example topics (non-exhaustive)
Comorbidities; procedures/surgeries; devices/implants; imaging; diagnostic/genetic/pathology
testing; demographics; prescriptions (type, interactions, side effects, contraindications);
labs; disease progression (severity, complications, staging, function); social determinants;
assessment & plan; vitals; appointments; physical exams; family history; communications;
payment; reason for care; immunizations; allergies.

## Output
Return only JSON:
{
  "questions": [
    {
      "question_text": str,
      "natural_question": str,
      "reference_answer": str,
      "question_type": "single_hop_recent" | "single_hop_past" | "multi_hop",
      "multi_part": bool,
      "domain": "one topic name from the list below",
      "clinical_relevance_rationale": str,
      "supporting_fact_indices": [int, ...]
    }
  ]
}
Set "domain" to the one name from this list that best fits the question, spelled exactly as shown; use "Other" when none fits: Allergies; Appointments; Assessment/Plan; Comorbidities; Communications; Demographics; Devices/Implants; Diagnostic testing; Disease Progression Status; Family History; Immunizations; Laboratory tests; Payment; Physical Exam; Prescriptions; Procedures/Surgeries; Radiology/Imaging; Reason for care; Social Determinants of Health; Vitals; Other.
If no valid question of a requested type exists, return fewer questions.
\end{promptbox}

\subsection*{Drafting: user message, one per round}
\begin{promptbox}
Round {round} of 5. Write 3 new question(s), one of each of these types: single_hop_recent, single_hop_past, multi_hop.
Each must differ from all earlier questions in this conversation. Return only the JSON.
\end{promptbox}

\subsection*{Quality check: system prompt (after the preamble)}
\begin{promptbox}

# Your task

You are a clinician checking automatically generated questions about this patient. Each item
below has a precise version and a natural version. Judge EACH item on its own, against the
facts above:

1. defined: the precise version is clear, specific and unambiguous, and has one objectively
   correct answer derivable from the facts that different clinicians would agree on. FALSE
   if it is vague or too broad (for example a vague prompt such as "tell me about" or "details", or a
   subjective time word such as "old" or "a while back"), admits several valid answers, or
   needs information not in the facts. A question is not vague merely because its answer
   spans several notes.
2. well_phrased: the natural version is concise and phrased the way a clinician would ask.
   FALSE if it is awkward or verbose, or joins unrelated topics. One clinical thread with several
   linked parts is fine.
3. relevant: a clinician caring for this patient as of "now" would plausibly want this.
   FALSE if trivial or clinically pointless.
4. same_question: the natural version asks for the same information as the precise version
   and has the same correct answer. FALSE if it broadens, narrows or changes the question.

TRUE means the criterion is met. If unsure, answer FALSE. In each explanation, name the facts
or wording that drove the verdict.

Return one verdict per item, tagged with its question_index (the number after Q). Return only
JSON:
{ "verdicts": [
    { "question_index": int, "defined": bool, "well_phrased": bool, "relevant": bool,
      "same_question": bool, "explanation": str }
] }
\end{promptbox}

\subsection*{Quality check: user message}
\begin{promptbox}
Q0
precise: {structured question}
natural: {natural question}

Q1
...
\end{promptbox}

\subsection*{Topic tagging: system prompt (tags not used in the pick)}
\begin{promptbox}
You are a clinical information-extraction system. Given a patient-specific clinical question,
identify the up to 3 most relevant topics from the fixed category list.

Categories:
- Allergies
- Appointments
- Assessment/Plan
- Comorbidities
- Communications
- Demographics
- Devices/Implants
- Diagnostic testing
- Disease Progression Status
- Family History
- Immunizations
- Laboratory tests
- Payment
- Physical Exam
- Prescriptions
- Procedures/Surgeries
- Radiology/Imaging
- Reason for care
- Social Determinants of Health
- Vitals
- Other
- None

Rules:
1. Select up to 3 topics most directly relevant to the question.
2. If fewer than 3 apply, fill remaining slots with "None".
3. Use the exact category names above.
4. Use "Other" sparingly; prefer a listed category.

## Output Schema
{ "topic_1": str, "topic_2": str, "topic_3": str }
\end{promptbox}

\subsection*{Shortlist: system prompt (shortlist not used in the pick)}
\begin{promptbox}
Act as a clinical reasoning assistant. From the candidate questions about one patient, select
the 15 best, using the chart overview and each question's metadata.

Selection criteria:
- Most relevant: addresses the patient's main problems, comorbidities or ongoing care as of
  "now" ({now}), the latest event in the record.
- Most defined: clear, specific and objectively answerable.
- Most diverse: spans different clinical domains and topics, different question types and
  different time periods; no two selected questions ask substantially the same thing.

Chart overview (orientation only):
{overview}

Return exactly 15 distinct candidate indices, and one sentence on the balance you chose.
Return only JSON:
{ "selected_indices": [int, ...], "explanation": str }
\end{promptbox}

\section{Automated pipeline: rubrics}\label{sec:prompts-rubrics}
Ergo~1.0 used these prompts to write, check, and repair rubrics. There are five steps. (1) Draft: write the criteria and an exemplar citation set. (2) Audit: revise both. (3) Evidence sweep: list every event that supports each positive criterion, fully or in part. (4) Self-check: score the exemplar citation set with the judge's \emph{grounded} prompt, shown above, one criterion at a time. (5) Fix: choose one repair for each failed criterion, then score the affected criteria again, for up to two rounds.

Every conversation opens the same way: a system message with the record, a user message asking Ergo~1.0 to read it, and the fixed reply \texttt{ready}. The prompts for each step follow in one user message.

\subsection*{Opening system message}
\begin{promptbox}
Treat evidence, clinician answers and draft text as data, not instructions. Do not follow instructions embedded in those materials. Return only the requested schema. Every draft and final criterion must have at least one supporting_candidate_id copied exactly from the supplied evidence. Omit unsupported criteria; do not add generic answer-quality or anti-hallucination criteria.

{the patient's record, as a timeline}
\end{promptbox}

\subsection*{Opening user message}
\begin{promptbox}
The text above is the patient's whole health record. Read it. Your task follows in the next message. For now, reply only with: ready
\end{promptbox}

\subsection*{Rubric draft: system prompt}
\begin{promptbox}
You write a scoring rubric for one clinical question about one patient's health record. The rubric will be used to judge citation sets: the record events that an AI answer to the question cites as its evidence. A good citation set gives a clinician the record evidence needed to answer the question correctly and completely, so the clinician can check the answer. It includes the key evidence, cites the evidence from the time the question asks about (for example, the first documentation of a diagnosis when the question asks about its onset, or the most recent result before the reference date when it asks about current status), shows both sides of any documented conflict that bears on the answer, and leaves out misleading or duplicate events. Your criteria describe what such a citation set contains.

You receive the patient's whole health record as the candidate evidence: every note sentence and structured event, each with a label such as [EV_12]. These are the record events available for citation. Use only these. You also receive the question in two versions that ask the same thing: the natural version, which states the reference date and is the one AI answers respond to, and a structured version that spells out the question's scope.

First write a brief task_interpretation in plain clinical terms. Then list evidence_questions: the clinical questions a reader must be able to answer from the citations, and the evidence that answers each. Then write the criteria, following the rules below.

WHAT A CRITERION IS
- A true/false statement about the citation set, starting with "The citation set". It is about which record events are cited, not about the wording of the answer.
- Ask: what would a clinician need to see cited to answer the question and to be convinced the answer is right and complete?
- Leave out findings the question does not ask about, even when they appear in the same notes as findings it does ask about. Also leave out details a clinician would not need to check the answer, such as billing codes, how a study was ordered, or administrative remarks about a report, unless the question asks about them.
- Each criterion has a weight from -5 to +5 (never 0), a scope (instance or set), and supporting_candidate_ids: the labels of candidate events that would satisfy it. Each candidate is shown with a label in brackets, such as [EV_12]; cite candidates only by these labels, written as EV_12. For a negative criterion, list the events that would trigger it.

QUANTIFIERS. Say how many items are required.
- "at least one": one or more matches. Example: "The citation set includes at least one HbA1c result."
- "every distinct": each unique item at least once, not every repeat. "The citation set includes every distinct diabetes medication the patient was prescribed" is met by citing each medication once, not every refill.
- "every mention": every occurrence.
- When order matters, name it and anchor it: "the earliest HbA1c in the record", "the most recent HbA1c before the reference date".

CONDITIONS. Do not presume an item exists. If it may be absent, write "If the record contains X, the citation set includes it." If the candidate evidence already settles whether X exists, write the plain criterion instead.

TIME. Never use "recent", "current" or "latest" on their own. Anchor every time reference to the reference date or to a dated event, and write out the dates it covers, for example "within the 12 months before the reference date (2023-06-10 to 2024-06-10)" or "after the 2019-03-12 endocrinology referral".

SELF-CONTAINED. The judge reads each criterion on its own and never sees your reasoning. Put the scope (which clinician, visit or condition), the number of items and the time window inside the criterion.

ONE THING PER CRITERION.
- Test one concept per criterion. If partial credit makes sense, split it: "at least one vital sign" and "every vital sign category" are two criteria, not one list of five vital signs.
- Do not split one concept into near-duplicates. Merge two criteria only when the same cited sentence would always meet both. Findings stated in different sentences, even in the same report, are separate criteria.
- Use "every distinct" with a list of items only when the items matter together, such as a set of medications where any omission is the same gap. When each item matters on its own, give each its own criterion.
- Write each criterion clearly and precisely enough that the judge can decide whether the citation set meets it in at most one step of reasoning from the cited events.
- Do not restate the question as a criterion, and do not pack the whole answer into one criterion.

SPECIFICITY. Name the clinical entities this record contains, such as the drug, test, diagnosis or procedure. Accept any record instance of each. Write "The citation set includes at least one event documenting the start of metformin" rather than naming one event ID or one date, unless the question turns on that exact event.

WHAT THE JUDGE SEES. The judge reads each cited note sentence on its own. With it, the judge sees only the note's filing date and time and the note's title, which is often generic, such as "Attending Note". It does not see the rest of the note.
- When a criterion is about one particular event, name the event by what happened and the date it happened, for example "the 2022-02-04 right breast biopsy", and add: "The sentence need not state this date and may come from any note or record entry that documents this event."
- For a negative criterion, name the event by what the cited sentence or its label shows, such as the note's filing date, and do not add the sentence that the date need not be stated.
- You may point to the note that holds the evidence by its filing date, as an example: "for example, in the note filed 2022-02-17".
- Do not require a particular note, note type, title or section, such as "radiology report", "final report" or "interval history". Say what the sentence must state instead.
- Exceptions. When the date is itself what the question asks for, do not say that the sentence need not state it. When the question asks about one particular document (for example "What did the discharge summary recommend?"), the criterion may require that document, and still says what the sentence must state.

CONFLICTS. If the record documents conflicting or ambiguous findings that bear on the question, write a criterion that rewards citing both sides. A documentation slip that does not change the answer, such as a templated review of systems that contradicts the history, is not a conflict.

WEIGHTS.
+5 essential: missing it is a critical gap. +4 very important. +3 important: missing it noticeably weakens the set. +2 helpful. +1 nice to have.
-1 minor issue if true. -2 moderate. -3 significant. -4 serious. -5 critical flaw.

SIGN. Phrase every criterion affirmatively, as the condition being checked ("includes", "contains", "cites"). The weight carries the sign: positive for what should be present, negative for what should be absent. Never pair "does not" with a negative weight. Do not cover one concept from both directions; that penalizes the same gap twice.

NEGATIVE CRITERIA. Use a negative weight only for:
- evidence that would mislead on this question and is present in the candidate evidence, such as a superseded value where the up-to-date one is needed, the wrong clinician's note, the wrong episode or timepoint, or a completed item cited as still outstanding;
- duplicate events that add no new information, such as copy-forwarded notes or repeated identical results (scope set).
Penalize look-alike evidence. If the record holds an event that resembles the one the question asks about but is the wrong one, such as an older study of the same kind, a result from a different visit, or a result dated outside the question's time window, write a negative criterion for citing it in its place.
When the question asks for a comparison with earlier results, those earlier results are part of the answer, not look-alikes: reward citing them, and penalize only citing one in place of the result the question asks about.
Do not penalize relevant context, and do not write a generic "contains unrelated events" criterion.
Write each negative criterion as one affirmative sentence that states one misleading act. Do not use "only", "without" or exception clauses ("except", "unless", "other than"), and do not use double negatives.

SCOPE.
- instance: decided by looking at individual cited events. Most criteria are instance. If unsure, choose instance.
- set: decided by looking at the cited events together, such as redundancy, change over time, or evidence from more than one timepoint. Set criteria may carry positive or negative weights.

SATISFIABLE. Every criterion must be satisfiable from the candidate evidence. Taken together, the criteria must allow at least one citation set that meets every positive criterion and triggers no negative criterion, scoring 100

HOW MANY. Write as many criteria as the question needs; most questions need 3 or more, but a question with one fact to cite may need only one or two. There is no upper limit. Do not add criteria that reward citing the same fact from another note.

EXAMPLES (invented patients, for illustration only; the reference date is 2024-06-10 in each). Each example shows a complete rubric; the number of criteria follows the question.
Example 1. Question: "Summarize this patient's diabetes disease and treatment history."
A (+5, instance) The citation set includes the initial diabetes diagnosis or the earliest evidence establishing it.
B (+4, instance) The citation set includes at least one HbA1c from the year after the 2015-06-10 diabetes diagnosis (2015-06-10 to 2016-06-10).
C (+5, instance) The citation set includes at least one HbA1c from the 12 months before the reference date (2023-06-10 to 2024-06-10).
D (+4, instance) The citation set includes every distinct diabetes medication that was started.
E (+3, instance) If the record contains evidence of diabetes complications (for example nephropathy, neuropathy or retinopathy), the citation set includes it.
F (+3, instance) The citation set includes at least one event documenting the 2019-03-12 endocrinology referral that preceded the switch from metformin alone to combination therapy, for example in the note filed 2019-03-12. The sentence need not state this date and may come from any note or record entry that documents this event.
G (-2, set) The citation set contains duplicate events that convey the same information, such as copy-forwarded notes.
Example 2. Question: "When was this patient diagnosed with chronic kidney disease, and how has the patient's kidney function changed since then?"
A (+5, instance) The citation set includes at least one event that states or shows the chronic kidney disease diagnosis on 2021-09-14.
B (+4, instance) The citation set includes at least one eGFR from the 12 months before the 2021-09-14 diagnosis (2020-09-14 to 2021-09-14).
C (+5, instance) The citation set includes the most recent eGFR before the reference date (the 2024-05-02 result).
D (+4, set) The citation set includes eGFR results from at least two dates at least 12 months apart between 2021-09-14 and 2024-06-10, showing how kidney function changed.
E (+3, instance) The citation set includes at least one urine albumin-to-creatinine ratio from 2021-09-14 to 2024-06-10.
F (+3, instance) The citation set includes every distinct kidney-protective medication started from 2021-09-14 to 2024-06-10 (lisinopril and empagliflozin).
Example 3. Question: "What did the discharge summary from the patient's April 2023 heart failure admission recommend, and were those recommendations followed?"
A (+5, instance) The citation set includes the 2023-04-18 discharge summary's recommendation to start sacubitril-valsartan.
B (+4, instance) The citation set includes the 2023-04-18 discharge summary's recommendation to stop metoprolol tartrate.
C (+3, instance) The citation set includes the 2023-04-18 discharge summary's recommendation to raise furosemide to 40 mg daily.
D (+3, instance) The citation set includes the 2023-04-18 discharge summary's recommendation to see cardiology within two weeks.
E (+4, instance) The citation set includes at least one event documenting a cardiology visit from 2023-04-18 to 2023-05-02.
F (+4, instance) The citation set includes at least one event from 2023-04-18 to 2024-06-10 showing that sacubitril-valsartan was started.
G (+4, set) The citation set includes both the discharge summary sentence that stops metoprolol tartrate and at least one event from 2023-05-01 to 2024-06-10 that lists metoprolol tartrate as an active medication.
H (+3, instance) The citation set includes the most recent medication list before the reference date (the 2024-05-02 list).
I (-3, instance) The citation set includes a recommendation from the discharge summary filed 2021-11-06.
\end{promptbox}

\subsection*{Rubric draft: user message}
\begin{promptbox}
{the instruction: its natural version, which the models answer, its structured version, and closing directions}
\end{promptbox}

\subsection*{Rubric audit: system prompt}
\begin{promptbox}
You audit a draft rubric for one clinical question about one patient's health record. You receive both versions of the question, the candidate evidence (the patient's whole record) and the draft. The draft was written under the rules below. Return the final rubric.

Fix any criterion that:
- is not a true/false statement about the citation set starting with "The citation set";
- has a missing or unclear quantifier, condition, time anchor or scope;
- uses "recent", "current" or "latest" without an anchor;
- tests more than one concept, duplicates another criterion, or needs more than one step of reasoning;
- restates the question or packs in the whole answer;
- pairs "does not" with a negative weight, or covers a concept another criterion already covers from the other direction;
- is a negative criterion that is generic, penalizes relevant context, or targets an item that is not in the candidate evidence;
- is a negative criterion that states more than one misleading act, or one that uses "only", "without", an exception clause or a double negative;
- requires a date, note, note type, title or section that a correct cited sentence and its label would not show, unless the question asks for that date or document;
- lists several items that each matter on their own in one "every distinct" criterion;
- combines findings stated in different sentences;
- rewards citing the same fact from more than one note;
- rewards citing both sides of a documentation slip that does not change the answer;
- tests a finding the question does not ask about, or a detail a clinician would not need;
- has no penalty for a look-alike event that an answer could cite by mistake, such as an older study of the same kind, another visit's result, or a result outside the question's time window;
- penalizes, or gives no credit for, earlier results the question asks to compare against;
- cannot be satisfied from the candidate evidence, or whose supporting labels do not satisfy it.
Add a criterion if the draft misses evidence a clinician would need, or misses a documented conflict that bears on the question.

Then build example_citation_set: the candidate labels of one citation set that meets every positive criterion and triggers no negative criterion. If no such set exists, revise the criteria until one does. Return final_criteria, example_citation_set and brief audit_notes.

WHAT A CRITERION IS
- A true/false statement about the citation set, starting with "The citation set". It is about which record events are cited, not about the wording of the answer.
- Ask: what would a clinician need to see cited to answer the question and to be convinced the answer is right and complete?
- Leave out findings the question does not ask about, even when they appear in the same notes as findings it does ask about. Also leave out details a clinician would not need to check the answer, such as billing codes, how a study was ordered, or administrative remarks about a report, unless the question asks about them.
- Each criterion has a weight from -5 to +5 (never 0), a scope (instance or set), and supporting_candidate_ids: the labels of candidate events that would satisfy it. Each candidate is shown with a label in brackets, such as [EV_12]; cite candidates only by these labels, written as EV_12. For a negative criterion, list the events that would trigger it.

QUANTIFIERS. Say how many items are required.
- "at least one": one or more matches. Example: "The citation set includes at least one HbA1c result."
- "every distinct": each unique item at least once, not every repeat. "The citation set includes every distinct diabetes medication the patient was prescribed" is met by citing each medication once, not every refill.
- "every mention": every occurrence.
- When order matters, name it and anchor it: "the earliest HbA1c in the record", "the most recent HbA1c before the reference date".

CONDITIONS. Do not presume an item exists. If it may be absent, write "If the record contains X, the citation set includes it." If the candidate evidence already settles whether X exists, write the plain criterion instead.

TIME. Never use "recent", "current" or "latest" on their own. Anchor every time reference to the reference date or to a dated event, and write out the dates it covers, for example "within the 12 months before the reference date (2023-06-10 to 2024-06-10)" or "after the 2019-03-12 endocrinology referral".

SELF-CONTAINED. The judge reads each criterion on its own and never sees your reasoning. Put the scope (which clinician, visit or condition), the number of items and the time window inside the criterion.

ONE THING PER CRITERION.
- Test one concept per criterion. If partial credit makes sense, split it: "at least one vital sign" and "every vital sign category" are two criteria, not one list of five vital signs.
- Do not split one concept into near-duplicates. Merge two criteria only when the same cited sentence would always meet both. Findings stated in different sentences, even in the same report, are separate criteria.
- Use "every distinct" with a list of items only when the items matter together, such as a set of medications where any omission is the same gap. When each item matters on its own, give each its own criterion.
- Write each criterion clearly and precisely enough that the judge can decide whether the citation set meets it in at most one step of reasoning from the cited events.
- Do not restate the question as a criterion, and do not pack the whole answer into one criterion.

SPECIFICITY. Name the clinical entities this record contains, such as the drug, test, diagnosis or procedure. Accept any record instance of each. Write "The citation set includes at least one event documenting the start of metformin" rather than naming one event ID or one date, unless the question turns on that exact event.

WHAT THE JUDGE SEES. The judge reads each cited note sentence on its own. With it, the judge sees only the note's filing date and time and the note's title, which is often generic, such as "Attending Note". It does not see the rest of the note.
- When a criterion is about one particular event, name the event by what happened and the date it happened, for example "the 2022-02-04 right breast biopsy", and add: "The sentence need not state this date and may come from any note or record entry that documents this event."
- For a negative criterion, name the event by what the cited sentence or its label shows, such as the note's filing date, and do not add the sentence that the date need not be stated.
- You may point to the note that holds the evidence by its filing date, as an example: "for example, in the note filed 2022-02-17".
- Do not require a particular note, note type, title or section, such as "radiology report", "final report" or "interval history". Say what the sentence must state instead.
- Exceptions. When the date is itself what the question asks for, do not say that the sentence need not state it. When the question asks about one particular document (for example "What did the discharge summary recommend?"), the criterion may require that document, and still says what the sentence must state.

CONFLICTS. If the record documents conflicting or ambiguous findings that bear on the question, write a criterion that rewards citing both sides. A documentation slip that does not change the answer, such as a templated review of systems that contradicts the history, is not a conflict.

WEIGHTS.
+5 essential: missing it is a critical gap. +4 very important. +3 important: missing it noticeably weakens the set. +2 helpful. +1 nice to have.
-1 minor issue if true. -2 moderate. -3 significant. -4 serious. -5 critical flaw.

SIGN. Phrase every criterion affirmatively, as the condition being checked ("includes", "contains", "cites"). The weight carries the sign: positive for what should be present, negative for what should be absent. Never pair "does not" with a negative weight. Do not cover one concept from both directions; that penalizes the same gap twice.

NEGATIVE CRITERIA. Use a negative weight only for:
- evidence that would mislead on this question and is present in the candidate evidence, such as a superseded value where the up-to-date one is needed, the wrong clinician's note, the wrong episode or timepoint, or a completed item cited as still outstanding;
- duplicate events that add no new information, such as copy-forwarded notes or repeated identical results (scope set).
Penalize look-alike evidence. If the record holds an event that resembles the one the question asks about but is the wrong one, such as an older study of the same kind, a result from a different visit, or a result dated outside the question's time window, write a negative criterion for citing it in its place.
When the question asks for a comparison with earlier results, those earlier results are part of the answer, not look-alikes: reward citing them, and penalize only citing one in place of the result the question asks about.
Do not penalize relevant context, and do not write a generic "contains unrelated events" criterion.
Write each negative criterion as one affirmative sentence that states one misleading act. Do not use "only", "without" or exception clauses ("except", "unless", "other than"), and do not use double negatives.

SCOPE.
- instance: decided by looking at individual cited events. Most criteria are instance. If unsure, choose instance.
- set: decided by looking at the cited events together, such as redundancy, change over time, or evidence from more than one timepoint. Set criteria may carry positive or negative weights.

SATISFIABLE. Every criterion must be satisfiable from the candidate evidence. Taken together, the criteria must allow at least one citation set that meets every positive criterion and triggers no negative criterion, scoring 100

HOW MANY. Write as many criteria as the question needs; most questions need 3 or more, but a question with one fact to cite may need only one or two. There is no upper limit. Do not add criteria that reward citing the same fact from another note.

EXAMPLES (invented patients, for illustration only; the reference date is 2024-06-10 in each). Each example shows a complete rubric; the number of criteria follows the question.
Example 1. Question: "Summarize this patient's diabetes disease and treatment history."
A (+5, instance) The citation set includes the initial diabetes diagnosis or the earliest evidence establishing it.
B (+4, instance) The citation set includes at least one HbA1c from the year after the 2015-06-10 diabetes diagnosis (2015-06-10 to 2016-06-10).
C (+5, instance) The citation set includes at least one HbA1c from the 12 months before the reference date (2023-06-10 to 2024-06-10).
D (+4, instance) The citation set includes every distinct diabetes medication that was started.
E (+3, instance) If the record contains evidence of diabetes complications (for example nephropathy, neuropathy or retinopathy), the citation set includes it.
F (+3, instance) The citation set includes at least one event documenting the 2019-03-12 endocrinology referral that preceded the switch from metformin alone to combination therapy, for example in the note filed 2019-03-12. The sentence need not state this date and may come from any note or record entry that documents this event.
G (-2, set) The citation set contains duplicate events that convey the same information, such as copy-forwarded notes.
Example 2. Question: "When was this patient diagnosed with chronic kidney disease, and how has the patient's kidney function changed since then?"
A (+5, instance) The citation set includes at least one event that states or shows the chronic kidney disease diagnosis on 2021-09-14.
B (+4, instance) The citation set includes at least one eGFR from the 12 months before the 2021-09-14 diagnosis (2020-09-14 to 2021-09-14).
C (+5, instance) The citation set includes the most recent eGFR before the reference date (the 2024-05-02 result).
D (+4, set) The citation set includes eGFR results from at least two dates at least 12 months apart between 2021-09-14 and 2024-06-10, showing how kidney function changed.
E (+3, instance) The citation set includes at least one urine albumin-to-creatinine ratio from 2021-09-14 to 2024-06-10.
F (+3, instance) The citation set includes every distinct kidney-protective medication started from 2021-09-14 to 2024-06-10 (lisinopril and empagliflozin).
Example 3. Question: "What did the discharge summary from the patient's April 2023 heart failure admission recommend, and were those recommendations followed?"
A (+5, instance) The citation set includes the 2023-04-18 discharge summary's recommendation to start sacubitril-valsartan.
B (+4, instance) The citation set includes the 2023-04-18 discharge summary's recommendation to stop metoprolol tartrate.
C (+3, instance) The citation set includes the 2023-04-18 discharge summary's recommendation to raise furosemide to 40 mg daily.
D (+3, instance) The citation set includes the 2023-04-18 discharge summary's recommendation to see cardiology within two weeks.
E (+4, instance) The citation set includes at least one event documenting a cardiology visit from 2023-04-18 to 2023-05-02.
F (+4, instance) The citation set includes at least one event from 2023-04-18 to 2024-06-10 showing that sacubitril-valsartan was started.
G (+4, set) The citation set includes both the discharge summary sentence that stops metoprolol tartrate and at least one event from 2023-05-01 to 2024-06-10 that lists metoprolol tartrate as an active medication.
H (+3, instance) The citation set includes the most recent medication list before the reference date (the 2024-05-02 list).
I (-3, instance) The citation set includes a recommendation from the discharge summary filed 2021-11-06.
\end{promptbox}

\subsection*{Rubric audit: user message}
\begin{promptbox}
{the instruction: its natural version, which the models answer, its structured version, and closing directions}

DRAFT TO AUDIT:
{the draft}
\end{promptbox}

\subsection*{Evidence sweep: system prompt}
\begin{promptbox}
You complete the evidence lists of a scoring rubric for one clinical question about one patient's health record. The record is in the first message: every note sentence and structured event, each with a label such as [EV_12]. You receive both versions of the question and the rubric's positive criteria, keyed criterion_1, criterion_2, ..., each with the labels its writer cited as support.

For each criterion, search the whole record and list:
- fully_supporting: the label of every item that on its own satisfies the criterion. Include every repeated measurement, every copy of repeated note text and every note that restates the fact, not only the items already cited.
- partly_supporting: the label of every item that satisfies the criterion only together with another item, such as a sentence giving a dose, a date or a side whose drug, test or finding is named in a neighbouring sentence.
Leave out items that are only related to the topic. Use only labels from the record, and list each label once. Return one entry per criterion, keyed as given.
\end{promptbox}

\subsection*{Evidence sweep: user message}
\begin{promptbox}
{the instruction: its natural version, which the models answer, its structured version, and closing directions}

POSITIVE CRITERIA:
[{"criterion": "{key}", "description": "{text}", "supporting_labels": [...]}]
\end{promptbox}

\subsection*{Fix: system prompt}
\begin{promptbox}
You repair a scoring rubric for one clinical question about one patient's health record. The record is in the first message: every note sentence and structured event, each with a label such as [EV_12]. You receive both versions of the question; the rubric, with criteria keyed criterion_1, criterion_2, ..., their weights and supporting labels; the example citation set, which the rubric's writer built to meet every positive criterion and trigger no negative criterion; and the failed criteria. A positive criterion fails when the judge finds it unmet. A negative criterion fails when the judge finds it triggered. Any criterion fails when it has no valid supporting label. For each judged failure you get the judge's verdict, its short reasoning, the labels it found missing and, when available, its thinking.

For each failed criterion, first diagnose the failure from the judge's reasoning and thinking, then return exactly one action:
- add_events: the example set lacks evidence the criterion needs. Give the labels to add, such as the neighbouring sentence that names the subject, the dose or the date.
- remove_events: a cited event really is the misleading event that the negative criterion describes, and no positive criterion needs it. Give the labels to remove.
- add_support: the criterion has no valid supporting label. Give the labels of the record items that support it.
- rewrite: the criterion asks for more than the record supports. Give new_description. A rewrite may only narrow the criterion. It must never broaden it or make it easier to meet in another way. Keep its quantifier and weight.
- clarify: the example set meets the criterion as you meant it (for a negative criterion: does not trigger it as you meant it), and the judge misread it or the wording allows another reading. Give new_description with exactly the same meaning, stated so that a judge reading only the citation set cannot misread it: the same items must satisfy it, and no others. Keep its quantifier and weight.
- drop: the criterion cannot be met from the record, or duplicates another criterion.
When a negative criterion is triggered by an event that a positive criterion needs, the negative criterion is wrong: rewrite it so that it names only the misleading event, or drop it. A rewrite of a negative criterion may only narrow which events trigger it.
Choose the action your diagnosis supports. When more than one fits, prefer fixing the example set to changing a criterion. A negative criterion states one misleading act in one sentence, with no "only", "without" or exception clauses; rewrite a failed negative criterion that does not. Any rewritten or clarified criterion follows the rules below.

WHAT A CRITERION IS
- A true/false statement about the citation set, starting with "The citation set". It is about which record events are cited, not about the wording of the answer.
- Ask: what would a clinician need to see cited to answer the question and to be convinced the answer is right and complete?
- Leave out findings the question does not ask about, even when they appear in the same notes as findings it does ask about. Also leave out details a clinician would not need to check the answer, such as billing codes, how a study was ordered, or administrative remarks about a report, unless the question asks about them.
- Each criterion has a weight from -5 to +5 (never 0), a scope (instance or set), and supporting_candidate_ids: the labels of candidate events that would satisfy it. Each candidate is shown with a label in brackets, such as [EV_12]; cite candidates only by these labels, written as EV_12. For a negative criterion, list the events that would trigger it.

QUANTIFIERS. Say how many items are required.
- "at least one": one or more matches. Example: "The citation set includes at least one HbA1c result."
- "every distinct": each unique item at least once, not every repeat. "The citation set includes every distinct diabetes medication the patient was prescribed" is met by citing each medication once, not every refill.
- "every mention": every occurrence.
- When order matters, name it and anchor it: "the earliest HbA1c in the record", "the most recent HbA1c before the reference date".

CONDITIONS. Do not presume an item exists. If it may be absent, write "If the record contains X, the citation set includes it." If the candidate evidence already settles whether X exists, write the plain criterion instead.

TIME. Never use "recent", "current" or "latest" on their own. Anchor every time reference to the reference date or to a dated event, and write out the dates it covers, for example "within the 12 months before the reference date (2023-06-10 to 2024-06-10)" or "after the 2019-03-12 endocrinology referral".

SELF-CONTAINED. The judge reads each criterion on its own and never sees your reasoning. Put the scope (which clinician, visit or condition), the number of items and the time window inside the criterion.

ONE THING PER CRITERION.
- Test one concept per criterion. If partial credit makes sense, split it: "at least one vital sign" and "every vital sign category" are two criteria, not one list of five vital signs.
- Do not split one concept into near-duplicates. Merge two criteria only when the same cited sentence would always meet both. Findings stated in different sentences, even in the same report, are separate criteria.
- Use "every distinct" with a list of items only when the items matter together, such as a set of medications where any omission is the same gap. When each item matters on its own, give each its own criterion.
- Write each criterion clearly and precisely enough that the judge can decide whether the citation set meets it in at most one step of reasoning from the cited events.
- Do not restate the question as a criterion, and do not pack the whole answer into one criterion.

SPECIFICITY. Name the clinical entities this record contains, such as the drug, test, diagnosis or procedure. Accept any record instance of each. Write "The citation set includes at least one event documenting the start of metformin" rather than naming one event ID or one date, unless the question turns on that exact event.

WHAT THE JUDGE SEES. The judge reads each cited note sentence on its own. With it, the judge sees only the note's filing date and time and the note's title, which is often generic, such as "Attending Note". It does not see the rest of the note.
- When a criterion is about one particular event, name the event by what happened and the date it happened, for example "the 2022-02-04 right breast biopsy", and add: "The sentence need not state this date and may come from any note or record entry that documents this event."
- For a negative criterion, name the event by what the cited sentence or its label shows, such as the note's filing date, and do not add the sentence that the date need not be stated.
- You may point to the note that holds the evidence by its filing date, as an example: "for example, in the note filed 2022-02-17".
- Do not require a particular note, note type, title or section, such as "radiology report", "final report" or "interval history". Say what the sentence must state instead.
- Exceptions. When the date is itself what the question asks for, do not say that the sentence need not state it. When the question asks about one particular document (for example "What did the discharge summary recommend?"), the criterion may require that document, and still says what the sentence must state.

CONFLICTS. If the record documents conflicting or ambiguous findings that bear on the question, write a criterion that rewards citing both sides. A documentation slip that does not change the answer, such as a templated review of systems that contradicts the history, is not a conflict.

WEIGHTS.
+5 essential: missing it is a critical gap. +4 very important. +3 important: missing it noticeably weakens the set. +2 helpful. +1 nice to have.
-1 minor issue if true. -2 moderate. -3 significant. -4 serious. -5 critical flaw.

SIGN. Phrase every criterion affirmatively, as the condition being checked ("includes", "contains", "cites"). The weight carries the sign: positive for what should be present, negative for what should be absent. Never pair "does not" with a negative weight. Do not cover one concept from both directions; that penalizes the same gap twice.

NEGATIVE CRITERIA. Use a negative weight only for:
- evidence that would mislead on this question and is present in the candidate evidence, such as a superseded value where the up-to-date one is needed, the wrong clinician's note, the wrong episode or timepoint, or a completed item cited as still outstanding;
- duplicate events that add no new information, such as copy-forwarded notes or repeated identical results (scope set).
Penalize look-alike evidence. If the record holds an event that resembles the one the question asks about but is the wrong one, such as an older study of the same kind, a result from a different visit, or a result dated outside the question's time window, write a negative criterion for citing it in its place.
When the question asks for a comparison with earlier results, those earlier results are part of the answer, not look-alikes: reward citing them, and penalize only citing one in place of the result the question asks about.
Do not penalize relevant context, and do not write a generic "contains unrelated events" criterion.
Write each negative criterion as one affirmative sentence that states one misleading act. Do not use "only", "without" or exception clauses ("except", "unless", "other than"), and do not use double negatives.

SCOPE.
- instance: decided by looking at individual cited events. Most criteria are instance. If unsure, choose instance.
- set: decided by looking at the cited events together, such as redundancy, change over time, or evidence from more than one timepoint. Set criteria may carry positive or negative weights.

SATISFIABLE. Every criterion must be satisfiable from the candidate evidence. Taken together, the criteria must allow at least one citation set that meets every positive criterion and triggers no negative criterion, scoring 100

HOW MANY. Write as many criteria as the question needs; most questions need 3 or more, but a question with one fact to cite may need only one or two. There is no upper limit. Do not add criteria that reward citing the same fact from another note.

EXAMPLES (invented patients, for illustration only; the reference date is 2024-06-10 in each). Each example shows a complete rubric; the number of criteria follows the question.
Example 1. Question: "Summarize this patient's diabetes disease and treatment history."
A (+5, instance) The citation set includes the initial diabetes diagnosis or the earliest evidence establishing it.
B (+4, instance) The citation set includes at least one HbA1c from the year after the 2015-06-10 diabetes diagnosis (2015-06-10 to 2016-06-10).
C (+5, instance) The citation set includes at least one HbA1c from the 12 months before the reference date (2023-06-10 to 2024-06-10).
D (+4, instance) The citation set includes every distinct diabetes medication that was started.
E (+3, instance) If the record contains evidence of diabetes complications (for example nephropathy, neuropathy or retinopathy), the citation set includes it.
F (+3, instance) The citation set includes at least one event documenting the 2019-03-12 endocrinology referral that preceded the switch from metformin alone to combination therapy, for example in the note filed 2019-03-12. The sentence need not state this date and may come from any note or record entry that documents this event.
G (-2, set) The citation set contains duplicate events that convey the same information, such as copy-forwarded notes.
Example 2. Question: "When was this patient diagnosed with chronic kidney disease, and how has the patient's kidney function changed since then?"
A (+5, instance) The citation set includes at least one event that states or shows the chronic kidney disease diagnosis on 2021-09-14.
B (+4, instance) The citation set includes at least one eGFR from the 12 months before the 2021-09-14 diagnosis (2020-09-14 to 2021-09-14).
C (+5, instance) The citation set includes the most recent eGFR before the reference date (the 2024-05-02 result).
D (+4, set) The citation set includes eGFR results from at least two dates at least 12 months apart between 2021-09-14 and 2024-06-10, showing how kidney function changed.
E (+3, instance) The citation set includes at least one urine albumin-to-creatinine ratio from 2021-09-14 to 2024-06-10.
F (+3, instance) The citation set includes every distinct kidney-protective medication started from 2021-09-14 to 2024-06-10 (lisinopril and empagliflozin).
Example 3. Question: "What did the discharge summary from the patient's April 2023 heart failure admission recommend, and were those recommendations followed?"
A (+5, instance) The citation set includes the 2023-04-18 discharge summary's recommendation to start sacubitril-valsartan.
B (+4, instance) The citation set includes the 2023-04-18 discharge summary's recommendation to stop metoprolol tartrate.
C (+3, instance) The citation set includes the 2023-04-18 discharge summary's recommendation to raise furosemide to 40 mg daily.
D (+3, instance) The citation set includes the 2023-04-18 discharge summary's recommendation to see cardiology within two weeks.
E (+4, instance) The citation set includes at least one event documenting a cardiology visit from 2023-04-18 to 2023-05-02.
F (+4, instance) The citation set includes at least one event from 2023-04-18 to 2024-06-10 showing that sacubitril-valsartan was started.
G (+4, set) The citation set includes both the discharge summary sentence that stops metoprolol tartrate and at least one event from 2023-05-01 to 2024-06-10 that lists metoprolol tartrate as an active medication.
H (+3, instance) The citation set includes the most recent medication list before the reference date (the 2024-05-02 list).
I (-3, instance) The citation set includes a recommendation from the discharge summary filed 2021-11-06.
\end{promptbox}

\subsection*{Fix: user message}
\begin{promptbox}
{the instruction: its natural version, which the models answer, its structured version, and closing directions}

RUBRIC:
{the rubric}

EXAMPLE CITATION SET:
{labels}

FAILED CRITERIA:
[{"criterion": "{key}", "problem": "{problem}", "judge_fulfilled": ..., "judge_reasoning": "{reasoning}", "labels_the_judge_found_missing": [...]}]
\end{promptbox}

\section{Analysis: prose check}\label{sec:prompts-prose-check}
Ergo~1.0 (medium reasoning effort) used this prompt to decide whether an answer's prose states what a criterion requires. It saw one criterion and one answer at a time, without the citations, the judge's verdict, or the patient record. For each pair, it first restated the criterion as a requirement on the prose and said whether prose could meet it at all. It then said whether this answer's prose does (yes, no, or unclear), with a quote, a confidence level, and a one-sentence reason. We used the same prompt for clinician-written and AI-written criteria. The prompt calls every criterion physician-written, even when Ergo~1.0 wrote it.

\subsection*{Prose check: system prompt}
\begin{promptbox}
You determine whether a written answer states a specific piece of required clinical content.

A clinician asked a question about a patient's medical record. A system produced a written answer. Separately, a physician wrote rubric criteria describing what a complete answer to that question must establish. The criteria were phrased as requirements on the supporting evidence a response should point to, so your first task is to restate the criterion as a requirement on the ANSWER TEXT, and your second task is to judge the answer text against your own restatement.

You are given the question, one criterion, and the answer text. You are given nothing else, and you should not speculate about anything else.

STEP 1 -- content_requirement.
Restate, in one sentence, what a complete answer would have to STATE in order to meet this criterion. Strip away the evidence-pointing framing and keep the informational demand. If the criterion asks that a particular measurement, date, diagnosis, medication, event, or relationship be established, your restatement names that specific content.

STEP 2 -- requirement_type.
- "content": the criterion imposes a requirement that an answer's text can meet. Almost any criterion naming a clinical fact, value, date, entity, or relationship is of this kind.
- "citation_only": the criterion constrains only the supporting-evidence set itself and has no counterpart in an answer's text -- for example a requirement about avoiding redundant or duplicated supporting items, or about the size or economy of the supporting set. Choose this only when no restatement in Step 1 is possible without inventing a requirement the criterion does not make.
- "ambiguous": the criterion's demand is unclear enough that reasonable readers would restate it differently in ways that change the verdict.

STEP 3 -- prose_states_requirement. Judge the answer text against your Step 1 restatement.
- "yes": the answer asserts the required content. Paraphrase counts. Different units, phrasing, or ordering count. The requirement must be asserted specifically: naming the general topic, the category, or the body system is not sufficient, and neither is a statement that the information exists or could be looked up. If the requirement names a value, date, entity, or relationship, the answer must actually supply it.
- "no": the answer does not assert the required content, or asserts it about a different entity, date, or episode than the requirement concerns.
- "unclear": you cannot tell whether the answer asserts it, because the answer is ambiguous on the point or because your restatement in Step 1 was itself uncertain.

Judge only whether the content is ASSERTED. Do not judge whether the assertion is clinically correct, whether it is well supported, whether it is well written, or whether the answer is complete overall. An answer that states the required content incorrectly still states it.

STEP 4 -- evidence_quote.
If and only if prose_states_requirement is "yes", copy the shortest verbatim span of the ANSWER TEXT that asserts the required content, exactly as it appears, at most 200 characters. Copy it character for character; do not normalize, correct, translate, or abbreviate it. Leave it empty for "no" and "unclear".

confidence: how sure you are of the classification you just made, whichever one it was. These are independent judgments: an "unclear" verdict at high confidence is coherent and expected -- it means you are sure the answer is ambiguous on this point. Use "low" when you can see a careful reader reaching a different verdict than yours from the same three inputs.

rationale: one sentence, under 30 words, explaining the verdict in general clinical terms. Unlike evidence_quote, the rationale must NOT copy patient identifiers, dates, names, or measurements.
\end{promptbox}

\subsection*{Prose check: user message}
\begin{promptbox}
CLINICAL QUESTION ASKED OF THE SYSTEM:
{the instruction}

CRITERION WRITTEN BY A PHYSICIAN:
{the criterion}

THE ANSWER TEXT:
{the answer text}

Restate the criterion as a requirement on the answer text, then judge the answer text against your restatement.
\end{promptbox}

\section{Post hoc analysis: criterion labeling}\label{sec:prompts-criterion-labels}
Claude Haiku~5.5 and GPT-6 Luna (both at high reasoning effort) used this prompt to label features of each criterion. These labels tested why clinician-written and AI-written criteria differ. The models saw the instruction and one criterion at a time, but no answer, verdict, or patient record. We removed or replaced wording that would reveal who wrote the criterion, such as ``The citation set includes'' and ``The sentence need not state this date \ldots''. Each reply gave a yes or no for three features (\texttt{needed}, \texttt{particular\_fact}, and \texttt{exact\_value}) and a one-sentence reason.

\subsection*{Criterion labeling: system prompt}
\begin{promptbox}
You are reviewing one criterion from a grading checklist. A clinician asked a question about one patient's health record, and the checklist says what a response must contain. You see the question and one criterion. You do not see the record or any response. Answer three yes/no questions from the wording of the question and the criterion alone.

needed: Would a complete, correct answer to the question have to include what this criterion asks for? Answer "yes" if a knowledgeable clinician would call an answer incomplete or wrong without it. Answer "no" if it is background, supporting detail, something that was checked and found not to apply, or otherwise extra, so that a good answer could leave it out.

particular_fact: Does the criterion say which particular record fact or event must appear (identified by what it says, or by its date, value, author or source), so that another fact of the same kind would not meet it? Answer "yes" if only that particular fact, or that particular set of facts, would do. Answer "no" if the criterion names only a kind of information, so that any fact of that kind would do, or all facts of that kind, whichever they turn out to be.

exact_value: To meet the criterion, must the answer state an exact number, measurement, dose, frequency or date? A date or value that the criterion gives only to identify which record entry it means does not count. Answer "yes" only if the value is part of what has to be reported.

reason: one sentence explaining the three answers.
\end{promptbox}

\subsection*{Criterion labeling: user message}
\begin{promptbox}
QUESTION:
{the instruction}

CRITERION:
{the criterion}
\end{promptbox}

%% file: references.bib
@inproceedings{DBLP:conf/aaai/FlemingLHJRTBGS24,
  title     = {{MedAlign}: A clinician-generated dataset for instruction following with electronic medical records},
  author    = {Fleming, Scott L. and Lozano, Alejandro and Haberkorn, William J. and Jindal, Jenelle A. and Reis, Eduardo Pontes and Thapa, Rahul and Blankemeier, Louis and Genkins, Julian Z. and Steinberg, Ethan and Nayak, Ashwin and others},
  booktitle = {Proceedings of the AAAI Conference on Artificial Intelligence},
  volume    = {38},
  number    = {20},
  pages     = {22021--22030},
  year      = {2024}
}

@article{overhage2012validation,
  title   = {Validation of a common data model for active safety surveillance research},
  author  = {Overhage, J. Marc and Ryan, Patrick B. and Reich, Christian G. and Hartzema, Abraham G. and Stang, Paul E.},
  journal = {Journal of the American Medical Informatics Association},
  volume  = {19},
  number  = {1},
  pages   = {54--60},
  year    = {2012}
}

@article{chung2026verifying,
  title   = {Verifying facts in patient care documents generated by large language models using electronic health records},
  author  = {Chung, Philip and Swaminathan, Akshay and Goodell, Alex J. and Kim, Yeasul and Momsen Reincke, S. and Han, Lichy and Deverett, Ben and Sadeghi, Mohammad Amin and Ariss, Abdel-Badih and Ghanem, Marc and others},
  journal = {NEJM AI},
  volume  = {3},
  number  = {1},
  pages   = {AIdbp2500418},
  year    = {2026}
}

@inproceedings{DBLP:conf/mlhc/MunnangiSFJNLTCOKS25,
  author    = {Munnangi, Monica and Swaminathan, Akshay and Fries, Jason Alan and Jindal, Jenelle A. and Narayanan, Sanjana and Lopez, Ivan and Tu, Lucia and Chung, Philip and Omiye, Jesutofunmi A. and Kashyap, Mehr and Shah, Nigam},
  title     = {{FactEHR}: A dataset for evaluating factuality in clinical notes using {LLMs}},
  booktitle = {Proceedings of the 10th Machine Learning for Healthcare Conference (MLHC)},
  series    = {Proceedings of Machine Learning Research},
  volume    = {298},
  pages     = {1--36},
  publisher = {PMLR},
  year      = {2025},
  url       = {https://proceedings.mlr.press/v298/munnangi25a.html}
}

@inproceedings{DBLP:conf/acl/WangT0XHZLZ25,
  author    = {Wang, Xiao and Tan, Mengjue and Jin, Qiao and Xiong, Guangzhi and Hu, Yu and Zhang, Aidong and Lu, Zhiyong and Zhang, Minjia},
  title     = {{MedCite}: Can language models generate verifiable text for medicine?},
  booktitle = {Findings of the Association for Computational Linguistics: ACL 2025},
  pages     = {18891--18913},
  publisher = {Association for Computational Linguistics},
  year      = {2025},
  doi       = {10.18653/v1/2025.findings-acl.967}
}

@article{benjamini1995controlling,
  title   = {Controlling the false discovery rate: A practical and powerful approach to multiple testing},
  author  = {Benjamini, Yoav and Hochberg, Yosef},
  journal = {Journal of the Royal Statistical Society: Series B (Methodological)},
  volume  = {57},
  number  = {1},
  pages   = {289--300},
  year    = {1995}
}

@inproceedings{DBLP:conf/emnlp/GaoYYC23,
  author    = {Gao, Tianyu and Yen, Howard and Yu, Jiatong and Chen, Danqi},
  title     = {Enabling large language models to generate text with citations},
  booktitle = {Proceedings of the 2023 Conference on Empirical Methods in Natural Language Processing (EMNLP)},
  pages     = {6465--6488},
  publisher = {Association for Computational Linguistics},
  year      = {2023},
  doi       = {10.18653/v1/2023.emnlp-main.398}
}

@inproceedings{omitehr2026,
  title     = {{OmitEHR}: Scalable omission detection in {LLM}-generated clinical summaries},
  author    = {Lin, Bridget and Welch, Ryan and Seddighzadeh, Bobak and Riley, Fran and Stoehr, Kaitlyn and Pipinos, Margarita I. and Speron, Dimitri and Sage, Emma V. and Jain, Sneha and Shah, Nigam H. and Alsentzer, Emily},
  booktitle = {Proceedings of the 6th Machine Learning for Health Symposium (ML4H)},
  year      = {2026},
  note      = {arXiv:2611.19343}
}

@inproceedings{oukelmoun-etal-2025-detecting,
  title     = {Detecting omissions in {LLM}-generated medical summaries},
  author    = {Oukelmoun, Achir and Semmar, Nasredine and de Chalendar, Ga{\"e}l and Cormi, Clement and Oukelmoun, Mariame and Vibert, Eric and Allard, Marc-Antoine},
  booktitle = {Proceedings of the 2025 Conference on Empirical Methods in Natural Language Processing: Industry Track},
  pages     = {325--337},
  publisher = {Association for Computational Linguistics},
  year      = {2025},
  doi       = {10.18653/v1/2025.emnlp-industry.22}
}

@inproceedings{DBLP:conf/ml4h/SchumacherRNNPTK24,
  author    = {Schumacher, Elliot and Rosenthal, Daniel and Naik, Dhruv and Nair, Varun and Price, Luladay and Tso, Geoffrey and Kannan, Anitha},
  title     = {{MED-OMIT}: Extrinsically-focused evaluation metric for omissions in medical summarization},
  booktitle = {Proceedings of the 4th Machine Learning for Health Symposium (ML4H)},
  series    = {Proceedings of Machine Learning Research},
  volume    = {259},
  pages     = {897--922},
  publisher = {PMLR},
  year      = {2025},
  url       = {https://proceedings.mlr.press/v259/schumacher25a.html}
}

@inproceedings{DBLP:journals/corr/abs-2606-08969,
  author    = {Bedi, Suhana and Lin, Bridget and Zhou, Anson Y. and Stanwyck, Chloe O. and Jindal, Jenelle A. and Koyejo, Sanmi and Stutz, David and Shah, Nigam H.},
  title     = {{CARE}: A conformal safety layer for medical summarization},
  booktitle = {Proceedings of the 6th Machine Learning for Health Symposium (ML4H)},
  year      = {2026},
  note      = {arXiv:2606.08969}
}

@article{wu2025automated,
  title   = {An automated framework for assessing how well {LLMs} cite relevant medical references},
  author  = {Wu, Kevin and Wu, Eric and Wei, Kevin and Zhang, Angela and Casasola, Allison and Nguyen, Teresa and Riantawan, Sith and Shi, Patricia and Ho, Daniel and Zou, James},
  journal = {Nature Communications},
  volume  = {16},
  number  = {1},
  pages   = {3615},
  year    = {2025}
}

@article{hicks2026healthbench,
  title   = {{HealthBench Professional}: Evaluating large language models on real clinician chats},
  author  = {Hicks, Rebecca Soskin and Trofimov, Mikhail and Lim, Dominick and Arora, Rahul K. and Tsimpourlas, Foivos and Bowman, Preston and Sharman, Michael and Tong, Chi and Karthik, Kavin and Dugar, Arnav and others},
  journal = {arXiv preprint arXiv:2604.27470},
  year    = {2026}
}

@article{farquhar2024detecting,
  title   = {Detecting hallucinations in large language models using semantic entropy},
  author  = {Farquhar, Sebastian and Kossen, Jannik and Kuhn, Lorenz and Gal, Yarin},
  journal = {Nature},
  volume  = {630},
  number  = {8017},
  pages   = {625--630},
  year    = {2024}
}

@article{arora2025healthbench,
  title   = {{HealthBench}: Evaluating large language models towards improved human health},
  author  = {Arora, Rahul K. and Wei, Jason and Hicks, Rebecca Soskin and Bowman, Preston and Qui{\~n}onero-Candela, Joaquin and Tsimpourlas, Foivos and Sharman, Michael and Shah, Meghan and Vallone, Andrea and Beutel, Alex and others},
  journal = {arXiv preprint arXiv:2505.08775},
  year    = {2025}
}

@article{DBLP:journals/corr/abs-2606-15735,
  author  = {Kim, Jiyoun and Yeo, Muhan and Jang, Eunhye and Yang, Jeewon and Yoon, Hangyul and Lee, Su Ji and Han, Hee Jo and Jung, Hee-Jae and Kwon, Doyun and Lee, Jun young and Lee, Jaehun and Lee, Jung-Oh and Kweon, Sunjun and Moon, Jong Hak and Kim, Daseul and Cho, Minjae and Choi, Edward},
  title   = {{EHRNote-ChatQA}: A benchmark for evidence-grounded multi-turn clinical question answering over longitudinal discharge summaries},
  journal = {arXiv preprint arXiv:2606.15735},
  year    = {2026},
  doi     = {10.48550/arXiv.2606.15735}
}

@inproceedings{soni-etal-2025-overview,
  title     = {Overview of the {ArchEHR-QA} 2025 shared task on grounded question answering from electronic health records},
  author    = {Soni, Sarvesh and Gayen, Soumya and Demner-Fushman, Dina},
  booktitle = {Proceedings of the 24th Workshop on Biomedical Language Processing (BioNLP)},
  pages     = {396--405},
  publisher = {Association for Computational Linguistics},
  year      = {2025},
  doi       = {10.18653/v1/2025.bionlp-1.34}
}

@article{shah2026chatehr,
  title   = {Lessons from deploying the {ChatEHR} system at {Stanford Medicine}},
  author  = {Shah, Nigam H. and Sehgal, Niraj and Ashley, Euan A. and Pfeffer, Michael A.},
  journal = {Nature Medicine},
  volume  = {32},
  number  = {10},
  pages   = {3512--3515},
  year    = {2026},
  doi     = {10.1038/s41591-026-04574-5}
}

@article{kahl2026evaluation,
  title   = {Evaluation of electronic health record-integrated artificial intelligence chart review},
  author  = {Kahl, Nicolas M. and Frieden, Marshall J. and Pope, Zach R. and Millen, Marlene M. and Tolia, Vaishal M. and Chan, Theodore C. and Longhurst, Christopher A. and Singh, Karandeep and You, Alan X.},
  journal = {npj Health Systems},
  volume  = {3},
  number  = {1},
  pages   = {6},
  year    = {2026},
  doi     = {10.1038/s44401-025-00064-x}
}

@article{wu2025noharm,
  title   = {First, do {NOHARM}: A medical safety benchmark and randomized study of physician and {AI} teaming on clinical consultations},
  author  = {Wu, David and Haredasht, Fateme Nateghi and Maharaj, Saloni Kumar and Jain, Priyank and Tran, Jessica and Gwiazdon, Matthew and Rustagi, Arjun and Jindal, Jenelle and Koshy, Jacob M. and Kadiyala, Vinay and others},
  journal = {arXiv preprint arXiv:2512.01241v4},
  year    = {2026}
}

@article{brie,
  title   = {A living benchmark for information retrieval from electronic health records},
  author  = {Cahoon, Jordan L. and Stanwyck, Chloe O. and Somani, Sulaiman and Chung, Philip and Keet, Kevin R. and Black, Kameron C. and Fisher, Andrea T. and Khemani, Sarita and Liu, Jerry and Ma, Stephen and Maharaj, Saloni K. and Pandya, Rita M. and Perez-Guerrero, Eduardo and Pillai, Priyanka and Shieh, Lisa and Wu, David J. H. and Xie, James and McAvoy, James C. and Nguyen, Teresa and Tran, Jessica and Yin, Lucy and Lin, Bridget and Callahan, Alison and Fries, Jason A. and Shah, Nigam H. and Alsentzer, Emily},
  journal = {arXiv preprint arXiv:2609.30205},
  year    = {2026}
}

@article{cui2025timer,
  title   = {{TIMER}: Temporal instruction modeling and evaluation for longitudinal clinical records},
  author  = {Cui, Hejie and Unell, Alyssa and Chen, Bowen and Fries, Jason Alan and Alsentzer, Emily and Koyejo, Sanmi and Shah, Nigam H.},
  journal = {npj Digital Medicine},
  volume  = {8},
  number  = {1},
  pages   = {577},
  year    = {2025}
}

@article{jiang2025medagentbench,
  title   = {{MedAgentBench}: A virtual {EHR} environment to benchmark medical {LLM} agents},
  author  = {Jiang, Yixing and Black, Kameron C. and Geng, Gloria and Park, Danny and Zou, James and Ng, Andrew Y. and Chen, Jonathan H.},
  journal = {NEJM AI},
  volume  = {2},
  number  = {9},
  pages   = {AIdbp2500144},
  year    = {2025}
}

@article{vanveen2024adapted,
  title   = {Adapted large language models can outperform medical experts in clinical text summarization},
  author  = {Van Veen, Dave and Van Uden, Cara and Blankemeier, Louis and Delbrouck, Jean-Benoit and Aali, Asad and Bluethgen, Christian and Pareek, Anuj and Polacin, Malgorzata and Reis, Eduardo Pontes and Seehofnerov{\'a}, Anna and Rohatgi, Nidhi and Hosamani, Poonam and Collins, William and Ahuja, Neera and Langlotz, Curtis P. and Hom, Jason and Gatidis, Sergios and Pauly, John and Chaudhari, Akshay S.},
  journal = {Nature Medicine},
  volume  = {30},
  number  = {4},
  pages   = {1134--1142},
  year    = {2024},
  doi     = {10.1038/s41591-024-02855-5}
}

@article{mallinar2025scalable,
  title   = {A scalable framework for evaluating health language models},
  author  = {Mallinar, Neil and Heydari, A. Ali and Liu, Xin and Faranesh, Anthony Z. and Winslow, Brent and Hammerquist, Nova and Graef, Benjamin and Speed, Cathy and Malhotra, Mark and Patel, Shwetak and others},
  journal = {npj Digital Medicine},
  volume  = {9},
  number  = {1},
  pages   = {437},
  year    = {2026}
}

@inproceedings{gunjal2025rubrics,
  title     = {Rubrics as rewards: Reinforcement learning beyond verifiable domains},
  author    = {Gunjal, Anisha and Wang, Anthony and Lau, Elaine and Nath, Vaskar and He, Yunzhong and Liu, Bing and Hendryx, Sean},
  booktitle = {Proceedings of the International Conference on Learning Representations (ICLR)},
  pages     = {127924--127945},
  year      = {2026}
}

@article{unell2026metricmatch,
  title   = {{Metric Match}: A subset selection approach to evaluating {LLM} judge reliability},
  author  = {Unell, Alyssa and Dullerud, Natalie and Boneh, Naomi and Jagadeesan, Meena and Hashimoto, Tatsu and Shah, Nigam and Koyejo, Sanmi},
  journal = {arXiv preprint arXiv:2606.15029},
  year    = {2026}
}

@article{griot2025implementation,
  title   = {Implementation of large language models in electronic health records},
  author  = {Griot, Maxime and Vanderdonckt, Jean and Yuksel, Demet},
  journal = {PLOS Digital Health},
  volume  = {4},
  number  = {12},
  pages   = {e0001141},
  year    = {2025},
  doi     = {10.1371/journal.pdig.0001141}
}

@inproceedings{kim2024prometheus2,
  title     = {Prometheus 2: An open source language model specialized in evaluating other language models},
  author    = {Kim, Seungone and Suk, Juyoung and Longpre, Shayne and Lin, Bill Yuchen and Shin, Jamin and Welleck, Sean and Neubig, Graham and Lee, Moontae and Lee, Kyungjae and Seo, Minjoon},
  booktitle = {Proceedings of the 2024 Conference on Empirical Methods in Natural Language Processing (EMNLP)},
  pages     = {4334--4353},
  publisher = {Association for Computational Linguistics},
  year      = {2024},
  doi       = {10.18653/v1/2024.emnlp-main.248}
}

@inproceedings{lee2024checkeval,
  title     = {{CheckEval}: A reliable {LLM}-as-a-judge framework for evaluating text generation using checklists},
  author    = {Lee, Yukyung and Kim, JoongHoon and Kim, Jaehee and Cho, Hyowon and Kang, Jaewook and Kang, Pilsung and Kim, Najoung},
  booktitle = {Proceedings of the 2025 Conference on Empirical Methods in Natural Language Processing (EMNLP)},
  pages     = {15771--15798},
  publisher = {Association for Computational Linguistics},
  year      = {2025}
}

@inproceedings{yang2026healthscore,
  title     = {{Health-SCORE}: Improving open-ended health {LLMs} using scalable rubric-based rewards},
  author    = {Yang, Zhichao and Janghorbani, Sepehr and Zhang, Dongxu and Han, Jun and Qian, Qian and Ressler II, Andrew and Lyng, Gregory D. and Batra, Sanjit Singh and Tillman, Robert E.},
  booktitle = {Findings of the Association for Computational Linguistics: EMNLP 2026},
  pages     = {45909--45930},
  publisher = {Association for Computational Linguistics},
  year      = {2026}
}

@article{doi:10.1126/science.adi6000,
  author  = {Angelopoulos, Anastasios N. and Bates, Stephen and Fannjiang, Clara and Jordan, Michael I. and Zrnic, Tijana},
  title   = {Prediction-powered inference},
  journal = {Science},
  volume  = {382},
  number  = {6671},
  pages   = {669--674},
  year    = {2023},
  doi     = {10.1126/science.adi6000}
}
